\documentclass[10pt, a4paper, twocolumn]{article}

\usepackage{tgadventor}

\usepackage[T1]{fontenc}
\usepackage[utf8]{inputenc}
\usepackage[english]{babel}

\usepackage[top=2cm, bottom=2.2cm, left=2cm, right=2cm, columnsep=0.6cm]{geometry}

\usepackage{setspace}
\usepackage{lineno}
\usepackage[dvipsnames, table]{xcolor}

\definecolor{raidiumNavy}{HTML}{191829}       %
\definecolor{raidiumYellow}{RGB}{255,251,218} %
\definecolor{raidiumGray}{HTML}{6b7280}       %
\definecolor{raidiumLightBg}{HTML}{f9f9f9}    %

\colorlet{creambox}{raidiumYellow}
\colorlet{linkblue}{raidiumNavy}
\colorlet{captioncolor}{raidiumGray}

\usepackage[hyphens]{url}
\usepackage{hyperref}
\hypersetup{
  colorlinks  = true,
  urlcolor    = linkblue,
  linkcolor   = linkblue,
  citecolor   = black,
  anchorcolor = linkblue,
  filecolor   = linkblue,
}
\newcommand{\RaidiumURL}[2]{%
  \textcolor{linkblue}{\underline{\href{#1}{#2}}}%
}
\usepackage{graphicx}

\usepackage[most]{tcolorbox}

\usepackage{booktabs}    %
\usepackage{array}
\usepackage{tabularx}

\usepackage[
  font       = {color=raidiumGray, small},
  labelfont  = bf,
  labelsep   = period,
  justification = justified,
]{caption}
\DeclareCaptionFont{captionsz}{\fontsize{7}{9}\selectfont}
\usepackage[bottom]{footmisc}
\renewcommand{\footnotesize}{\fontsize{7}{9}\selectfont}

\usepackage{microtype}
\usepackage{ragged2e}
\usepackage{amsmath}
\usepackage{amssymb}

\usepackage{parskip}
\usepackage{titlesec}
\titleformat{\section}
  {\fontsize{9}{11}\bfseries\selectfont}
  {\thesection}{0.5em}{}
\titlespacing*{\section}{0pt}{1.6ex plus .3ex minus .2ex}{0.5ex}

\titleformat{\subsection}
  {\fontsize{8}{10}\bfseries\selectfont}
  {\thesubsection}{0.5em}{}
\titlespacing*{\subsection}{0pt}{1.2ex plus .2ex}{0.4ex}

\titleformat{\subsubsection}
  {\fontsize{8}{10}\itshape\selectfont}
  {\thesubsubsection}{0.5em}{}
\titlespacing*{\subsubsection}{0pt}{1.0ex}{0.3ex}

\usepackage[super, square, sort&compress, numbers]{natbib}

\usepackage{fancyhdr}
\fancypagestyle{plain}{
  \fancyhf{}
  \fancyfoot[R]{\fontsize{8}{10}\selectfont\thepage}
  
}

\usepackage{xspace}
\usepackage{etoolbox}
\usepackage[font=footnotesize,skip=3pt,subrefformat=parens]{subcaption}
\usepackage[shortlabels,inline]{enumitem}
\usepackage{multirow}
\usepackage{fontawesome5}
\usepackage{colortbl}
\usepackage{capt-of}
\usepackage{placeins}
\usepackage{tikz}
\usetikzlibrary{plotmarks}
\InputIfFileExists{noms.tex}{}{\InputIfFileExists{figures/v5/noms.tex}{}{}}

\definecolor{cSqMain}{HTML}{0A7CFF}  %
\colorlet{cSqTok}{cSqMain}            %
\colorlet{cSq}{cSqMain!72!white}      %
\colorlet{cSqCm}{cSqMain!42!white}    %
\colorlet{cSqText}{cSqMain}           %
\colorlet{cSqRow}{cSqMain!9}          %
\colorlet{cSqEdge}{cSqMain!60!black} %
\definecolor{cProbe}{HTML}{BDBDBD}   %
\definecolor{cPred}{HTML}{999933}    %
\definecolor{cFeat}{HTML}{DDCC77}    %
\definecolor{cConcat}{HTML}{117733}  %
\definecolor{cAbmil}{HTML}{CC6677}   %
\colorlet{cAbmilTok}{cAbmil!72!black} %
\definecolor{cDsmil}{HTML}{AA4499}   %
\definecolor{cCta}{HTML}{6D315E}     %
\definecolor{cEmb}{HTML}{3A3A3A}     %
\definecolor{cRuleBest}{HTML}{8C6D46} %
\definecolor{cBehind}{HTML}{D55E00}  %
\definecolor{cDefect}{HTML}{B2182B}  %
\definecolor{cFrozen}{HTML}{8FA9BC}  %
\definecolor{cTrained}{HTML}{F08C1E} %
\definecolor{cRadMain}{HTML}{E69F00} %
\definecolor{cRadUse}{HTML}{009E73}  %

\ifdefined\pgfplotsset
\pgfplotsset{
  base mark/.style={mark options={solid, fill=#1, draw=white, line width=0.25pt}},
  squa mark/.style={mark options={solid, fill=#1, draw=cSqEdge, line width=0.4pt}},
  squa vec/.style={color=cSq, line width=1.4pt, mark=diamond*, mark size=2.8pt, squa mark=cSq},
  squa cm/.style={color=cSqCm, line width=1.4pt, mark=diamond*, mark size=2.8pt, squa mark=cSqCm},
  squa tok/.style={color=cSqTok, line width=1.4pt, mark=diamond*, mark size=3.0pt, squa mark=cSqTok},
  probe/.style={color=cProbe, line width=0.8pt, mark=x, mark size=2.0pt, mark options={solid}},
  pred/.style={color=cPred, line width=0.8pt, mark=*, mark size=1.6pt, base mark=cPred},
  feat/.style={color=cFeat, line width=0.8pt, mark=triangle*, mark size=1.9pt,
    mark options={solid, rotate=180, fill=cFeat, draw=white, line width=0.25pt}},
  concat/.style={color=cConcat, line width=0.8pt, mark=square*, mark size=1.5pt, base mark=cConcat},
  abmil/.style={color=cAbmil, line width=0.8pt, mark=triangle*, mark size=1.9pt, base mark=cAbmil},
  cta/.style={color=cCta, line width=0.8pt, mark=star, mark size=2.1pt, mark options={solid}},
  emb/.style={color=cEmb, line width=1.1pt, dashed, mark=pentagon*, mark size=2.0pt, base mark=cEmb},
  one seed/.style={mark options={solid, fill=white}},
}
\fi
 \colorlet{cfrozen}{cFrozen}
\colorlet{ctrain}{cTrained}
\newcommand{\sqrow}{\rowcolor{cSqRow}}
\newcommand{\sqname}{\textcolor{cSqText}{\textbf{\squ}}}
\newcommand{\cip}[1]{\textcolor{cSqText}{#1}}
\newcommand{\cin}[1]{\textcolor{cBehind}{#1}}
\newcommand{\mk}[4]{\tikz[baseline=-0.6ex]{\pgfsetfillcolor{#1}\pgfsetstrokecolor{#1}\pgfsetlinewidth{0.7pt}%
  \pgfsetplotmarksize{#3}\pgftransformrotate{#4}\pgfuseplotmark{#2}}\hspace{3pt}}
\newcommand{\grouprule}{\arrayrulecolor{black!22}\specialrule{0.4pt}{1pt}{1pt}\arrayrulecolor{black}}
\newcommand{\embrow}{\rowcolor{cEmb!9}}
\DeclareRobustCommand{\radmainbox}{\tikz[baseline=0ex]\draw[cRadMain,line width=0.8pt] (0,0) rectangle (1.3ex,1.3ex);}
\DeclareRobustCommand{\radusebox}{\tikz[baseline=0ex]\draw[cRadUse,line width=0.6pt] (0,0) rectangle (1.3ex,1.3ex);}

\titleformat{\paragraph}[runin]{\fontsize{8}{11}\bfseries\selectfont}{}{0pt}{}
\titlespacing*{\paragraph}{0pt}{1.0ex plus .2ex}{0.6em}

\makeatletter
\renewcommand{\normalsize}{\@setfontsize\normalsize{8}{11}%
  \abovedisplayskip 6\p@ \@plus2\p@ \@minus4\p@ \belowdisplayskip\abovedisplayskip
  \abovedisplayshortskip\z@ \@plus2\p@ \belowdisplayshortskip 3\p@ \@plus2\p@ \@minus2\p@}
\makeatother

\newcommand{\maketitlesupplementary}{\clearpage
  \twocolumn[{\noindent\fontsize{12}{15}\bfseries\selectfont Supplementary Material\par\vspace{10pt}}]}

\renewenvironment{abstract}{%
  {\noindent\fontsize{8}{10}\bfseries\selectfont Abstract\par}\vspace{3pt}%
  \noindent\fontsize{8}{11}\mdseries\selectfont\justifying}{\par}

\date{}

\begin{document}

\newcommand{\PaperTitle}{\squ: Robust Study-Level Radiology Models from Any Frozen Volume Encoder}
\newcommand{\PaperDate}{\today}
\newcommand{\PaperKeywords}{radiology, MRI, CT, foundation models, multi-volume studies, attention readout, interpretability}
\newcommand{\CorrespondingEmail}{corentin.dancette@raidium.eu}

\twocolumn[{%
\begin{tcolorbox}[colback=creambox, colframe=creambox, arc=8pt, boxrule=0pt,
  left=12pt, right=12pt, top=28pt, bottom=12pt, width=\linewidth]

  {\noindent\fontsize{16}{20}\bfseries\selectfont \PaperTitle \par}
  \vspace{12pt}

  {\noindent\fontsize{7}{9}\bfseries\selectfont
    Lucien Auriol-Delpla\textsuperscript{1} ,
    Baptiste Callard\textsuperscript{1} ,
    Julien Khlaut\textsuperscript{1} ,
    Corentin Dancette\textsuperscript{1*}
  \par}
  \vspace{5pt}

  {\noindent\fontsize{7}{9}\mdseries\selectfont
    1~Raidium, 27 rue du faubourg Saint-Jacques, Paris, 75014, France.
  \par}
  \vspace{5pt}

  {\noindent\fontsize{7}{9}\mdseries\selectfont
    *Corresponding author. E-mail:
    \RaidiumURL{mailto:\CorrespondingEmail}{\CorrespondingEmail}
  \par}

  \vspace{8pt}
  \noindent\textcolor{raidiumGray!60}{\rule{\linewidth}{0.4pt}}
  \vspace{6pt}

\begin{abstract}
A radiologist reads all volumes of an MRI or CT study before reporting its findings, such as a tumour or an infarct.
However, most medical foundation encoders process a single volume. Extending them to
whole studies is hard: the volumes of a clinical study are unregistered and vary in number, their \seqs are often
missing or mislabelled, and many ways of combining the volumes assume otherwise. While some models pretrained on whole studies encode all
volumes jointly, doing so is costly in compute, both in training and at inference. We introduce \squ (Study
QUery Attentive REadout), a readout that requires neither these assumptions nor joint encoding. A small set of learned queries cross-attends to the
tokens of all volumes, each encoded separately, and turns any frozen single-volume encoder into a study-level finding
classifier, with no pretraining on whole studies. Across eight encoders, \squ outperforms the alternatives on 11 of 13
encoder-dataset pairs, and stays on par or better with missing \seqs or few training studies. On brain MRI, \squ raises
macro AUC over 37 findings from 79.5 with one volume to 89.3 with all patch tokens, above every other readout and even above the study
embedding of the same encoder, itself pretrained on whole studies (86.3). \squ's gradient-weighted attention highlights the volumes and
regions behind each prediction: on expert-segmented lesions, its peak lies inside the lesion in 76\% of
studies, against 64\% for the best alternative. Weights will be released upon acceptance.
\par
\end{abstract}

  \vspace{7pt}
  {\noindent\fontsize{8}{11}\selectfont \textbf{Keywords}: \PaperKeywords \par}
  \vspace{4pt}
  {\noindent\fontsize{8}{11}\selectfont \textbf{Date}: \PaperDate \par}
  \vspace{8pt}
  \noindent\hfill
  \includegraphics[width=2.5cm]{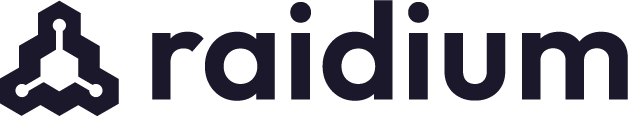}
\end{tcolorbox}
\vspace{14pt}
}]
\normalsize

\begin{figure}[t]
  \centering
  \includegraphics[width=\linewidth]{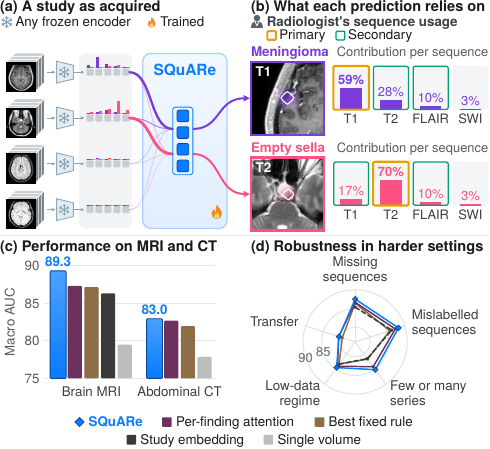}
  \caption{\textbf{\squ handles real-world studies and shows the evidence behind each prediction.} (a) A frozen encoder encodes each volume
    of a brain MRI study~\cite{forithmus2026mrrate} independently, and learned queries attend to the tokens of all
    volumes. (b) Relevance of two detected findings (Sec.~\ref{sec:relevance}) and its share per \seq, framed with
    the radiologist's primary (\radmainbox) and secondary (\radusebox) \seqs. (c) Macro AUC on brain MRI and abdominal CT, with the best encoder of each, \hlip and \pillar,
    each readout at its best input (Tables~\ref{tab:main} and~\ref{tab:mainfine}). (d) Macro
    AUC in harder real-world settings (Sec.~\ref{sec:robust}).}
  \label{fig:front}
\end{figure}

\section{Introduction}
\label{sec:intro}

A CT or MRI study holds several volumes of a patient, each acquired with its own MRI sequence or CT contrast phase. A
finding, anything abnormal that a radiologist notes in the images, may show on only one volume or only through their combination. The radiologist reads the study as a whole and lists its findings in
one report. We address study-level finding classification, the multi-label task of predicting, from all the volumes of a study,
which of a predefined set of findings its report lists.
 A natural approach builds on foundation encoders pretrained on large collections of
CT and MRI images~\cite{blankemeier2026merlin,hamamci2026generalist,pai2025ctfm,dancette2025curia,saporta2026curia2miccai,claessens2026spectre,kondepudi2026neurovfm}.
Yet most of them are pretrained and used on one volume at a time.

\begin{figure*}[t]
  \centering
  \includegraphics[width=\textwidth]{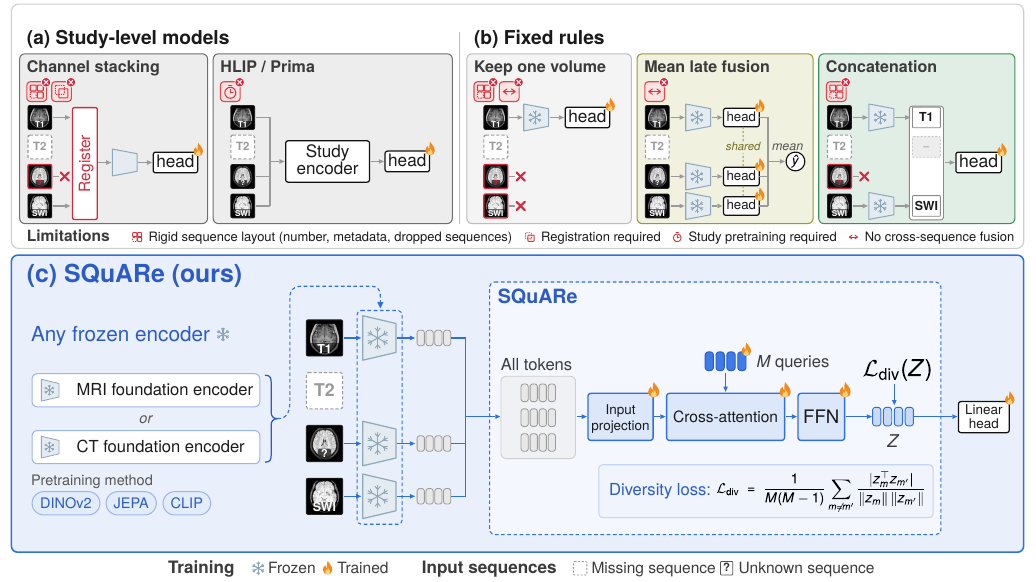}%
  \caption{\textbf{Approaches to a study-level prediction.} One brain MRI study, with T1, a volume of unknown \seq,
    SWI and no T2, goes through each approach; red icons mark each approach's limitations. (a) Models that encode all volumes jointly: \seqs stacked as channels after
    registration, or a model pretrained on whole studies. (b) Fixed rules: keep one volume, average the volumes'
    predictions, or concatenate their features in one slot per \seq. (c) \squ (Sec.~\ref{sec:readout}) on
    any frozen single-volume encoder, with its diversity loss on the outputs $Z$ of its queries. Slices from \mrrate~\cite{forithmus2026mrrate}.}
  \label{fig:teaser}
\end{figure*}

Giving these encoders a whole study is hard. A study's volumes form an unordered set of varying size. Some \seqs
are missing, the volumes are not registered, and the metadata often omit or mislabel the \seq of each
volume~\cite{salome2023mrclass,kasmanoff2023series,blankemeier2026merlin}. Labelled studies are costly, and protocols and
label lists differ between hospitals.
Models pretrained on whole studies encode all volumes jointly~\cite{zhao2026hlip,lyu2026prima} (Fig.~\ref{fig:teaser}a), but
they are few and costly, both to pretrain and at inference. Most approaches instead make the problem tractable by assuming part of it away: they keep
one volume~\cite{blankemeier2026merlin,agrawal2025pillar0,yamamoto2026totalfm}, combine the outputs of single-volume
encoders by a fixed rule (Fig.~\ref{fig:teaser}b), or stack registered \seqs as the channels of one
encoder~\cite{menze2015brats,isensee2021nnunet,liu2023m3ae} (Fig.~\ref{fig:teaser}a). Learned pooling needs
none of these assumptions, but on radiology studies it has been used to learn one pooling per
finding~\cite{kondepudi2026neurovfm}, with no shared representation, so each new finding needs a pooling of its own.
We propose \squ (Study QUery Attentive REadout), a learned pooling that turns any frozen single-volume encoder
into a study-level classifier (Fig.~\ref{fig:teaser}c). Each volume is
encoded on its own, and a set of learned queries, shared by all findings, attend to the encoder's tokens of all
volumes. A linear head then weights their outputs for each finding, so each finding can draw on the volumes that show it.
\squ makes no assumption about the study: the volumes need no registration, their number and composition are free, and
no metadata such as the \seq of a volume is required. Unlike full attention across all volumes of a study, which comes at
a quadratic cost, its cross-attention is linear in the number of tokens and thus scales to many volumes.
While cross-attention from learned queries is common in computer vision, as in Perceiver~\cite{jaegle2021perceiver}, to
our knowledge queries shared by all findings have not been used to aggregate the volumes of radiology studies. We make three contributions:
\begin{itemize}
  \item \textbf{Study-level classification from any frozen volume encoder (Sec.~\ref{sec:combine}).} With eight frozen
    encoders on brain MRI and abdominal CT, \squ ranks first among a wide range of readouts. From the single-volume
    features of models pretrained on whole studies, it outperforms their own study embeddings, by up to 3 points of
    macro AUC.
  \item \textbf{Robustness to real-world studies (Sec.~\ref{sec:robust}).} \squ never uses the \seq of a volume, so
    shuffled \seqs leave it unchanged while they drop the macro AUC of the concatenation of features from 87.2 to 76.8.
    It leads when MRI \seqs are missing, on studies with unusually few or many series and on findings it was not
    trained on. With missing CT phases, few training studies or a new dataset, it is on par with the best. Benchmarked
    against other learned poolings, it ranks first on radiology studies.
  \item \textbf{Explanations that agree with experts (Sec.~\ref{sec:volumes}).} Sharpened by our diversity loss, \squ's attention
    gives for each finding a map of the volumes and regions its prediction relies on, with no extra training (Fig.~\ref{fig:front}b).
    These maps peak inside expert lesion masks in 76\% of the studies of a public dataset, against 69\% without this
    loss and at most 64\% for other learned poolings. Its predictions also rely heavily on the \seq a
    radiologist uses for each finding (28 of 32 findings).
\end{itemize}

\section{Related work}
\label{sec:related}
\paragraph{Single-volume encoders.}
Most CT and MRI foundation encoders learn from one volume at a time. Contrastive ones pair a volume with its study's
report~\cite{blankemeier2026merlin,hamamci2026generalist,khlaut2026jolia,agrawal2025pillar0}, so many keep one series
per study, or one per finding, by a fixed rule or at
random~\cite{blankemeier2026merlin,agrawal2025pillar0,yamamoto2026totalfm}. This pairing is
coarse~\cite{khlaut2026jolia,shui2025fvlm}, and worse when the report describes a finding that appears only in another
series~\cite{blankemeier2026merlin}. Self-supervised ones learn from many \seqs, but from each volume
alone~\cite{kondepudi2026neurovfm,dancette2025curia,saporta2026curia2miccai}. Their features must then be combined over
the study.
Fixed rules are cheap, but averaging dilutes a
finding that shows on one volume, and concatenating features needs the \seq of each volume to fill
its slot. Under missing modalities, the best fusion differs from one dataset to
another~\cite{ma2022multimodal}.

\paragraph{Multi-volume models.}
Many multi-volume models register the \seqs of a study to one grid. They stack them as
channels~\cite{menze2015brats,isensee2021nnunet,liu2023m3ae}, give each its own branch or
adapter~\cite{havaei2016hemis,zhang2022mmformer,wang2023shaspec,erdur2026multimae}, or encode each scan alone and fuse the
outputs~\cite{huang2026neurojepa}. MRNet and MARS instead give each series its own network~\cite{bien2018mrnet,qiu2026mars}.
Each of these needs registered volumes, the \seq of each input, or both. Study-level models encode the whole study, after
pretraining on hundreds of thousands of studies with reports. In \hlip, the volumes attend to each other in four of its twelve layers, at a cost
quadratic in the study's tokens, and training uses a fixed number of volumes per study~\cite{zhao2026hlip}. In \prima, a transformer combines the vectors of its
series~\cite{lyu2026prima}.

\paragraph{Learned pooling.}
Learned pooling maps a set of features of any size to a fixed
output~\cite{zaheer_deepsets_2017,lee_set_transformer_2019}. Perceiver attends to large inputs of any modality with a few
learned queries~\cite{jaegle2021perceiver}. Such queries also
pool video frames or clips~\cite{alayrac2022flamingo,bardes2024vjepatmlr}, the slices of a volume~\cite{liu2026anymc3d}
and the tokens of frozen backbones~\cite{elnouby2024aim,psomas2026attentive}, and decode the labels of an
image~\cite{liu2021query2label,ridnik2023mldecoder}. A penalty on redundancy can keep their attention maps
apart~\cite{lin2017structured}.

A pathology slide poses a close problem, since its thousands of tiles are encoded one at a time and labelled only as a
whole. PRISM aggregates them with a Perceiver~\cite{shaikovski2024prism}. Attention-based multiple-instance learning
(\abmil)~\cite{ilse_attention_mil_2018} pools them with one attention map shared by all classes, \dsmil~\cite{li2021dsmil}
and CLAM~\cite{lu2021clam} with one per class, and TransMIL~\cite{shao2021transmil} after letting the tiles attend to each
other. Section~\ref{sec:ablations} tests these mechanisms on radiology studies.
In radiology, \neurovfm's probe gives each finding its own pooling over all tokens of a
study~\cite{kondepudi2026neurovfm}. Each finding then draws on the volumes that show it, but the study gets no
representation that a new list of findings could reuse. \squ lies between one map for all findings and one for each. A
few learned queries, shared by all findings and tied to no \seq, cross-attend to the frozen tokens of all volumes, and a
linear head weights their outputs for each finding. Several maps let findings on different volumes draw on different
tokens, and the outputs remain one representation of the study, which serves new findings. Learned queries have not yet
read the volumes of a radiology study together.

\section{Method}
\label{sec:method}

\paragraph{Setting.}
A CT or MRI study, one imaging examination of a patient, holds $N$ volumes $V_1,\dots,V_N$, the series that form a 3D
image. Each is acquired with one MRI sequence or at one CT contrast phase, both called \seqs here.
The labels $y\in\{0,1\}^C$ mark the findings,
the abnormalities that the report describes for the study.
A frozen single-volume encoder $f$ maps each volume $V_i$ to $n_i$ tokens of dimension
$d$, $X_i=f(V_i)\in\mathbb{R}^{n_i\times d}$. They can be any features of the encoder, from one pooled vector per volume to
\alltok, which keep where a finding lies (App.~\ref{sec:read}).

\subsection{The SQuARe readout}
\label{sec:readout}

\squ gathers the encoder's tokens of all volumes into one set, $X=[X_1;\dots;X_N]\in\mathbb{R}^{n\times d}$ with
$n=\sum_i n_i$, and reads it with $M$ learned queries, $Q\in\mathbb{R}^{M\times D}$, through one
pre-norm cross-attention block with $h$ heads (Fig.~\ref{fig:teaser}c):
\begin{align}
  \tilde Z &= Q + \mathrm{MHA}\big(\mathrm{LN}_q(Q),\,\mathrm{LN}_x(\hat X),\,\mathrm{LN}_x(\hat X)\big),
  \label{eq:square}\\
  Z &= \tilde Z + \mathrm{FFN}\big(\mathrm{LN}_z(\tilde Z)\big),
  \label{eq:ffn}
\end{align}
where $\hat X\in\mathbb{R}^{n\times D}$ is $X$ projected to a common width $D$ by a LayerNorm (LN) and a linear map
(the input projection), $\mathrm{LN}_q$, $\mathrm{LN}_x$ and $\mathrm{LN}_z$ are further LNs, and FFN is a feed-forward
block of width $2D$.
The output
$Z=[z_1;\dots;z_M]\in\mathbb{R}^{M\times D}$ holds one vector per query, and a linear head maps
their concatenation, in $\mathbb{R}^{MD}$, to $C$ logits.

\paragraph{Training.}
\squ is trained with a binary cross-entropy $\mathcal{L}_{\mathrm{BCE}}$ over the findings and a diversity loss
$\mathcal{L}_{\mathrm{div}}$, close to the disagreement term of~\cite{li2018disagreement} between attention heads. It
acts on the $M$ outputs rather than on the attention maps~\cite{lin2017structured,zhang2024acmil}, and keeps them from
collapsing onto a few directions:
\begin{align}
  \mathcal{L} &= \mathcal{L}_{\mathrm{BCE}}+\lambda\,\mathcal{L}_{\mathrm{div}},
  \label{eq:loss}\\
  \mathcal{L}_{\mathrm{div}} &= \frac{1}{M(M-1)} \sum_{m\neq m'}
  \frac{\lvert z_m^\top z_{m'}\rvert}{\lVert z_m\rVert\,\lVert z_{m'}\rVert},
  \label{eq:div}
\end{align}
where $\lambda=0.1$. The diversity loss leaves the macro AUC unchanged but
makes the attention maps more distinct and better localised (Sec.~\ref{sec:volumes}; App.~\ref{app:training} varies $\lambda$).

\paragraph{Properties.}
No token carries a volume or \seq encoding, so $Z$ is invariant to permutations of the tokens. The $Mh$
attention maps, one per query and head, are shared by all findings, and the linear head weights the $M$ outputs per
finding, so findings can rely on different volumes. With no self-attention among the tokens, \squ costs
$O(nD(d+D)+MnD)$, linear in $n$, against $O(n^2d)$ for self-attention across the study, where a typical MRI study of seven volumes holds about
11{,}000 tokens with \hlip.

\subsection{Gradient-weighted attention maps}
\label{sec:relevance}
Since the queries attend to the tokens of every volume, their attention can show what a prediction relies
on. For a finding $c$ with logit $\ell_c$, each token $t$ gets the relevance
\begin{equation}
  R_c[t] \;=\; \sum_{m=1}^{M}\sum_{k=1}^{h} a_{mkt}\,\max\!\Big(0,\,\frac{\partial \ell_c}{\partial a_{mkt}}\Big),
  \label{eq:relevance}
\end{equation}
where $a_{mkt}$ is the weight that query $m$ and head $k$ give to token $t$ in Eq.~\eqref{eq:square}. This
is the gradient-weighted attention of~\cite{chefer2021generic}, summed over queries and heads. A volume's share in a
prediction is the fraction of the relevance that falls on its tokens. On each volume's patch grid, the
token relevances form a map, which needs no further training.

\section{Experiments}
\label{sec:experiments}\label{sec:main}\label{sec:results}
Our experiments test whether \squ reads clinical studies better than the other readouts. We compare it with them, the
other learned poolings included (Sec.~\ref{sec:combine}), and test what a study-level readout needs in practice: robustness to missing and
mislabelled \seqs, learning from few studies and transferring to another dataset (Sec.~\ref{sec:robust}), and
explaining its predictions (Sec.~\ref{sec:volumes}).

\subsection{Setup}
\label{sec:setup}
We test \squ where studies vary: on brain MRI, whose \seqs show different findings, and on
abdominal CT, where the \seq of a volume is often unknown.

\begin{table}[t]
  \centering
  \caption{\textbf{Datasets and frozen encoders.} Top: datasets, with the \seqs (MRI) or contrast phases (CT:
    pre-contrast, arterial, portal-venous, delayed) of their volumes. We use the findings with a positive test study, from one list of 95 for both CT datasets. \radgenomefull is used only to evaluate the maps against its lesion masks (Sec.~\ref{sec:volumes}). Bottom:
    frozen encoders, with their pretraining method and data.}
  \label{tab:setup}\label{tab:corpora}\label{tab:encoders}
  \scriptsize
  \setlength{\tabcolsep}{3pt}
  \begin{tabular*}{\linewidth}{@{\extracolsep{\fill}}llrr@{}}
    \toprule
    Dataset & Volumes of a study & Findings & Test \\
    \midrule
    \mrrate~\cite{forithmus2026mrrate} & MRI: T1, T2, FLAIR, SWI, MRA & 37 & 5{,}550 \\
    \radgenome{}~\cite{lei2024autorgbrain} & MRI: T1, T1CE, T2, FLAIR, DWI & 4 & 1{,}007 \\
    \midrule
    \ctone{} & CT: four phases, unknown phase & 95 & 4{,}472 \\
    \cttwo{} & CT: four phases, unknown phase & 86 & 812 \\
    \bottomrule
  \end{tabular*}\\[4pt]
  \resizebox{\linewidth}{!}{%
  \begin{tabular}{@{}lllr@{}}
    \toprule
    Encoder & Pretraining & Data & Params (M) \\
    \midrule
    \hlip~\cite{zhao2026hlip} & CLIP & brain MRI, head CT & 89 \\
    \neurovfm~\cite{kondepudi2026neurovfm} & JEPA & neuro MRI, CT & 86 \\
    \prima~\cite{lyu2026prima} & CLIP & brain MRI & 57 \\
    \merlin~\cite{blankemeier2026merlin} & CLIP, EHR & abdominal CT & 118 \\
    \spectre~\cite{claessens2026spectre} & DINO, SigLIP & chest, abdominal CT & 397 \\
    \jolia~\cite{khlaut2026jolia} & CLIP & chest, abdominal CT & 22 \\
    \pillar~\cite{agrawal2025pillar0} & CLIP & abdominal CT & 79 \\
    \curia~\cite{saporta2026curia2miccai} & DINOv2 & CT, MRI slices & 86 \\
    \bottomrule
  \end{tabular}}

\end{table}

\begin{table*}[t]
  \centering
  \caption{\textbf{Study-level finding classification, coarse input.} \squ is first with every encoder, ahead of the fixed rules, the other learned poolings and the study embeddings of \hlip and \prima. Macro AUC on each test
    split, mean and standard deviation over seeds; for CT, the average of the two datasets. Best in bold, second underlined;
    --: does not apply. Avg.: mean over all columns. Rank: mean rank over all columns.
    Appendix~\ref{app:pairs} gives each CT dataset and the paired intervals.}
  \label{tab:main}
  \footnotesize
  \setlength{\tabcolsep}{4.2pt}
  \newcommand{\sd}[1]{$_{\pm#1}$}
  \begin{tabular}{lcccccccccc}
    \toprule
    & \multicolumn{3}{c}{Brain MRI (\mrrate)} & \multicolumn{5}{c}{Abdominal CT (mean of \ctone and \cttwo)} & & \\
    \cmidrule(lr){2-4}\cmidrule(lr){5-9}
    Readout & \hlip{} & \neurovfm{} & \prima{} & \pillar{} & \jolia{} & \spectre{} & \curia{} & \merlin{} & Avg. & Rank \\
    \midrule
    \multicolumn{11}{l}{\textbf{Study-level model}} \\
    \embrow\mk{cEmb}{pentagon*}{2.1pt}{0}Study embedding & 86.33\sd{.22} & -- & \underline{82.78}\sd{.18} & -- & -- & -- & -- & -- & -- & -- \\
    \midrule
    \multicolumn{11}{l}{\textbf{One vector per volume (coarse input)}} \\
    \multicolumn{11}{l}{\emph{Single-volume practice}} \\
    \mk{cProbe!85!black}{x}{2.2pt}{0}\Svprobe{} & 79.51\sd{.43} & 80.84\sd{.04} & 74.52\sd{.20} & 77.86\sd{.07} & 78.98\sd{.25} & 76.64\sd{.19} & 74.94\sd{.47} & 75.10\sd{.11} & 77.30 & 6.8 \\
    \grouprule
    \multicolumn{11}{l}{\emph{Fixed rules}} \\
    \mk{cPred}{*}{1.8pt}{0}\Meanpred{} & 83.02\sd{.20} & 81.56\sd{.23} & 79.17\sd{.04} & 81.13\sd{.07} & 80.63\sd{.15} & 79.02\sd{.10} & 76.80\sd{.67} & 77.25\sd{.05} & 79.82 & 4.8 \\
    \mk{cFeat}{triangle*}{2.1pt}{180}\Meanfeat{} & 85.78\sd{.03} & 82.71\sd{.17} & 80.14\sd{.19} & 81.97\sd{.05} & 79.97\sd{.19} & 78.15\sd{.09} & 77.09\sd{.14} & 77.39\sd{.06} & 80.40 & 4.4 \\
    \mk{cConcat}{square*}{1.7pt}{0}\Concat{} & 87.18\sd{.22} & 83.15\sd{.03} & 82.09\sd{.20} & 78.90\sd{.11} & 76.43\sd{.18} & 77.76\sd{.12} & 73.78\sd{.27} & 77.41\sd{.16} & 79.59 & 4.6 \\
    \grouprule
    \multicolumn{11}{l}{\emph{Learned pooling}} \\
    \mk{cAbmil}{triangle*}{2.1pt}{0}\abmilC{} & 85.84\sd{.19} & 83.02\sd{.11} & 80.21\sd{.16} & 82.19\sd{.13} & 79.40\sd{.34} & 78.63\sd{.38} & 76.65\sd{.19} & 76.80\sd{.22} & 80.34 & 4.4 \\
    \mk{cCta}{star}{2.4pt}{0}\Cta{} & \underline{87.34}\sd{.23} & \underline{83.98}\sd{.29} & 81.45\sd{.57} & \underline{82.71}\sd{.25} & \underline{81.35}\sd{.43} & \underline{79.64}\sd{.28} & \underline{77.76}\sd{.44} & \underline{78.40}\sd{.22} & \underline{81.58} & \underline{2.1} \\
    \grouprule
    \sqrow \mk{cSq}{diamond*}{2.4pt}{0}\squC{} & \textbf{88.23}\sd{.14} & \textbf{85.05}\sd{.19} & \textbf{83.27}\sd{.20} & \textbf{82.96}\sd{.22} & \textbf{81.82}\sd{.37} & \textbf{80.46}\sd{.12} & \textbf{79.44}\sd{.21} & \textbf{78.77}\sd{.11} & \textbf{82.50} & \textbf{1.0} \\  %
    \bottomrule
  \end{tabular}

\end{table*}

\paragraph{Datasets.}
Table~\ref{tab:setup} lists the datasets, and App.~\ref{app:corpora} details them and defines series and \seqs. \mrrate is a
public dataset of 98{,}334 brain and spine MRI studies, and \radgenomefull a public brain MRI dataset of 1{,}007 studies
with lesion masks segmented by experts. \ctone and
\cttwo are private datasets of abdominal CT studies, one multi-site and one from a single site.
They hold
22{,}390 and 8{,}118 studies.
The three main datasets are split by patient, and a language model
extracts their findings from the reports. On
CT, we drop series that are not volumes, such as localisers and reformats.

\paragraph{Encoders.}
Table~\ref{tab:setup} lists the eight frozen encoders, and App.~\ref{app:encoders} the vector we take from each. We
run the study-level models \hlip~\cite{zhao2026hlip} and \prima~\cite{lyu2026prima} on each volume separately, as single-volume encoders, and compare \squ on these
features with their own study embeddings. \hlip comes from a released checkpoint not trained on \mrrate, and \prima
runs without series names.
\paragraph{Baselines.}
A readout turns the frozen features of a study's volumes into its predictions. As no practice is established for
reading a study's volumes together, we compare \squ with the single-volume practice and with every approach of
Sec.~\ref{sec:related} that works from frozen single-volume features. \Svprobe scores a study with a linear probe on one of its volumes: a T1 on MRI, the one \seq every study holds, and on CT
the portal-venous volume, or a random one when the study has none. \Meanpred averages a probe's predictions
over the volumes. \Meanfeat feeds the mean of the volume vectors to a linear head, and \concat gives each
\seq its own slot before a linear head. Gated \abmil~\cite{ilse_attention_mil_2018} weights each token once for all
findings, and \cta, \neurovfm's probe~\cite{kondepudi2026neurovfm}, learns one pooling per finding. On MRI, we also probe the study embeddings of \hlip and
\prima.
Channel stacking needs registered volumes. Clinical studies do not come registered, and registration is heavy and
imprecise, so we leave this approach out. All readouts are compared on one vector per volume, the coarse input.
As an extension, run on five encoders since these tokens are too large to cache, \abmil and \squ
also take \alltok as input, the fine input (\squF, \abmilF). The learned poolings keep
their usual size, smaller than \squ's, and \squ still leads them at its size (Sec.~\ref{sec:combine}).
App.~\ref{app:training} details each readout.

\paragraph{Protocol.}
Every readout trains with Adam~\cite{kingma2015adam} and tunes its
learning rate and training length on the validation macro AUC. \squ uses one configuration ($M=4$ queries, $h=16$ heads, $D=768$; 5.4 to 5.9\,M parameters) for every encoder, dataset and
input, chosen on \mrrate's validation set and never tuned on CT. Each result averages up to three converged seeds.
We report the macro AUC ($\times 100$) over the findings present in the test set.
Appendices~\ref{app:training} and~\ref{app:pairs} give the configuration, grids, budgets, seed rule and paired bootstrap
intervals.

\subsection{Study-level classification}%
\label{sec:combine}
\begin{table}[t]
  \centering
  \caption{\textbf{Study-level finding classification, fine input.} Macro AUC on five encoders, mean and standard
    deviation over seeds; CT: mean of two datasets.}
  \label{tab:mainfine}
  \footnotesize
  \setlength{\tabcolsep}{1.45pt}%
  \newcommand{\sd}[1]{$_{\pm#1}$}
  \begin{tabular}{lccccc}
    \toprule
    & \multicolumn{3}{c}{Brain MRI} & \multicolumn{2}{c}{Abdominal CT} \\
    \cmidrule(lr){2-4}\cmidrule(lr){5-6}
    Readout & \hlip{} & \neurovfm{} & \prima{} & \jolia{} & \merlin{} \\
    \midrule
    \mk{cAbmilTok}{triangle*}{2.1pt}{0}\abmilF{} & 88.02\sd{.04} & 86.07\sd{.15} & 78.42\sd{.81} & 74.90\sd{1.02} & 77.75\sd{.16} \\
    \sqrow \mk{cSqTok}{diamond*}{2.4pt}{0}\squF{} & \textbf{89.34}\sd{.15} & \textbf{87.82}\sd{.04} & \textbf{82.68}\sd{.36} & \textbf{79.24}\sd{.27} & \textbf{80.12}\sd{.21} \\
    \bottomrule
  \end{tabular}
\end{table}
\begin{table}[t]
  \centering
  \caption{\textbf{Learned poolings against a study-level readout's needs.} \squ leads across real-world settings, passed only on Transfer, by 0.1 point at most. Macro AUC, except Lesion. All, T1, T2: \mrrate
    with all \seqs or with T1 and T2 only. Transfer: the same findings on \cttwo, with a pooling trained on \ctone, frozen
    under a new linear head (mean of four encoders). New: new findings, each half of the 37 read by a pooling trained on
    the other half, frozen likewise. Atypical: the 542 \mrrate studies with at most 3 or at least 13 series. Lesion: share
    of the RadGenome studies whose map peaks in the lesion. Fine: \hlip's patch tokens, at \squ's size, except \abmil
    ($M=4$), at 0.9\,M parameters, and the transformer$^\ast$, on one vector per volume. Coarse: one vector per volume, at
    default sizes. --: does not apply, ranked last.}
  \label{tab:pooling}
  \footnotesize
  \setlength{\tabcolsep}{1.3pt}%
  \begin{tabular}{lccccccc}
    \toprule
    Pooling & All & T1, T2 & Transfer & New & Atypical & Lesion & Rank \\
    {\scriptsize\color{black!55} Input} & {\scriptsize\color{black!55} fine} & {\scriptsize\color{black!55} fine} &
    {\scriptsize\color{black!55} coarse} & {\scriptsize\color{black!55} coarse} & {\scriptsize\color{black!55} fine} &
    {\scriptsize\color{black!55} fine} & \\
    \midrule
    \sqrow \sqname{} & \textbf{89.34} & \textbf{87.53} & 80.60 & \textbf{87.85} & \textbf{86.08} & \textbf{76} & \textbf{1.3} \\
    \grouprule
    \abmil, $M=1$ & 87.74 & 86.32 & 79.17 & 85.41 & 84.66 & 38 & 4.5 \\
    \abmil, $M=4$ & \underline{88.42} & \underline{86.63} & 79.33 & 87.13 & \underline{85.98} & \underline{64} & \underline{2.5} \\
    \dsmil{} & 87.44 & 86.15 & 79.07 & 86.75 & 84.71 & 39 & 4.5 \\
    \Cta{} & 87.33 & 86.03 & \underline{80.67} & -- & 84.40 & 45 & 4.8 \\
    Transformer$^\ast$ & 87.80 & 86.13 & \textbf{80.70} & \underline{87.20} & 85.80 & -- & 3.3 \\
    \bottomrule
  \end{tabular}
\end{table}

\squ is the best readout overall (Table~\ref{tab:main}) and outperforms both usual practices, keeping one volume
and pretraining on whole studies. On \mrrate, \squC reaches a macro AUC of 88.2 against 79.5 for one T1 volume. From the
frozen single-volume outputs of \hlip and \prima, it beats \hlip's study embedding, even probed by an MLP of its
size (App.~\ref{app:results}), and \prima's (83.3 against 82.8).
Among the readouts of the same features, \squ is first with every encoder, whatever its pretraining (CLIP, DINO or JEPA; Table~\ref{tab:main}). Its mean rank is 1.0,
against 2.1 at best for the others. Using \alltok extends its lead with \hlip, \neurovfm and \merlin, but not
with \prima or \jolia (Table~\ref{tab:mainfine}).
The best competing readout changes with the encoder, a fixed rule with some and a learned pooling with the rest, and the
wrong fixed rule can cost more than 4 points. App.~\ref{app:pairs} details each of the 13 encoder-dataset pairs. \squ is
first on 11 of them, and its paired interval excludes zero against each fixed rule with \hlip, \neurovfm and \prima and
on every \ctone pair.
\paragraph{Other learned poolings.}
\label{sec:ablations}
\squ is also the strongest learned pooling. \abmil stays below it in every column of
Tables~\ref{tab:main} and~\ref{tab:mainfine}, and on patch tokens even with four branches (88.4, against 89.3 for
\squF). No other pooling of Table~\ref{tab:pooling} reaches its accuracy, the small transformer over volume
vectors included. Shrunk to 0.21\,M, \squ still leads \abmilF at 0.23\,M by 0.9 points
(App.~\ref{app:results}). \Cta ranks second in Table~\ref{tab:main}, but it leads \squC only with two encoders on
\ctone, by 0.2 points at most, and \squC's paired interval lies above zero against it on 8 of the 13 pairs
(App.~\ref{app:pairs}). Over all the needs of Table~\ref{tab:pooling}, discussed in Secs.~\ref{sec:robust}
and~\ref{sec:volumes}, \squ ranks first.

\subsection{Robustness and transfer on clinical studies}%
\label{sec:robust}

Clinical studies vary, and a study-level readout must take each as acquired: a third of \mrrate's test studies lack SWI (App.~\ref{app:corpora}),
and most \ctone studies hold volumes of unknown \seq. A readout used in practice meets such studies every day, so its
accuracy must hold on them, not only on complete studies.

\begin{figure}[t]
  \centering
  \includegraphics[width=\linewidth]{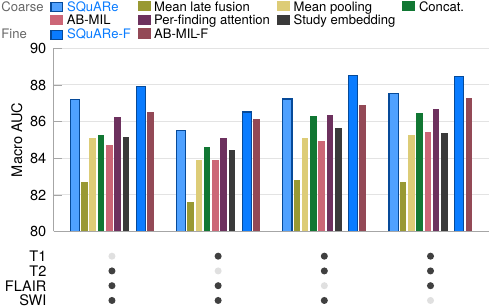}
  \caption{\textbf{\Seqs available at test time} on \mrrate. Macro AUC when one \seq is removed from the test studies
    (dark dots: \seqs kept) with all readouts applied to \hlip (volume-per-volume encoding).}
  \label{fig:missing}
\end{figure}

\paragraph{Missing \seqs.}
Protocols differ between sites and some \seqs are skipped, so a study often lacks a \seq that the readout saw in
training. We remove \seqs from the test studies, with readouts trained on all of them
(App.~\ref{app:robust} also removes them in training). \squF leads on every subset we test
(Fig.~\ref{fig:missing}; more subsets in App.~\ref{app:robust}). With T1 and T2 alone, the other learned poolings, run at \squ's size, stay below it too
(Table~\ref{tab:pooling}). \squC leads the
readouts of one vector per volume down to T1 and T2. On T1 alone, all lie within 79.4 to 81.5, \cta first.
On \ctone, removing a \seq, or keeping only the volumes of known or of unknown \seq, leaves \squ ahead of the fixed
rules and \abmil in 22 of the 25 settings of encoder and condition, and ahead of \cta in 13
(App.~\ref{app:robust}).
Which findings a missing \seq hurts agrees with a radiologist's reading of them (Sec.~\ref{sec:volumes}).

\begin{figure}[t]
  \centering
  \includegraphics[width=\linewidth]{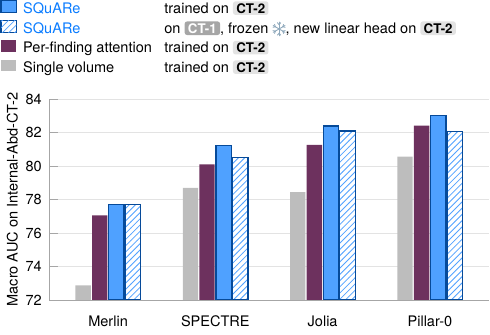}
  \caption{\textbf{Transfer from \ctone (\ctones) to \cttwo (\cttwos).} Macro AUC on \cttwo, one vector per volume,
    encoders sorted by AUC.}
  \label{fig:transfer}
\end{figure}

\label{sec:transfer}
\paragraph{Transfer to other datasets and findings.}
A readout trained at one site should serve another, and new findings, with little new training.
\squ's outputs form a study representation that transfers to another dataset with a new
linear head alone (Fig.~\ref{fig:transfer}). Trained on \ctone, then frozen, \squ stays within 1.0 point of
its version trained on \cttwo with the four encoders tested
(App.~\ref{app:ood}). With \jolia, \spectre and \merlin, it beats every other readout trained on \cttwo.
Frozen in the same way, \cta and the transformer transfer on par with it (Table~\ref{tab:pooling}). As its queries
are shared by all findings, \squ's frozen block also serves findings it was never trained on, as well as a block
trained on them and ahead of every other pooling (87.8, Fig.~\ref{fig:unseen}), while \cta has no pooling for such
findings.

\begin{figure}[t]
  \centering
  \includegraphics[width=\linewidth]{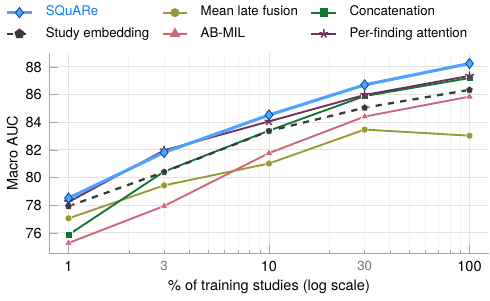}
  \caption{\textbf{Data efficiency} on \mrrate with \hlip. \squ leads at every fraction, on par with \cta at 3\%. Macro AUC against the fraction of
    training studies (log scale).}
  \label{fig:regime}
\end{figure}

\label{sec:data}
\paragraph{Data efficiency.}
Labelling studies is costly, and a new site or finding often starts with few labelled studies.
Trained on 1 to 100\% of \mrrate's training studies,
\squ leads at every fraction, or comes level with \cta with 1 to 3\% (Fig.~\ref{fig:regime}).
\paragraph{Unreliable \seqs and atypical studies.}
Mislabelled \seqs, common in clinical metadata, cannot mislead \squ, which never uses them, whereas \concat loses
10 to 12 points when we move \mrrate's test volumes to the wrong slots, by a fixed shift of the \seqs or a shuffle within
each study (App.~\ref{app:robust}).
Studies with unusually few or many series are rare, and a readout should not depend on a usual composition. When we
group the test studies by their number of series, \squC's lead over \meanpred and \concat is widest on the atypical
ones, with at most 3 or at least 13 (App.~\ref{app:robust}). On them, \squF also tops the other learned poolings of
Table~\ref{tab:pooling}, with \abmil ($M=4$) and the transformer on par.

\subsection{Explainability}
\label{sec:volumes}

\begin{figure}[t]
  \centering
  \includegraphics[width=\linewidth]{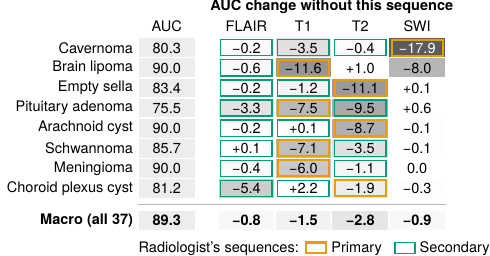}
  \caption{\textbf{Agreement between \squF's \seq usage and the radiologist's reading for several findings.} Left: \squF's
    AUC with all acquired \seqs. Right: the change in AUC when one \seq is removed at test time (darker: larger loss).
    \radmainbox{} highlights the radiologist's primary \seq, used to diagnose the finding, and \radusebox{} the secondary
    ones. We report the eight brain findings that lose the most when one \seq is removed, and the macro AUC over all 37
    findings (full figure: Fig.~\ref{fig:findings}, App.~\ref{app:maps}).}
  \label{fig:findings_main}
\end{figure}

\begin{table}[t]
  \centering
  \caption{\textbf{Lesion hit rate of the maps} on \radgenomefull (511 studies, Sec.~\ref{sec:volumes}), for \squF trained
    on \mrrate. A map hits when the centre of its top token falls in the expert lesion mask, or within 10\,mm of it.
    \squF hits in 76\% of the studies, against 69\% without the diversity loss and 61\% for the highest-intensity
    tokens. The probe, trained on the masks, is an upper reference. Other learned poolings: Table~\ref{tab:pooling}; all
    maps: App.~\ref{app:maps}.}
  \label{tab:peak}
  \footnotesize
  \setlength{\tabcolsep}{5pt}
  \begin{tabular}{lcc}
    \toprule
    & \multicolumn{2}{c}{Hit rate (\% of studies)} \\
    \cmidrule(lr){2-3}
    Map & In the lesion & Within 10\,mm \\
    \midrule
    \sqrow \textcolor{cSqText}{\textbf{\squF}} & \textbf{76} & \textbf{96} \\
    \squF, no diversity loss & \underline{69} & \underline{94} \\  %
    \grouprule
    \multicolumn{3}{l}{\emph{Dedicated to localisation}} \\
    Probe trained on the masks & 82 & 99 \\
    \grouprule
    \multicolumn{3}{l}{\emph{Without a readout}} \\
    Highest-intensity tokens & 61 & 67 \\
    Random tissue token & 5 & 15 \\
    \bottomrule
  \end{tabular}
\end{table}

\squ shows what each prediction relies on, so a radiologist can check it (Fig.~\ref{fig:front}b; more maps, failures included, in App.~\ref{app:maps}). Its
relevance (Sec.~\ref{sec:relevance}) gives each volume's and token's share of a prediction.
We check them against a radiologist's reading and expert lesion masks, and test that
predictions depend on what the maps show.

\begin{figure}[t]
  \centering
  \includegraphics[width=113.15bp]{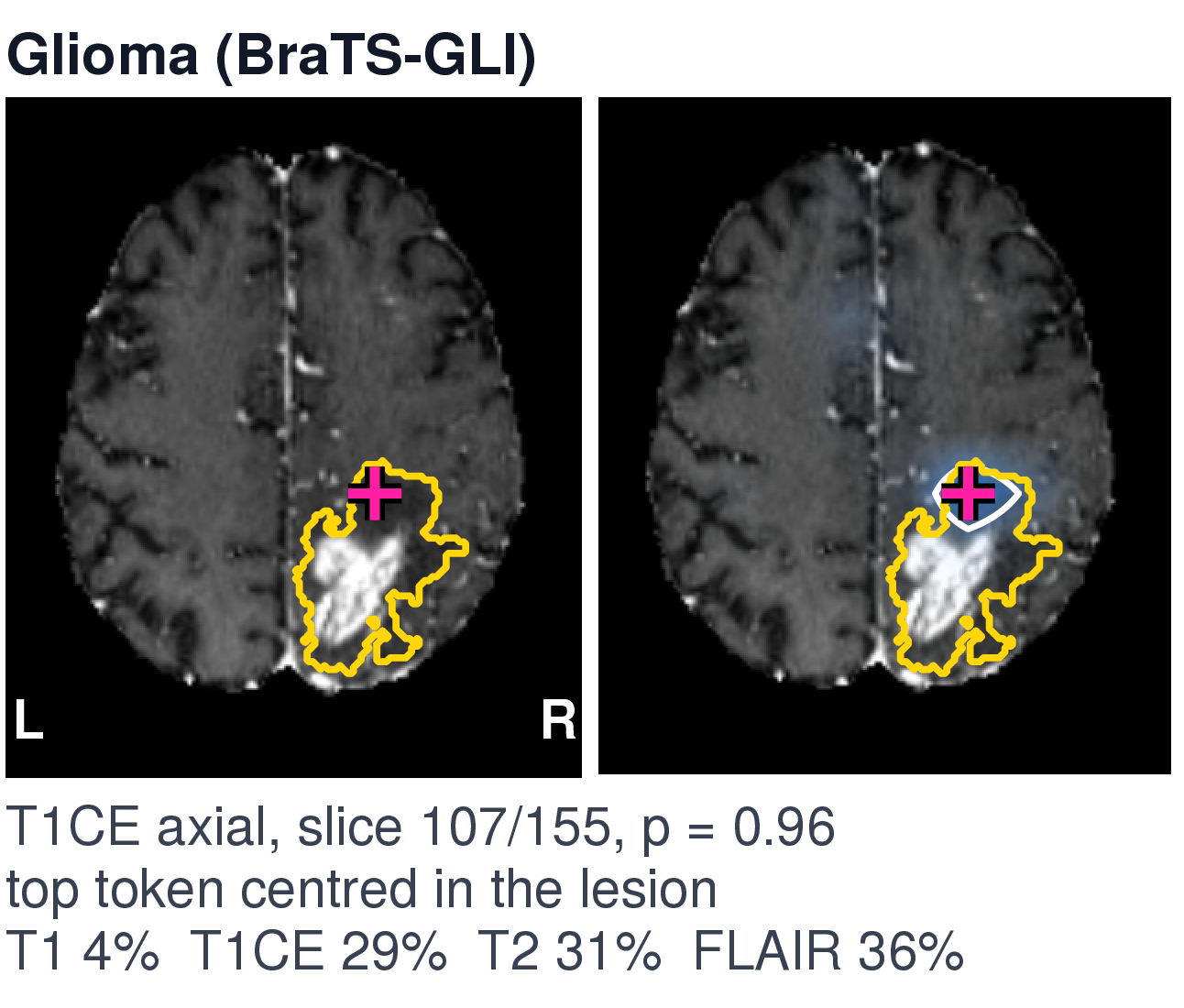}\hspace{4pt}%
  \includegraphics[width=114.61bp]{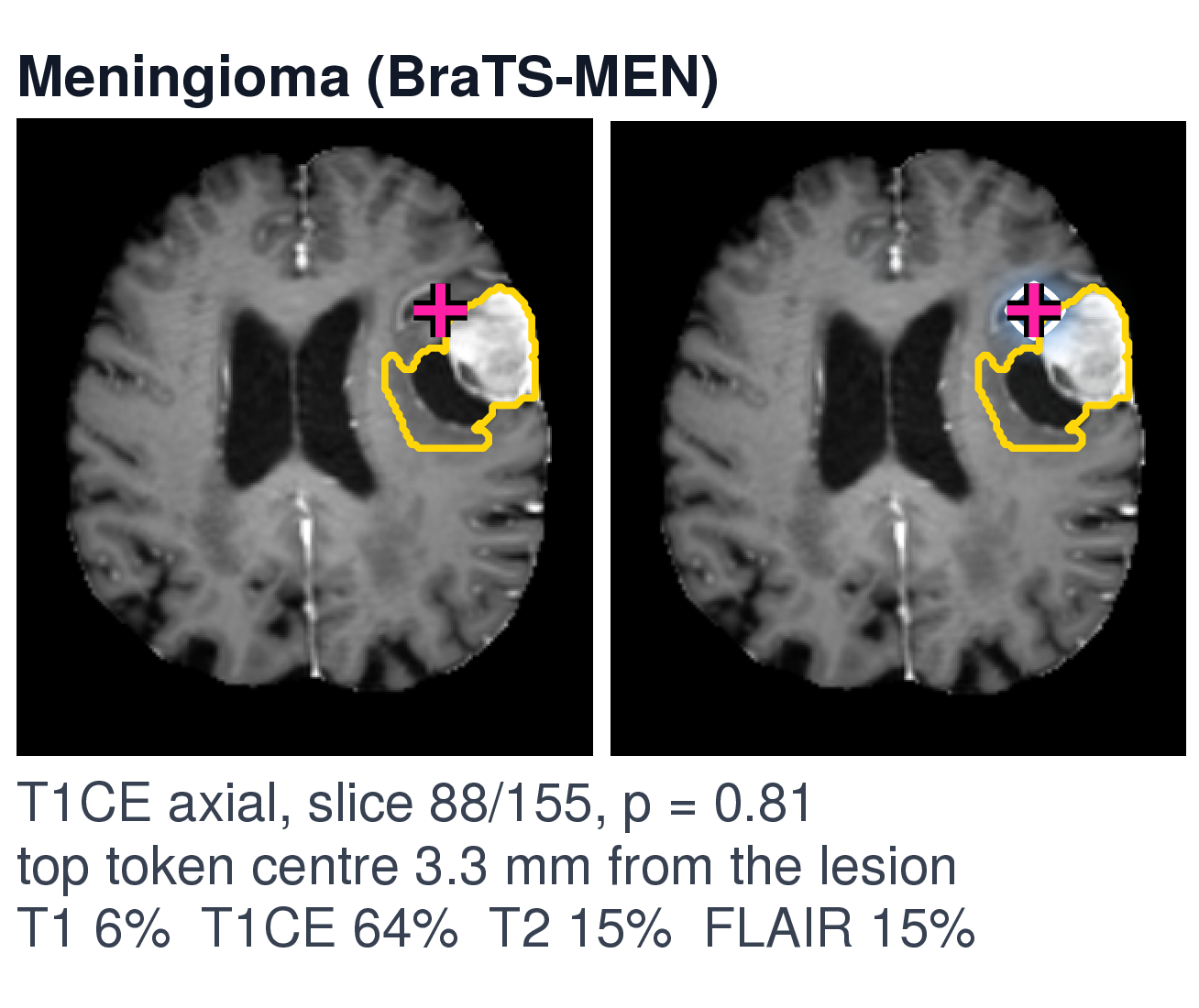}\\[3pt]
  \includegraphics[width=113.87bp]{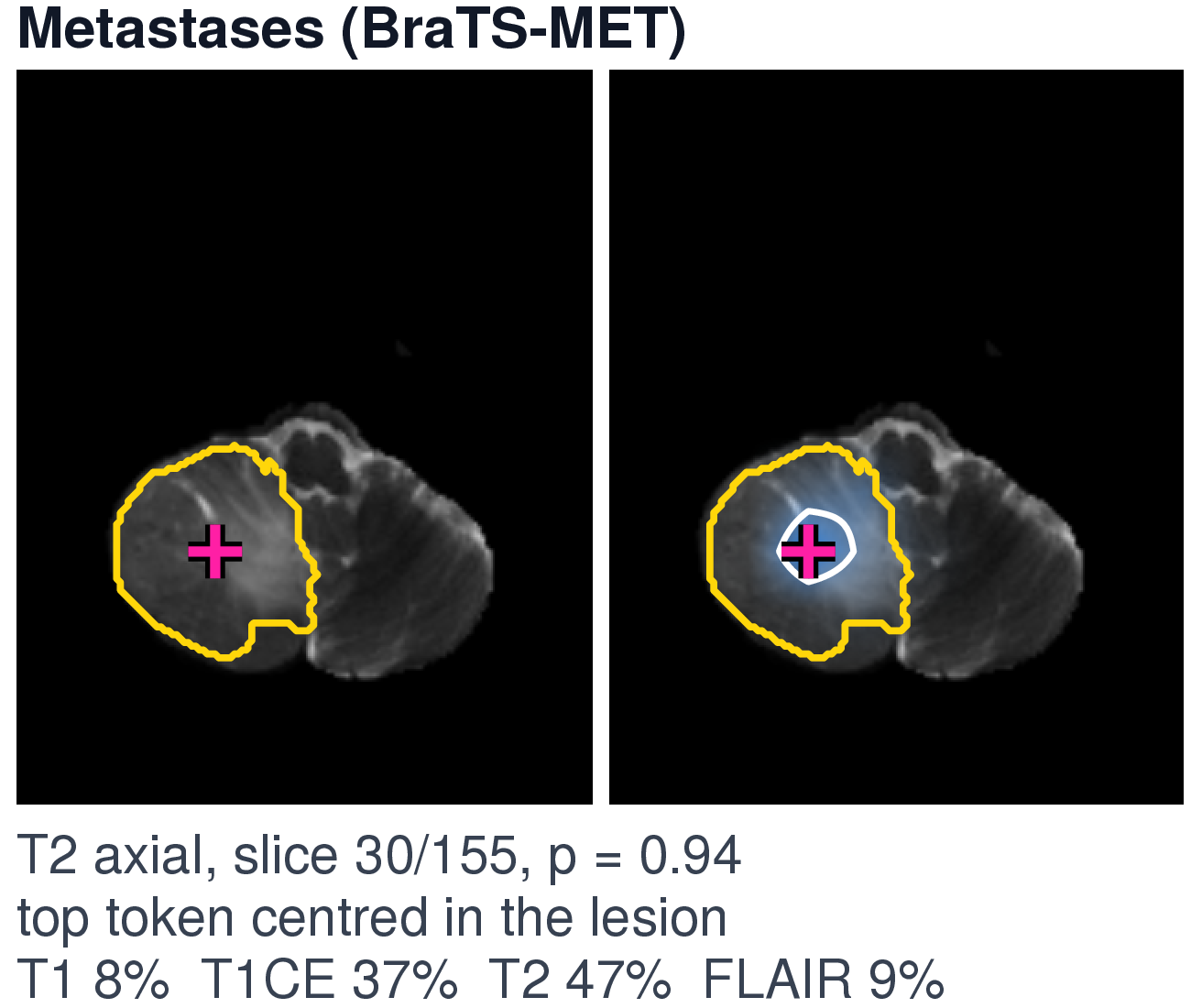}\hspace{4pt}%
  \begin{tikzpicture}[baseline=(img.base)]
    \node[inner sep=0pt] (img) {\includegraphics[width=113.15bp]{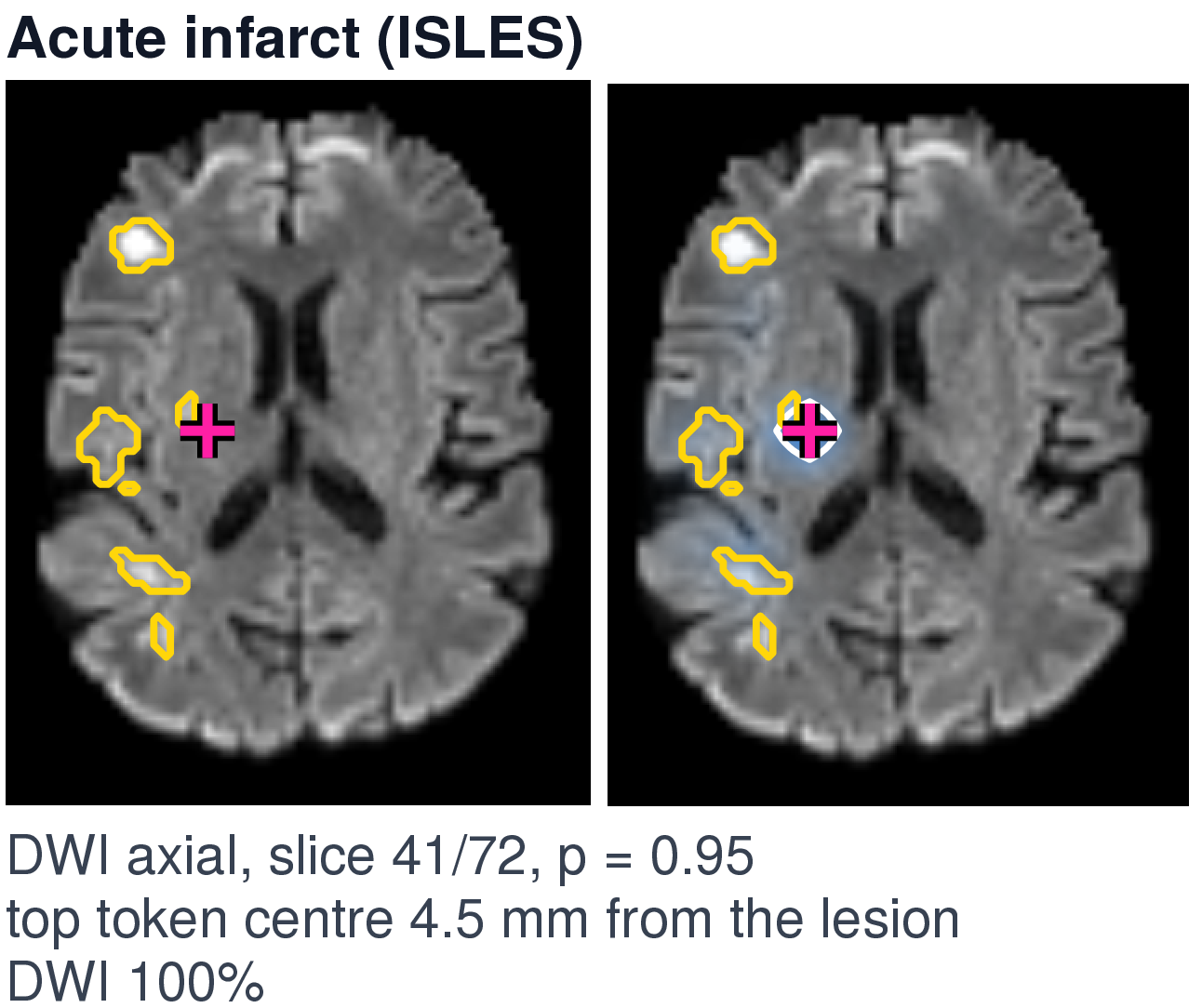}};
    \draw[cSqMain, line width=0.9pt, rounded corners=1.5pt] ([shift={(-1.5pt,-1.5pt)}]img.south west) rectangle ([shift={(1.5pt,1.5pt)}]img.north east);
  \end{tikzpicture}\\[3pt]
  \includegraphics[width=106.58bp]{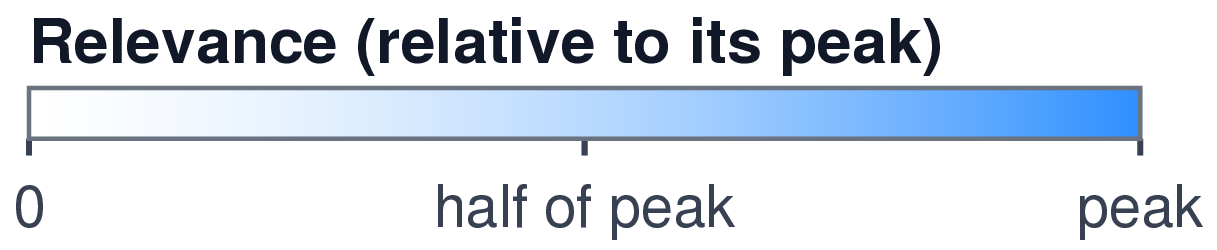}\hspace{10pt}%
  \includegraphics[width=70.81bp]{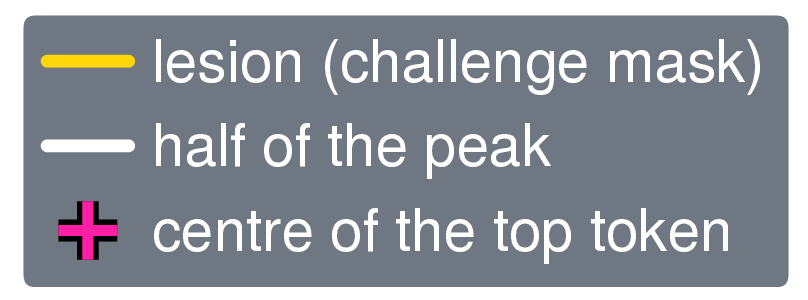}
  \caption{\textbf{Out of distribution: agreement between relevance maps and expert lesion masks.} We train \squF on
    \mrrate and evaluate it zero-shot on \radgenomefull. Blue frame: the infarct, seen on DWI, a \seq never seen in
    training on \mrrate, is well localised. The centre of \squ's top token is shown with a cross, and the relevance is
    highlighted with a blue overlay. Yellow: the experts' segmentation. Slices: BraTS and ISLES 2022 studies of
    \radgenome~\cite{lei2024autorgbrain}.}
  \label{fig:rg_examples}
\end{figure}

\paragraph{\Seqs.}
We asked a radiologist on which \seq each finding is diagnosed and which other \seqs show it (App.~\ref{app:maps}).
Removing the \seq of diagnosis at test time should hurt \squ most, although it is never told the \seqs of the volumes. Figure~\ref{fig:findings_main} confirms it. Without SWI, the AUC of the cavernous
haemangioma (cavernoma) falls from 80.3 to 62.4, and for 28 of the 32 findings diagnosed on T1, T2, FLAIR or SWI,
the \seq of diagnosis is one of the two whose removal lowers \squ's AUC the most.
The maps point the same way, since the \seq that holds most of a positive's relevance is the most harmful one
to remove in 62\% of the detected positives, against 34\% for the largest \seq.
\paragraph{Expert lesion masks.}
With \alltok, relevance also locates each prediction within a volume. On
\mrrate, a token spans $14\times14\times22.5$\,mm, so we test whether a map peaks in the
lesion. We do so on \radgenomefull, whose public challenge studies come with lesions that experts
segmented: gliomas, meningiomas and metastases (BraTS~\cite{menze2015brats,bakas2017tcga,baid2021brats,labella2023bratsmen,moawad2023bratsmet,karargyris2023medperf}),
infarcts (ISLES~\cite{hernandez2022isles}), with white-matter hyperintensities (WMH~\cite{kuijf2019wmh}) as
negatives. We apply the frozen readouts, trained on \mrrate, out of distribution: the infarcts, for instance, are
seen on DWI, which \mrrate does not hold (Fig.~\ref{fig:rg_examples}). We keep the studies that every readout detects and
whose lesion fills at least half of one token. The centre of \squ's most relevant token falls in the lesion in 76\% of them and
within 10\,mm of it in 96\%, more often than for the highest-intensity tokens or a random tissue token
(Table~\ref{tab:peak}, Fig.~\ref{fig:rg_examples}), and than for any other learned pooling (Table~\ref{tab:pooling}).
At \squ's size, the maps of \abmil, which keeps one map for all findings, and \dsmil, which ties each finding to its
top-scoring token, peak in the lesion half as often (38\% and 39\%). The maps of \cta and of \abmil ($M=4$) peak in
the lesion in 45\% and 64\% of the studies.
A linear probe trained on \hlip's patch tokens with the
masks themselves, an upper reference, reaches 82\% (App.~\ref{app:maps}). Removing the tokens that overlap the
lesion lowers \squ's probability from 0.90 to 0.65, whereas as many random tissue tokens leave it unchanged.
Without the diversity loss, the four outputs become nearly collinear (mean $|\cos|$ 0.90 against 0.09) and the maps
of the four queries more alike (correlation 0.72 against 0.33). These maps peak in the lesion less often (69\% against
76\%, Table~\ref{tab:peak}), while the macro AUC stays within noise (89.1 against 89.3, App.~\ref{app:training}).

\begin{figure}[t]
  \centering
  \includegraphics[width=\linewidth]{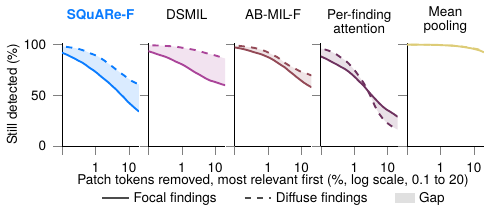}
  \caption{\textbf{Removing tokens until the finding is no longer detected.} \squF's map flips focal findings before
    diffuse ones, as a faithful map should. Share of detected positives still detected as patch tokens leave each readout's input in the order of its own map. On
    \mrrate, positives that every readout detects: 1,216 of 23 focal and 1,295 of 3 diffuse findings, classed by a radiologist.}
  \label{fig:flip}
\end{figure}

\paragraph{Faithfulness.}
The prediction depends on what the maps show. For each detected positive, we remove tokens in
the order of the map until the probability falls below 0.5.
A map that follows the evidence should flip focal findings, which rest on few tokens, sooner than diffuse ones,
as a radiologist classed them beforehand (Fig.~\ref{fig:flip}). \squ's maps do: once 4\% of a study's tokens are
gone, 56\% of the focal positives remain, against 75\% of the diffuse ones, while random removal leaves nearly all
positives detected (Fig.~\ref{fig:flip_more}). The maps of \abmilF and \dsmil flip focal findings later and those of
\meanfeat hardly at all, while those of \cta flip diffuse ones first, as if its predictions rested on a few tokens
whatever the finding's extent.

\section{Conclusion}
\label{sec:conclusion}
\squ treats a study as a set of tokens, so a frozen volume encoder handles clinical studies as acquired,
unregistered and with \seqs missing or mislabelled. On such studies it is the best choice among the approaches we test, study embeddings
included, with no rule to choose per encoder, and any better encoder can be plugged in. A new linear head carries its trained block to
another dataset and new findings. Its maps
fall where they make sense, mostly on the lesion behind a finding and on \seqs that show it.
\paragraph{Limitations.}
\label{sec:limits}
\squ is bounded by the quality of its frozen encoder.
\Alltok help with \hlip, \neurovfm and \merlin, leave \prima on par, and lower the AUC with \jolia, whose three
scales give about 33{,}000 tokens per volume. Too large to cache, they were not run with every encoder.
Most analyses use one encoder on one MRI dataset, the explanations were checked against one radiologist's reading and
one dataset of lesion masks, the CT datasets are private, and the labels come from reports through a language model.
Like any classifier, \squ needs prospective clinical validation and should support a radiologist's reading, not
replace it.
\paragraph{Outlook.}
\squ's cost, linear in the number of tokens, makes it a natural head through which encoders could be fine-tuned on
whole studies. Its outputs could feed retrieval or report generation, and a patient's prior studies could join the
set, each volume tagged with its date, to follow a finding over time. Dense tasks such as segmentation would need a
finer readout.
 \section*{Acknowledgements}
We thank L\'eo Machado for their help with this work. This work was granted access to the HPC resources of
IDRIS (Jean Zay supercomputer) under the allocation A0201017510 made by GENCI.

\bibliographystyle{unsrtnat}
\clearpage

\maketitlesupplementary
\appendix
\renewcommand{\ctone}{\mbox{Internal-Abd-CT-1}\xspace}
\renewcommand{\cttwo}{\mbox{Internal-Abd-CT-2}\xspace}
\renewcommand{\curia}{\mbox{Curia-2-b}\xspace}

\section{Datasets}
\label{app:corpora}

\begin{figure*}[t]
  \centering
  \includegraphics[width=\textwidth]{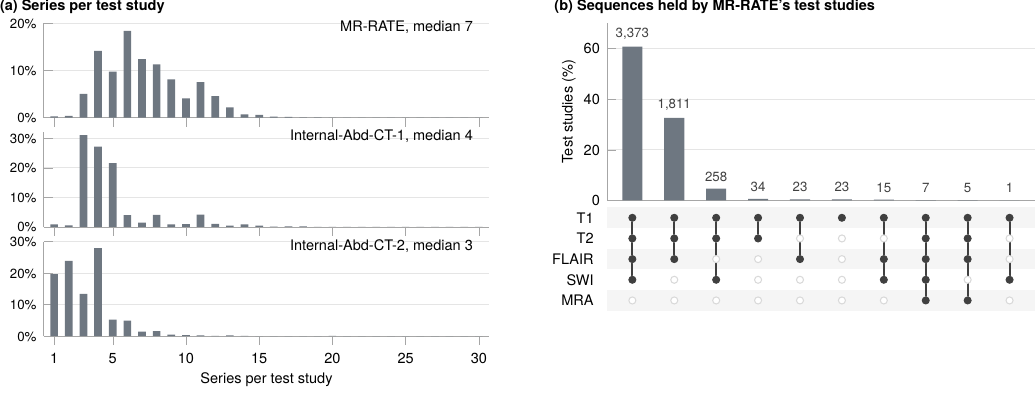}
  \caption{\textbf{Composition of the test studies.} (a) Series per study. (b) \mrrate's test studies
    by set of \seqs. \ctone and \cttwo: volumes only.}
  \label{fig:composition}
\end{figure*}

Figure~\ref{fig:composition} shows the number of series per test study: a median of 7 on \mrrate, and of 4
and 3 volumes on \ctone and \cttwo. Every \mbox{\mrrate} test study has a T1 volume, and 60.8\% have exactly T1, T2,
FLAIR and SWI volumes, 32.6\% exactly T1, T2 and FLAIR, and 4.6\% exactly T1, T2 and SWI, so 34\% (1{,}896)
lack SWI. MRA appears in 12 studies.

\paragraph{Series, volumes and \seqs.}
A study is stored as series, mostly volumes (3D images), but it also contains localisers and 2D reformats. We
use ``\seq'' for the MRI sequence or CT contrast phase of a volume. On MRI, T1 and T2 weight the signal by two relaxation
times of tissue, and FLAIR is a T2 whose fluid signal is suppressed. SWI shows blood products and calcium, MRA the
flowing blood of the vessels, T1CE a T1 after a contrast agent, and DWI the diffusion of water, restricted in an acute
infarct. On CT, the phases are pre-contrast, arterial, portal-venous and delayed.

\paragraph{\mrrate.}
\mbox{\mrrate}'s official splits are drawn by patient. We test on 5{,}550 of its 5{,}568 test studies, as the
other 18 have no report, and train and validate on 88{,}581 of the 88{,}985 and 3{,}764 of the 3{,}781 studies of
its train and validation splits. Of the test studies, 5{,}440 cover the head alone and 110 also the spine.
The \mrrate slices in our figures are shown with its
providers' permission.

\paragraph{\radgenomefull.}
It gathers 1{,}007 brain MRI studies from public challenges, with expert lesion masks: gliomas, meningiomas and
metastases from BraTS, infarcts from ISLES 2022, and white-matter hyperintensities from WMH, used as negatives.
Each source cohort holds one disease, and the source shows in the images themselves (skull stripping,
resolution), so a study's source gives its class away. We therefore train nothing on \radgenome: the readouts
trained on \mrrate are applied as they are, to test where their maps fall (Sec.~\ref{sec:volumes} and
App.~\ref{app:maps}).

\paragraph{\ctone and -2.}
\ctone and \cttwo hold 22{,}390 and 8{,}118 abdominal CT studies with their reports, most of them of the abdomen
and pelvis. The reports of \ctone state 29 observations on average, normal or abnormal, and 39\% of these are
abnormal: only 2\% of the reports state no abnormal finding, and about half compare the study with a prior one.
Those of \cttwo state 15 observations on average, mostly normal, and 30\% of them state no abnormal finding. The
transfer of Sec.~\ref{sec:transfer} thus goes to studies with far fewer abnormal findings.
The two datasets share one list of 95 findings.
\ctone is multi-site and \cttwo comes from a single site. Each is split by patient, into 15{,}685, 2{,}233 and 4{,}472
training, validation and test studies for \ctone, and 6{,}497, 809 and 812 for \cttwo.

We keep only the series that are volumes, 21{,}748 of
\ctone's 28{,}061 test series, since some encoders cannot use the others. A study can hold several reconstructions of one phase,
with different kernels or slice thicknesses, and we keep up to eight per phase. The phase of a volume comes from
fixed rules on its series description, and is unknown when the rules cannot assign one. This happens often:
79\% of \ctone's test studies have a volume of unknown phase, and 47\% have no volume of known phase.

\paragraph{Label extraction.}
On the three main datasets, a language model extracts the findings from the reports, Qwen3.5-35B-A3B for \mrrate,
as released, and GPT-5.2 for \ctone and \cttwo. Negated mentions count as negative, and uncertain or suspected ones as positive.
\section{Encoders}
\label{app:encoders}

Table~\ref{tab:setup} lists the eight encoders. Each item below says how an encoder is built, then gives the vector
of the coarse input, one per volume, and the tokens of the fine input for the five encoders of
Table~\ref{tab:mainfine}. \squ can also take earlier layers, or features before a projection head, which
App.~\ref{sec:read} compares.
{\setlength{\leftmargini}{1em}\begin{itemize}\setlength{\itemsep}{1pt}\setlength{\parskip}{0pt}
\item \hlip: a ViT-B trained with reports and with attention across the volumes of a study, which gives its study
embedding. We load its released checkpoint (\texttt{clip-vit\_base-scan\_study-\allowbreak dualdinotxt1568} on Hugging Face),
published before its authors added \mbox{\mrrate} to their training data, and run it on each volume alone. Coarse:
after its image-side head, a linear map of [CLS; patch mean] (768). Fine: the CLS token and the 1{,}568 patch
tokens, before the head (768).
\item \neurovfm: a volumetric encoder trained without text, with no CLS token. Coarse: the mean of its output
tokens (768). Fine: all its output tokens (768).
\item \prima: a 3D VQ-VAE tokenises each volume, and a sequence transformer encodes it with the name of its series,
which we set to unknown. A study transformer then combines the \seqs of a study with its description, to give its
study embedding, and the model is trained with reports on 221{,}147 brain MRI studies. Coarse: the sequence
transformer's output (1{,}024). Fine: its patch tokens (289), read alone by \abmilF and with the register tokens
by \squF (82.7 with or without them).
\item \merlin: a 3D encoder trained with reports and health-record codes, with an image-side head. Coarse: after
the head (512). Fine: the patch tokens, before the head (2{,}048).
\item \spectre: a 3D encoder trained by self-distillation, then with reports. Coarse: the CLS token of its global
combiner, before its head (1{,}080). Coarse input only.
\item \jolia: a 3D encoder trained with reports at three scales, whose projection sits on the text side, so it has
no image-side head. Coarse: one max-pool per scale, concatenated (576). Fine: the tokens of its three scales (192).
\item \pillar: a 3D encoder trained with reports at several scales, also with its projection on the text side.
Coarse: one max-pool per scale, concatenated (1{,}152). Coarse input only.
\item \curia: a 2D encoder trained by self-distillation, without text, on CT and MRI slices. Coarse: its CLS token,
averaged over the slices of each volume (768). Coarse input only.
\end{itemize}}
Only \curia saw studies of \cttwo in pretraining, none of them test studies, so the transfer from \ctone to \cttwo
leaves it out. No encoder was pretrained on \mrrate or \ctone.
Since every readout reads the same frozen features, an encoder's pretraining data bear on all readouts, not on one
of them.
\clearpage\makeatletter\global\@colroom\@colht\global\vsize\@colht\makeatother
\section{Training, readouts and statistics}
\label{app:training}
\paragraph{Baselines.}
Each readout is given with its input, how it combines the volumes, and its size with \hlip.
{\setlength{\leftmargini}{1em}\begin{itemize}\setlength{\itemsep}{1pt}\setlength{\parskip}{0pt}
\item \Svprobe: one vector, of one volume. A linear probe on the first T1 volume of each MRI study and, on CT, on the
portal-venous volume, or on a volume drawn at random in the studies that have none (67\% and 35\% of the test studies of
\ctone and \cttwo). On CT, it reuses the per-volume probe of the \meanpred and averages 100 random draws.
\item \Meanpred: one vector per volume. A linear probe scores each volume, and the study takes the mean of these scores.
\item \Meanfeat: one vector per volume, or \alltok. The study takes the mean of these features, scored by a linear head.
\item \Concat: one vector per volume. Each \seq gets a slot with a presence bit, and the volumes of one \seq are pooled
by their maximum on \mrrate, chosen on its validation set, and by their mean on CT. An empty slot is zero with its
presence bit off, and on CT the volumes of unknown phase share a fifth slot. On \mrrate, the \seq of each volume comes
from its release, and the T1 slot also holds the T1CE volumes, which the release does not tell apart. A linear head
scores the concatenation.
\item \abmil: one vector per volume, or \alltok. The gated variant: an attention of width 128 weights the tokens before a
linear head, with 0.23\,M parameters. \abmil ($M=4$) of Table~\ref{tab:pooling} has four such attentions (0.90\,M).
\item \dsmil: \alltok, or one vector per volume. It averages two streams: a classifier on each token, whose top score
marks a critical token per finding, and an attention set by each token's similarity to that critical token.
\item \Cta: one vector per volume, or \alltok. \neurovfm's classify-then-aggregate probe gives each finding its own
attention and MLP, both of width 384, with 0.92\,M parameters (0.67 to 1.41\,M on CT).
\item Transformer of Table~\ref{tab:pooling}: one vector per volume. The volume vectors attend to each other before a
linear head, at \squ's size.
\item Study embedding: one vector per study, from \hlip or \prima, scored by a linear head (an MLP in
App.~\ref{app:results}).
\item Classifiers without image: on acquisition metadata (the \seqs and planes present, the volumes' geometry, and the
acquisition parameters, scanner, coils and site, but no series description, protocol name, demographics or field that
carries a label), or on the study's composition alone (its number of series and the number of volumes of each \seq).
Each is a logistic regression or gradient-boosted trees, whichever has the better validation macro AUC.
\end{itemize}}
At \squ's size, \abmil and \meanfeat get an MLP head, and \dsmil and \cta are widened.

\paragraph{Classification setup.}
Since the encoder is frozen, we compute its outputs once per volume and train every readout on these stored features,
except on \alltok: two tokens per volume (the CLS token and patch mean) fit in a 4.3\,GB cache for \mbox{\mrrate}, but \alltok would take 3.4\,TB, so
their runs recompute the encoder's tokens during training.
The positive term of each finding is weighted by $n^-/(n^+ + 1)$, where $n^-$ and $n^+$ count its negative
and positive training studies.
Every readout trains with Adam, without weight decay or dropout. Table~\ref{tab:budgets}
gives the batch, training length and learning-rate grid of each readout. Readouts with a batch of 32 studies see one
study at a time, with gradients accumulated over 32. Learning rates are multiplied by the batch size over 256.
Each cell averages up to three converged seeds of its run. Queries start from a normal distribution with standard deviation 0.02. There is no warm-up, and the learning
rate stays constant.

\begin{table*}[!htb]
  \centering
  \caption{\textbf{Training budgets} of the readouts of Tables~\ref{tab:main} and~\ref{tab:mainfine}. Batch: studies
    per step, or volumes (vol.) for the readouts that score each volume. Steps in thousands; in parentheses, the longer
    budget of the few runs that had not converged with the default one. Learning rates: number of values in the grid,
    from $10^{-5}$ to 100 across readouts.}
  \label{tab:budgets}
  \footnotesize
  \setlength{\tabcolsep}{5pt}
  \begin{tabular}{lcccccc}
    \toprule
    & & \multicolumn{4}{c}{Steps (k)} & \\
    \cmidrule(lr){3-6}
    Readout & Batch & \hlip{} & \neurovfm{} & \prima{} & CT & Learning rates \\
    \midrule
    \Svprobe{} & 8 vol. & 22.4 & 44.8 & 44.8 & -- & 6--13 \\
    \Meanpred{} & 8 vol. & 22.4 & 44.8 & 320 & 20 (120) & 6--16 \\
    \Meanfeat{} & 32 & 11.2 & 5.6 & 11.2 & 2 (6) & 5--16 \\
    \Concat{} & 4 & 44.8 & 44.8 & 44.8 & 10 & 5--16 \\
    Study embedding & 32 & 5.6 & -- & 44.8 & -- & 5 \\
    \abmilC{} & 32 & 11.2 & 5.6 & 44.8 & 2 & 5--16 \\
    \Cta{} & 32 & 11.2 & 16.8 & 44.8 & 2 (6) & 16 \\
    \abmilF{} & 32 & 11.2 & 16.8 & 44.8 & 2 (4--8) & 5--12 \\
    \sqrow \squC{} & 32 & 11.2 & 16.8 & 44.8 & 2 (6) & 6--16 \\
    \sqrow \squF{} & 32 & 11.2 & 16.8 & 44.8 & 2 (4--5) & 5--7 \\
    \bottomrule
  \end{tabular}
\end{table*}
All runs use H100 GPUs.
We keep only the runs that converged, judged on validation curves alone and by the same rule for every readout,
and whose best learning rate is not at an edge of its grid (Table~\ref{tab:budgets}). There is no early stopping:
we test the final weights.
\squ's configuration ($M=4$ queries, 16 heads, $D=768$, $\lambda=0.1$) comes from the ablations of
App.~\ref{app:results}, judged on \mrrate's validation set with \hlip, and is reused unchanged on every encoder and dataset.
Its input projection maps every encoder's features to $D=768$ dimensions, so \squ keeps about the same size on all of
them, from 5.42\,M parameters with \merlin to 5.91\,M with \pillar (5.44\,M with \hlip).
\paragraph{Diversity loss.}
During training only, the diversity loss of Eq.~\eqref{eq:div} compares the $M$ outputs of each study, those that
the linear head reads. It is 0 when these outputs are
pairwise orthogonal and 1 when they are collinear, and it constrains neither their norms nor the
queries. With the loss, on \mrrate's test studies and three seeds each, the four outputs no longer collapse (mean
$|\cos|$ 0.09, against 0.90 without it). The attention maps differ more, each finding's profile over the 64 maps (4 queries $\times$ 16 heads)
is more distinct (App.~\ref{app:maps}), and on \radgenome the maps peak in the lesion more often (76\% against 69\%,
paired interval [+3.9, +8.4] points). Table~\ref{tab:abl_div} gives these measures and varies the loss's
weight, which matters little from 0.03 to 0.3, while $\lambda=1$ costs 0.3 points.

\begin{table}[t]
  \centering
  \caption{\textbf{Ablations: diversity loss.} Top: changes to \squF{} on \mrrate with \hlip ($M=4$, $h=16$, feed-forward width $2D$, $\lambda=0.1$): test macro AUC and
    $\Delta$, grey when the paired 95\% interval includes zero.
    Bottom: without the loss and with it, on \mrrate's test studies, three seeds each: the mean $|\cos|$ between the
    four outputs $z_m$ ($\mathcal{L}_{\mathrm{div}}$), their effective rank (at most 4), the mean correlation
    between attention maps, the share of detected positives whose profile over the 64 maps names their finding, and on \radgenome's 511
    resolvable studies the share whose map peaks in the lesion or within 10\,mm of it (Table~\ref{tab:peak}).}
  \label{tab:abl_div}
  \footnotesize
  \setlength{\tabcolsep}{4pt}
  \begin{tabular}{lcc}
    \toprule
    Weight of the loss & Macro AUC & $\Delta$ \\
    \midrule
    $\lambda=0$ & 89.14 & \textcolor{black!40}{$-$0.2} \\
    $\lambda=0.03$ & 89.19 & \textcolor{black!40}{$-$0.1} \\
    \sqrow $\lambda=0.1$ (reference) & 89.34 & \\
    $\lambda=0.3$ & 89.22 & \textcolor{black!40}{$-$0.1} \\
    $\lambda=1$ & 89.09 & $-$0.3 \\
    \midrule
    & $\lambda=0$ & $\lambda=0.1$ \\
    \midrule
    Mean $|\cos|$ between the $z_m$ & 0.90 & 0.09 \\
    Effective rank of the $z_m$ & 2.55 & 3.95 \\
    Maps of the four queries, correlation & 0.72 & 0.33 \\  %
    All 64 maps (queries $\times$ heads) & 0.15 & 0.06 \\
    Heads of one query & 0.13 & 0.06 \\
    Finding named by its map profile & 82\% & 88\% \\
    Peak in the lesion (\radgenome) & 69\% & 76\% \\
    Peak within 10\,mm (\radgenome) & 94\% & 96\% \\
    \bottomrule
  \end{tabular}
\end{table}

\paragraph{Statistical tests.}
Intervals at 95\% are paired bootstraps over the test studies, the seeds of one readout against those of the other.
The five pairs of a CT dataset share its test split, so a statement over several pairs resamples its test studies
jointly. App.~\ref{app:pairs} also uses a two-level bootstrap, over seeds and then test studies, with a Holm
correction over the 11 pairs of \hlip and the CT encoders.

\FloatBarrier
\section{Extended results}
\label{app:pairs}
\begin{table*}[!htb]
  \centering
  \caption{\textbf{Study-level finding classification, each dataset apart}
    (Tables~\ref{tab:main} and~\ref{tab:mainfine} average the two CT datasets). Readouts as in
    Tables~\ref{tab:main} and~\ref{tab:mainfine}; best of each column in bold, second underlined, over all rows; --: does
    not apply, or not run in the rows of \alltok.
    Rank: mean rank over the 13 pairs, among the readouts of one vector per volume.}
  \label{tab:mainfull}
  \footnotesize
  \setlength{\tabcolsep}{2.4pt}
  \newcommand{\sd}[1]{$_{\pm#1}$}
  \resizebox{\textwidth}{!}{%
  \begin{tabular}{lcccccccccccccc}
    \toprule
    & \multicolumn{3}{c}{\mrrate} & \multicolumn{5}{c}{\ctone} & \multicolumn{5}{c}{\cttwo} & \\
    \cmidrule(lr){2-4}\cmidrule(lr){5-9}\cmidrule(lr){10-14}
    Readout & \hlip{} & \neurovfm{} & \prima{} & \pillar{} & \jolia{} & \spectre{} & \curia{} & \merlin{} & \pillar{} & \jolia
      & \spectre{} & \curia{} & \merlin{} & Rank \\
    \midrule
    \multicolumn{15}{l}{\textbf{Study-level model}} \\
    \embrow\mk{cEmb}{pentagon*}{2.1pt}{0}Study embedding & 86.33\sd{.22} & -- & \underline{82.78}\sd{.18} & -- & -- & -- & -- & -- & -- & -- & -- & -- & -- & -- \\
    \midrule
    \multicolumn{15}{l}{\textbf{One vector per volume (coarse input)}} \\
    \multicolumn{15}{l}{\emph{Single-volume practice}} \\
    \mk{cProbe!85!black}{x}{2.2pt}{0}\Svprobe{} & 79.51\sd{.43} & 80.84\sd{.04} & 74.52\sd{.20} & 75.16\sd{.07} & 79.51\sd{.03} & 74.58\sd{.19} & 76.46\sd{.05} & 77.34\sd{.06} & 80.56\sd{.13} & 78.44\sd{.51} & 78.70\sd{.34} & 73.41\sd{.94} & 72.87\sd{.21} & 6.5 \\
    \grouprule
    \multicolumn{15}{l}{\emph{Fixed rules}} \\
    \mk{cPred}{*}{1.8pt}{0}\Meanpred{} & 83.02\sd{.20} & 81.56\sd{.23} & 79.17\sd{.04} & 80.42\sd{.11} & 80.47\sd{.04} & 77.71\sd{.17} & 78.07\sd{.07} & 78.86\sd{.05} & 81.84\sd{.08} & 80.80\sd{.29} & \underline{80.32}\sd{.12} & 75.52\sd{1.33} & 75.63\sd{.08} & 4.3 \\
    \mk{cFeat}{triangle*}{2.1pt}{180}\Meanfeat{} & 85.78\sd{.03} & 82.71\sd{.17} & 80.14\sd{.19} & 81.57\sd{.05} & 79.49\sd{.12} & 77.66\sd{.03} & 78.03\sd{.14} & 78.73\sd{.07} & 82.38\sd{.08} & 80.45\sd{.36} & 78.64\sd{.19} & \underline{76.16}\sd{.24} & 76.06\sd{.09} & 4.6 \\
    \mk{cConcat}{square*}{1.7pt}{0}\Concat{} & 87.18\sd{.22} & 83.15\sd{.03} & 82.09\sd{.20} & 78.48\sd{.14} & 77.94\sd{.08} & 76.10\sd{.06} & 74.34\sd{.08} & 77.78\sd{.05} & 79.33\sd{.16} & 74.91\sd{.35} & 79.42\sd{.23} & 73.22\sd{.53} & 77.04\sd{.31} & 5.2 \\
    \grouprule
    \multicolumn{15}{l}{\emph{Learned pooling}} \\
    \mk{cAbmil}{triangle*}{2.1pt}{0}\abmilC{} & 85.84\sd{.19} & 83.02\sd{.11} & 80.21\sd{.16} & 82.86\sd{.06} & 79.60\sd{.08} & 77.87\sd{.02} & 78.87\sd{.05} & 79.20\sd{.02} & 81.52\sd{.26} & 79.20\sd{.67} & 79.39\sd{.75} & 74.43\sd{.37} & 74.40\sd{.43} & 4.2 \\
    \mk{cCta}{star}{2.4pt}{0}\Cta{} & 87.34\sd{.23} & 83.98\sd{.29} & 81.45\sd{.57} & \textbf{83.02}\sd{.10} & \textbf{81.44}\sd{.06} & \underline{79.17}\sd{.11} & \underline{79.71}\sd{.04} & 79.74\sd{.09} & \underline{82.41}\sd{.49} & \underline{81.27}\sd{.86} & 80.10\sd{.55} & 75.81\sd{.88} & 77.06\sd{.42} & \underline{2.1} \\
    \grouprule
    \sqrow \mk{cSq}{diamond*}{2.4pt}{0}\squC{} & \underline{88.23}\sd{.14} & 85.05\sd{.19} & \textbf{83.27}\sd{.20} & \underline{82.90}\sd{.13} & \underline{81.25}\sd{.02} & \textbf{79.67}\sd{.07} & \textbf{80.68}\sd{.09} & 79.81\sd{.05} & \textbf{83.02}\sd{.41} & \textbf{82.40}\sd{.73} & \textbf{81.25}\sd{.22} & \textbf{78.20}\sd{.42} & \underline{77.72}\sd{.22} & \textbf{1.2} \\  %
    \midrule
    \multicolumn{15}{l}{\textbf{All patch tokens (fine input)}} \\
    \mk{cAbmilTok}{triangle*}{2.1pt}{0}\abmilF{} & 88.02\sd{.04} & \underline{86.07}\sd{.15} & 78.42\sd{.81} & -- & 77.80\sd{2.02} & -- & -- & \underline{79.91}\sd{.03} & -- & 72.00\sd{.23} & -- & -- & 75.60\sd{.31} & -- \\  %
    \sqrow \mk{cSqTok}{diamond*}{2.4pt}{0}\squF{} & \textbf{89.34}\sd{.15} & \textbf{87.82}\sd{.04} & 82.68\sd{.36} & -- & 80.23\sd{.35} & -- & -- & \textbf{81.29}\sd{.07} & -- & 78.26\sd{.40} & -- & -- & \textbf{78.95}\sd{.41} & -- \\
    \bottomrule
  \end{tabular}}

\end{table*}

Table~\ref{tab:mainfull} gives each CT dataset apart, which Tables~\ref{tab:main} and~\ref{tab:mainfine} average.

\begin{table*}[!htb]
  \centering
  \caption{\textbf{\squ minus each readout,} pair by pair, one vector per volume: difference of the seed means of
    Table~\ref{tab:mainfull}, with its 95\% paired bootstrap interval; blue when \squ is ahead, orange when behind, bold when the interval excludes zero.}
  \label{tab:pairsci}
  \footnotesize
  \setlength{\tabcolsep}{3.5pt}%
  \begin{tabular}{@{}llccccc@{}}
    \toprule
    Dataset & Encoder & \Meanpred{} & \Meanfeat{} & \Concat{} & \abmil{} & \Cta{} \\
    \midrule
    \mrrate{} & \hlip{} & \cip{\textbf{+5.21 [+4.36, +6.17]}} & \cip{\textbf{+2.46 [+1.77, +3.14]}} & \cip{\textbf{+1.05 [+0.39, +1.68]}} & \cip{\textbf{+2.39 [+1.77, +3.05]}} & \cip{\textbf{+0.89 [+0.31, +1.53]}} \\
     & \neurovfm{} & \cip{\textbf{+3.49 [+2.70, +4.35]}} & \cip{\textbf{+2.33 [+1.68, +3.01]}} & \cip{\textbf{+1.90 [+1.26, +2.61]}} & \cip{\textbf{+2.03 [+1.47, +2.64]}} & \cip{\textbf{+1.07 [+0.47, +1.77]}} \\
     & \prima{} & \cip{\textbf{+4.09 [+3.10, +5.18]}} & \cip{\textbf{+3.12 [+2.30, +3.94]}} & \cip{\textbf{+1.18 [+0.52, +1.84]}} & \cip{\textbf{+3.06 [+2.29, +3.80]}} & \cip{\textbf{+1.83 [+1.02, +2.60]}} \\
    \midrule
    \ctone{} & \pillar{} & \cip{\textbf{+2.48 [+2.22, +2.74]}} & \cip{\textbf{+1.33 [+1.13, +1.53]}} & \cip{\textbf{+4.42 [+4.10, +4.76]}} & \cip{+0.04 [$-$0.11, +0.18]} & \cin{\textbf{$-$0.12 [$-$0.23, $-$0.001]}} \\
     & \jolia{} & \cip{\textbf{+0.78 [+0.61, +0.93]}} & \cip{\textbf{+1.76 [+1.58, +1.95]}} & \cip{\textbf{+3.30 [+3.01, +3.60]}} & \cip{\textbf{+1.64 [+1.47, +1.82]}} & \cin{\textbf{$-$0.19 [$-$0.29, $-$0.09]}} \\
     & \spectre{} & \cip{\textbf{+1.96 [+1.73, +2.18]}} & \cip{\textbf{+2.01 [+1.81, +2.21]}} & \cip{\textbf{+3.57 [+3.24, +3.88]}} & \cip{\textbf{+1.79 [+1.59, +1.98]}} & \cip{\textbf{+0.50 [+0.33, +0.66]}} \\
     & \curia{} & \cip{\textbf{+2.61 [+2.31, +2.91]}} & \cip{\textbf{+2.65 [+2.38, +2.92]}} & \cip{\textbf{+6.35 [+5.94, +6.76]}} & \cip{\textbf{+1.80 [+1.59, +2.02]}} & \cip{\textbf{+0.97 [+0.77, +1.16]}} \\
     & \merlin{} & \cip{\textbf{+0.95 [+0.76, +1.13]}} & \cip{\textbf{+1.09 [+0.93, +1.25]}} & \cip{\textbf{+2.03 [+1.74, +2.35]}} & \cip{\textbf{+0.62 [+0.46, +0.78]}} & \cip{+0.08 [$-$0.07, +0.21]} \\
    \midrule
    \cttwo{} & \pillar{} & \cip{+1.18 [$-$0.05, +2.54]} & \cip{+0.64 [$-$0.31, +1.72]} & \cip{\textbf{+3.69 [+1.89, +6.05]}} & \cip{\textbf{+1.49 [+0.58, +2.30]}} & \cip{+0.61 [$-$0.26, +1.35]} \\
     & \jolia{} & \cip{\textbf{+1.60 [+0.31, +3.12]}} & \cip{\textbf{+1.95 [+0.94, +3.38]}} & \cip{\textbf{+7.48 [+5.42, +9.70]}} & \cip{\textbf{+3.20 [+1.86, +4.41]}} & \cip{\textbf{+1.13 [+0.13, +2.08]}} \\
     & \spectre{} & \cip{+0.93 [$-$0.36, +2.17]} & \cip{\textbf{+2.61 [+1.43, +3.47]}} & \cip{\textbf{+1.83 [+0.14, +3.52]}} & \cip{\textbf{+1.86 [+0.69, +2.84]}} & \cip{\textbf{+1.15 [+0.09, +1.84]}} \\
     & \curia{} & \cip{\textbf{+2.68 [+1.23, +3.98]}} & \cip{\textbf{+2.05 [+0.80, +3.27]}} & \cip{\textbf{+4.98 [+2.72, +7.81]}} & \cip{\textbf{+3.77 [+2.11, +5.40]}} & \cip{\textbf{+2.39 [+1.18, +3.54]}} \\
     & \merlin{} & \cip{\textbf{+2.09 [+0.96, +3.57]}} & \cip{\textbf{+1.66 [+0.94, +2.75]}} & \cip{+0.67 [$-$1.08, +2.94]} & \cip{\textbf{+3.31 [+2.06, +4.51]}} & \cip{+0.66 [$-$0.20, +1.61]} \\
    \bottomrule
  \end{tabular}
\end{table*}

\begin{figure}[!htb]
  \centering
  \includegraphics[width=\linewidth]{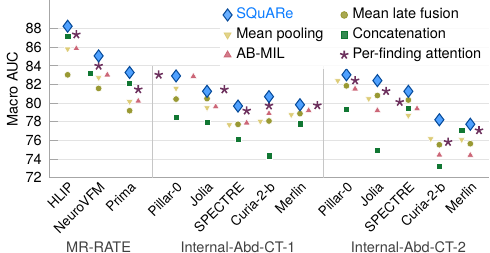}
  \caption{\textbf{Fixed rules, learned poolings and \squ, pair by pair.} Macro AUC on the test split with
    one vector per volume, for each of the 13 encoder-dataset pairs of Table~\ref{tab:mainfull}: the three
    fixed rules, \abmilC, \cta and \squC. Markers are set side by side only
    where they would overlap.}
  \label{fig:rules_pairs}
\end{figure}

Figure~\ref{fig:rules_pairs} plots the readouts of Table~\ref{tab:mainfull} that combine one vector per volume, one
group of markers per pair.
The best fixed rule changes from pair to pair, yet \squC lies above it on all 13 pairs, whereas \abmilC does so on only four, all
on \ctone.
Table~\ref{tab:pairsci} gives \squC's paired intervals against the five other readouts on each pair. Of these 65
intervals, 55 lie above zero and only two below, where \cta leads with \jolia and \pillar on \ctone (by 0.2 and 0.1
points).

\paragraph{Significance.}
\squC is above the best fixed rule of each pair and above \abmilC on all 13 pairs of Table~\ref{tab:mainfull}. Over
the five pairs of each CT dataset, it leads the best fixed rule by 1.5 [1.4, 1.7] points on \ctone and 1.2 [0.4, 2.1]
on \cttwo. With the two-level bootstrap of App.~\ref{app:training}, its lead over the best fixed rule is significant on
8 of the 11 pairs of \hlip and the CT encoders, 7 after the Holm correction, and its lead over \abmilC on 10, with or
without the correction. Over the 32 \cttwo findings with at least ten positive test studies, \squC leads the best
fixed rule by 0.9 [0.3, 1.5] points and per-finding attention by 1.1 [0.6, 1.6] on average over the five encoders. In
macro average precision and in sensitivity at 90\% specificity, it is above the best fixed rule on 11 and 10 of these
11 pairs, and above \abmilC on 10 and 11.
\clearpage\makeatletter\global\@colroom\@colht\global\vsize\@colht\makeatother
\section{Robustness to the study's content}
\label{app:robust}

\begin{figure}[!htb]
  \centering
  \includegraphics[width=\linewidth]{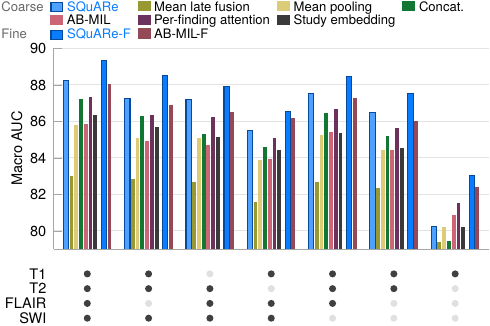}
  \caption{\textbf{\Seqs available at test time, the seven subsets tested,} on \mrrate with \hlip. Macro AUC when
    the test studies keep only the \seqs marked by a dark dot (MRA removed), one vector per volume except for \abmilF
    and \squF.
    }
  \label{fig:missing_full}
\end{figure}

\begin{figure}[!htb]
  \centering
  \includegraphics[width=\linewidth]{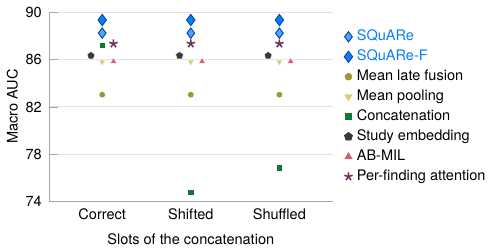}
  \caption{\textbf{Mislabelled \seqs} on \mrrate with \hlip: macro AUC with the slots of the \concat filled correctly, shifted by one \seq, or shuffled within each study.}
  \label{fig:mislabel}
\end{figure}

\begin{figure}[!htb]
  \centering
  \includegraphics[width=\linewidth]{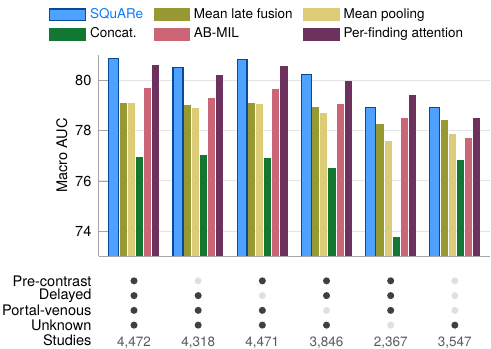}
  \caption{\textbf{Phases available at test time} on \ctone, one vector per volume: macro AUC averaged over the
    five CT encoders, when the test studies keep the phases marked by a dark dot; under the dots, the test
    studies left. Arterial volumes, which no condition removes alone, have no row. Values in
    Table~\ref{tab:phasesenc}.}
  \label{fig:phases}
\end{figure}

Figure~\ref{fig:missing_full} shows the seven subsets of \seqs tested on \mrrate (Fig.~\ref{fig:missing} keeps
four), and Fig.~\ref{fig:mislabel} the \concat with its slots filled from wrong \seqs. Figure~\ref{fig:phases}
averages the five encoders when phases are removed on \ctone, and Table~\ref{tab:phasesenc} gives each encoder.
With a phase removed, or only the volumes of known or of unknown phase kept, \squ is ahead of the fixed rules and
\abmil in 22 of the 25 settings, and level in one. Against \cta, which also ignores each volume's \seq, it leads in
13.
\paragraph{\Seqs missing in training.}
Figure~\ref{fig:missing_full} removes \seqs at test time only. When whole \seqs are also dropped at random from the
training studies (rate 0.2), \squF tested on T1 alone reaches 84.4, against 83.1 when trained with all \seqs, and
tested on all \seqs it loses 0.2 points (89.1 against 89.3). Trained the same way
on one vector per volume (one seed each), \abmilC, \meanfeat and the \concat reach 81.0, 80.4 and 80.5 on T1 alone,
against 80.9, 80.2 and 79.5 when trained on all \seqs, all below \squF's 84.4.
We also train \squF on T1, T2 and FLAIR only, so that it never sees SWI or MRA during training. Tested on these three
\seqs, it reaches 88.6, against 88.5 for the model trained on all five, so leaving SWI and MRA out of training
does not hurt the \seqs it keeps. Tested on all five, it reaches 88.8: the two \seqs it has never seen do not disturb it and add
0.2 points without retraining, and training on them adds 0.5 more (89.3).

\paragraph{Non-volume series on CT.}
On CT, our main runs drop the series that are not volumes, such as localisers and 2D reformats (Sec.~\ref{sec:setup}).
Some encoders cannot make use of these series, and the readouts that average all series are hurt by them; \squ does
not need them dropped. Here we keep them as inputs, in training and at test time, on \ctone with \jolia and \merlin.
\Meanpred (one seed) then loses 0.8 and 0.6 points, since it averages the predictions of every series, these included, with
equal weights. \squC moves by at most 0.1 point.

\begin{figure}[!htb]
  \centering
  \includegraphics[width=\linewidth]{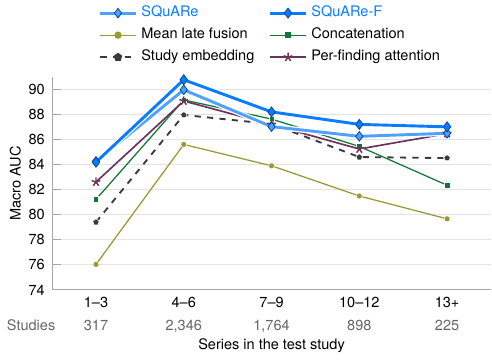}
  \caption{\textbf{AUC by number of series} on \mrrate with \hlip: macro AUC over the 25 findings
    present in every group, the test studies grouped by their number of series (count below each group). Groups
    differ in their studies, so readouts compare within a group.}
  \label{fig:series}
\end{figure}

\paragraph{Atypical numbers of series.}
The median \mrrate test study holds 7 series; 5.7\% hold 3 or fewer and 4.1\% 13 or more. On these atypical
studies (Fig.~\ref{fig:series}), \squC's lead over \meanpred nearly doubles (8.2 and 6.8 points, against 3.1 to 4.8
otherwise). \Concat is within noise of \squC with 7 to 9 series (0.6 points above) but trails it by 3.0 points with 3 or fewer and by 4.2 with 13 or more, where each of
its five slots pools several volumes. \squF stays above \concat, \hlip's study embedding and \cta in every group, and the
classifiers on acquisition metadata and on the study's composition stay far below (62.5 to 74.1 and 56.6 to 70.3).
Table~\ref{tab:pooling} (column Atypical) compares the learned poolings on the 542 studies of the two extreme groups.

\begin{table}[!htb]
  \centering
  \caption{\textbf{Phases at test time, encoder by encoder,} on \ctone with one vector per
    volume: macro AUC, and its mean over the five encoders (bottom), which Fig.~\ref{fig:phases} plots.
    $-$PRE, $-$DEL, $-$PV: without the pre-contrast, delayed or portal-venous phase. Known, Unknown: only the
    volumes whose phase is known, or unknown. Each column keeps the studies with a volume left. Bold and
    underlined within each block.}
  \label{tab:phasesenc}
  \footnotesize
  \setlength{\tabcolsep}{1.8pt}  %
  \begin{tabular}{lcccccc}
    \toprule
    Readout & All & $-$PRE & $-$DEL & $-$PV & Known & Unknown \\
    \midrule
    \multicolumn{7}{l}{\emph{\pillar}} \\
    \Meanpred{} & 80.42 & 80.02 & 80.35 & 80.00 & 79.83 & 78.85 \\
    \Meanfeat{} & 81.57 & 81.01 & 81.51 & 80.91 & 80.29 & 79.33 \\
    \Concat{} & 78.48 & 78.33 & 78.52 & 77.99 & 76.51 & 77.92 \\
    \abmil{} & 82.86 & 81.94 & 82.85 & 81.84 & \underline{82.05} & 79.25 \\
    \Cta{} & \textbf{83.02} & \textbf{82.21} & \textbf{82.96} & \textbf{82.14} & \textbf{82.34} & \textbf{79.78} \\
    \sqrow \sqname & \underline{82.90} & \underline{82.10} & \underline{82.87} & \underline{82.03} & 81.35 & \underline{79.77} \\
    \multicolumn{7}{l}{\emph{\jolia}} \\
    \Meanpred{} & 80.47 & 80.52 & 80.46 & 80.22 & 79.80 & 79.97 \\
    \Meanfeat{} & 79.49 & 79.51 & 79.46 & 79.07 & 78.57 & 78.70 \\
    \Concat{} & 77.94 & 78.26 & 78.12 & 77.32 & 74.00 & 78.51 \\
    \abmil{} & 79.60 & 79.59 & 79.57 & 79.15 & 78.74 & 78.72 \\
    \Cta{} & \textbf{81.44} & \textbf{81.42} & \textbf{81.36} & \textbf{80.85} & \textbf{80.53} & \underline{80.18} \\
    \sqrow \sqname & \underline{81.25} & \underline{81.25} & \underline{81.22} & \underline{80.82} & \underline{80.20} & \textbf{80.41} \\
    \multicolumn{7}{l}{\emph{\spectre}} \\
    \Meanpred{} & 77.71 & 77.68 & 77.71 & 77.53 & \underline{76.03} & 77.13 \\
    \Meanfeat{} & 77.66 & 77.54 & 77.67 & 77.23 & 74.85 & 76.57 \\
    \Concat{} & 76.10 & 76.21 & 75.99 & 75.41 & 72.81 & 75.37 \\
    \abmil{} & 77.87 & 77.73 & 77.85 & 77.24 & 75.05 & 76.36 \\
    \Cta{} & \underline{79.17} & \underline{79.02} & \underline{79.14} & \underline{78.59} & \textbf{76.24} & \underline{77.76} \\
    \sqrow \sqname & \textbf{79.67} & \textbf{79.51} & \textbf{79.66} & \textbf{78.92} & 75.98 & \textbf{77.92} \\
    \multicolumn{7}{l}{\emph{\curia}} \\
    \Meanpred{} & 78.07 & 78.04 & 78.03 & 78.24 & 77.34 & \textbf{77.99} \\
    \Meanfeat{} & 78.03 & 77.78 & 77.98 & 77.90 & 76.09 & \underline{76.99} \\
    \Concat{} & 74.34 & 74.56 & 74.20 & 74.47 & 70.12 & 75.10 \\
    \abmil{} & 78.87 & 78.12 & 78.81 & 78.33 & 78.11 & 76.22 \\
    \Cta{} & \underline{79.71} & \underline{78.73} & \underline{79.61} & \underline{78.93} & \textbf{78.89} & 76.34 \\
    \sqrow \sqname & \textbf{80.68} & \textbf{79.97} & \textbf{80.61} & \textbf{80.02} & \underline{78.36} & \textbf{77.99} \\
    \multicolumn{7}{l}{\emph{\merlin}} \\
    \Meanpred{} & 78.86 & 78.80 & 78.87 & 78.61 & 78.36 & 78.12 \\
    \Meanfeat{} & 78.73 & 78.64 & 78.75 & 78.34 & 78.10 & 77.72 \\
    \Concat{} & 77.78 & 77.85 & 77.64 & 77.33 & 75.44 & 77.29 \\
    \abmil{} & 79.20 & 79.07 & 79.22 & 78.76 & 78.45 & 77.91 \\
    \Cta{} & \underline{79.74} & \underline{79.60} & \underline{79.74} & \underline{79.32} & \textbf{78.99} & \underline{78.42} \\
    \sqrow \sqname & \textbf{79.81} & \textbf{79.74} & \textbf{79.82} & \textbf{79.34} & \underline{78.76} & \textbf{78.50} \\
    \multicolumn{7}{l}{\emph{Mean of the five encoders}} \\
    \Meanpred{} & 79.11 & 79.01 & 79.08 & 78.92 & 78.27 & 78.41 \\
    \Meanfeat{} & 79.09 & 78.90 & 79.07 & 78.69 & 77.58 & 77.86 \\
    \Concat{} & 76.93 & 77.04 & 76.90 & 76.50 & 73.77 & 76.84 \\
    \abmil{} & 79.68 & 79.29 & 79.66 & 79.06 & 78.48 & 77.69 \\
    \Cta{} & \underline{80.62} & \underline{80.20} & \underline{80.56} & \underline{79.97} & \textbf{79.40} & \underline{78.49} \\
    \sqrow \sqname & \textbf{80.86} & \textbf{80.51} & \textbf{80.83} & \textbf{80.22} & \underline{78.93} & \textbf{78.92} \\
    \midrule
    Test studies & 4{,}472 & 4{,}318 & 4{,}471 & 3{,}846 & 2{,}367 & 3{,}547 \\  %
    \bottomrule
  \end{tabular}

\end{table}

\clearpage\makeatletter\global\@colroom\@colht\global\vsize\@colht\makeatother
\section{Transfer to other datasets and findings}
\label{app:ood}
\paragraph{Transfer to \cttwo.}
Figure~\ref{fig:transfer} and Sec.~\ref{sec:transfer} give the transfer from \ctone (\ctones) to \cttwo (\cttwos).
Against \squ trained on \cttwos,
the frozen \ctones block's paired intervals all include zero: $-$0.29 [$-$1.33, +0.64] with \jolia, $-$0.72 [$-$1.47, +0.20] with
\spectre, $-$0.01 [$-$1.05, +0.85] with \merlin and $-$0.97 [$-$2.02, +0.23] with \pillar.
With the same four encoders, the other poolings reach 79.1 to 80.7 on average, against 80.6 for \squ
(Table~\ref{tab:pooling}). Training on \ctones lifts \squ's block 1.1 points over its untrained version, \cta 1.0 and
the transformer 0.7, while \abmil, \abmil ($M=4$) and \dsmil gain nothing ($-$0.4 to 0.0).

Table~\ref{tab:otherpairs} gives the readouts trained on \ctones and tested on \cttwos without
retraining.

\begin{table}[!htb]
  \centering
  \caption{\textbf{Trained on \ctone, tested on \cttwo} without retraining. Macro AUC with one vector per
    volume, three seeds. Best in bold, second underlined.}
  \label{tab:otherpairs}
  \footnotesize
  \setlength{\tabcolsep}{3.2pt}
  \begin{tabular}{lcccc}
    \toprule
    Readout & \pillar{} & \jolia{} & \spectre{} & \merlin{} \\
    \midrule
    \Meanpred{} & 80.02 & 77.02 & 77.12 & 74.70 \\
    \Meanfeat{} & \underline{80.69} & 77.18 & 76.96 & 74.70 \\
    \Concat{} & 76.02 & 71.65 & 76.08 & 73.07 \\
    \abmil{} & \textbf{81.27} & \underline{77.62} & \underline{78.47} & \underline{75.69} \\
    \sqrow \sqname & 80.57 & \textbf{79.16} & \textbf{79.06} & \textbf{76.46} \\
    \bottomrule
  \end{tabular}

\end{table}

\begin{figure}[!htb]
  \centering
  \includegraphics{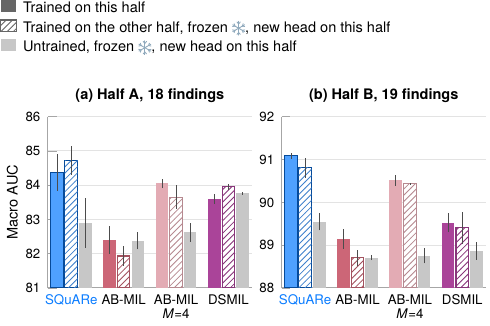}
  \caption{\textbf{New findings} on \mrrate with \hlip, one vector per volume: macro AUC on each half of the 37
    findings, for the pooling trained on this half (filled), trained on the other half and frozen with a new linear
    head (hatched), and left untrained, frozen, with a new head (grey). \abmil ($M=1$ or 4) and \dsmil at
    their default size.
    Whiskers: one standard deviation over seeds.}
  \label{fig:unseen}
\end{figure}

\paragraph{New findings.}
The 37 findings of \mrrate are split into two halves, A (18 findings) and B (19). Within each of the dataset's seven
groups of findings, findings are taken by decreasing prevalence. Each goes to the half with fewer findings of that
group, then fewer findings overall, then the lower cumulative prevalence, and to A on a tie. Each pooling is trained on
one half, frozen, and a new linear head is trained on the other, which holds findings the pooling never saw.
Figure~\ref{fig:unseen} shows this test, which column New of Table~\ref{tab:pooling} sums up in a macro AUC over the 37
findings that weights each half by its number of findings. Each transferred pooling is
compared with the same pooling trained on that half, and with the pooling left at its random initialisation, frozen,
with a new head. With \hlip's vectors, \squ's block trained on the other half is on par with a block trained on the
half itself. It is slightly above on A (84.7 against 84.4) and below on B (90.8 against 91.1), with paired
intervals that include zero. It stays 1.3 to 1.8 points above the untrained block. \dsmil's
transferred pooling is also above its own on A, but so is its untrained pooling (83.8 against 83.6).
\abmil's transferred pooling is slightly below its own on both halves and no better than its untrained pooling.
\abmil ($M=4$), whose four branches also give several attention maps shared by all findings, gains from its training
too (1.0 and 1.7 points over its untrained pooling), but stays below \squ's block on both halves (83.7 against 84.7,
90.4 against 90.8). The transformer over volume vectors falls below its own version trained on each half (84.0 against
84.8 on A, with a paired interval below zero, and 90.3 against 90.7 on B).

\clearpage\makeatletter\global\@colroom\@colht\global\vsize\@colht\makeatother
\section{Explainability}
\label{app:maps}
\begin{figure}[t]
  \centering
  \begin{minipage}[t]{0.4593\linewidth}\vspace{0pt}\includegraphics[width=\linewidth]{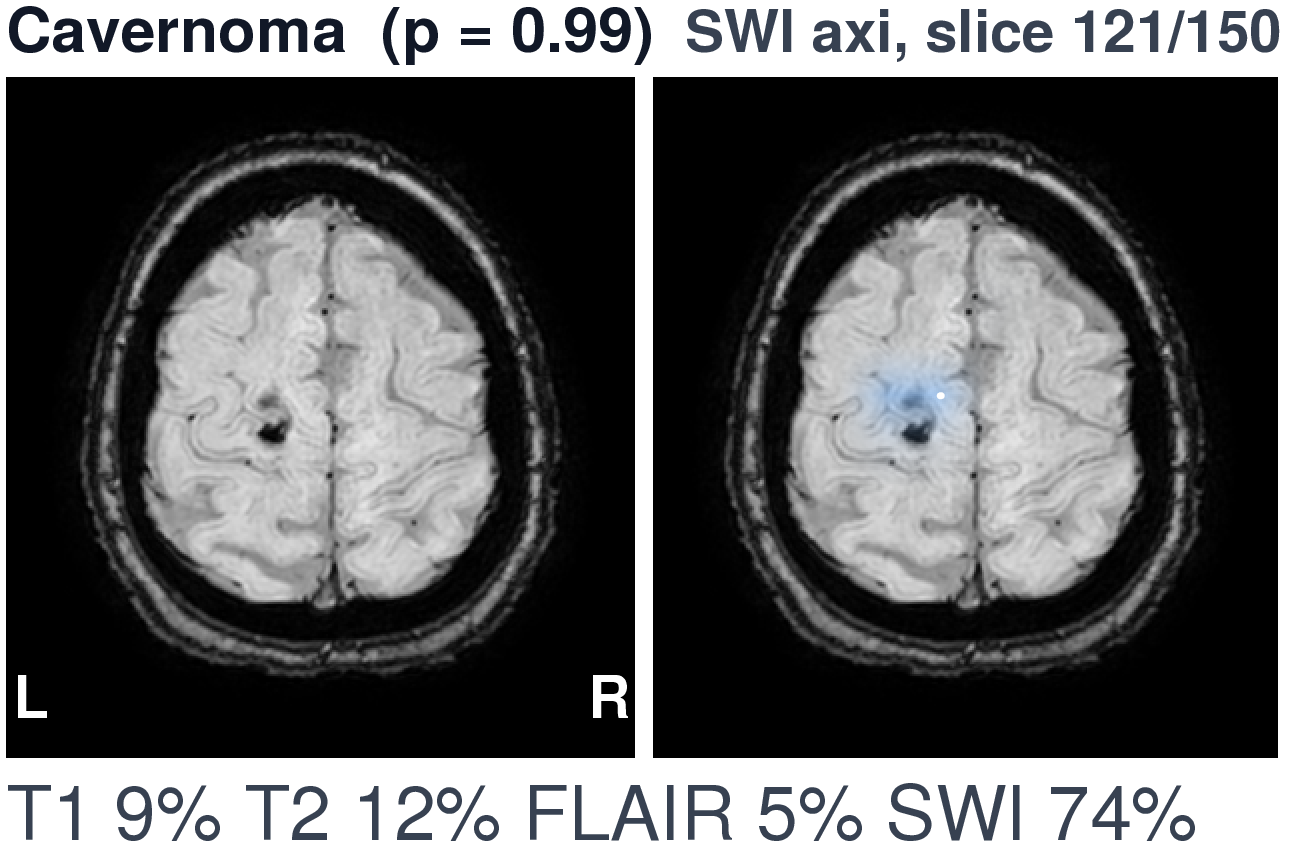}\end{minipage}\hfill
  \begin{minipage}[t]{0.5185\linewidth}\vspace{0pt}\includegraphics[width=\linewidth]{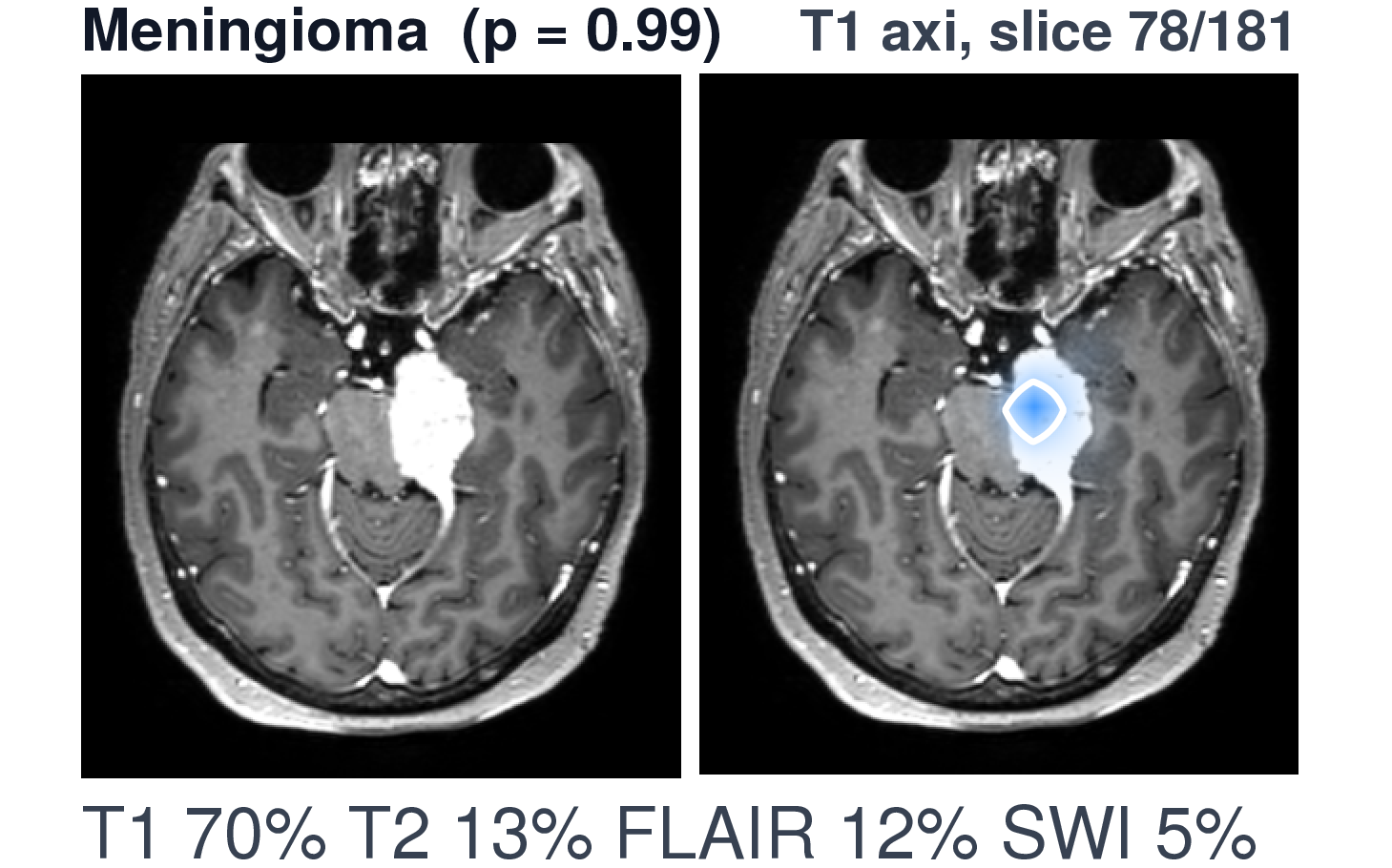}\end{minipage}\\[2pt]
  \begin{minipage}[t]{0.4593\linewidth}\vspace{0pt}\includegraphics[width=\linewidth]{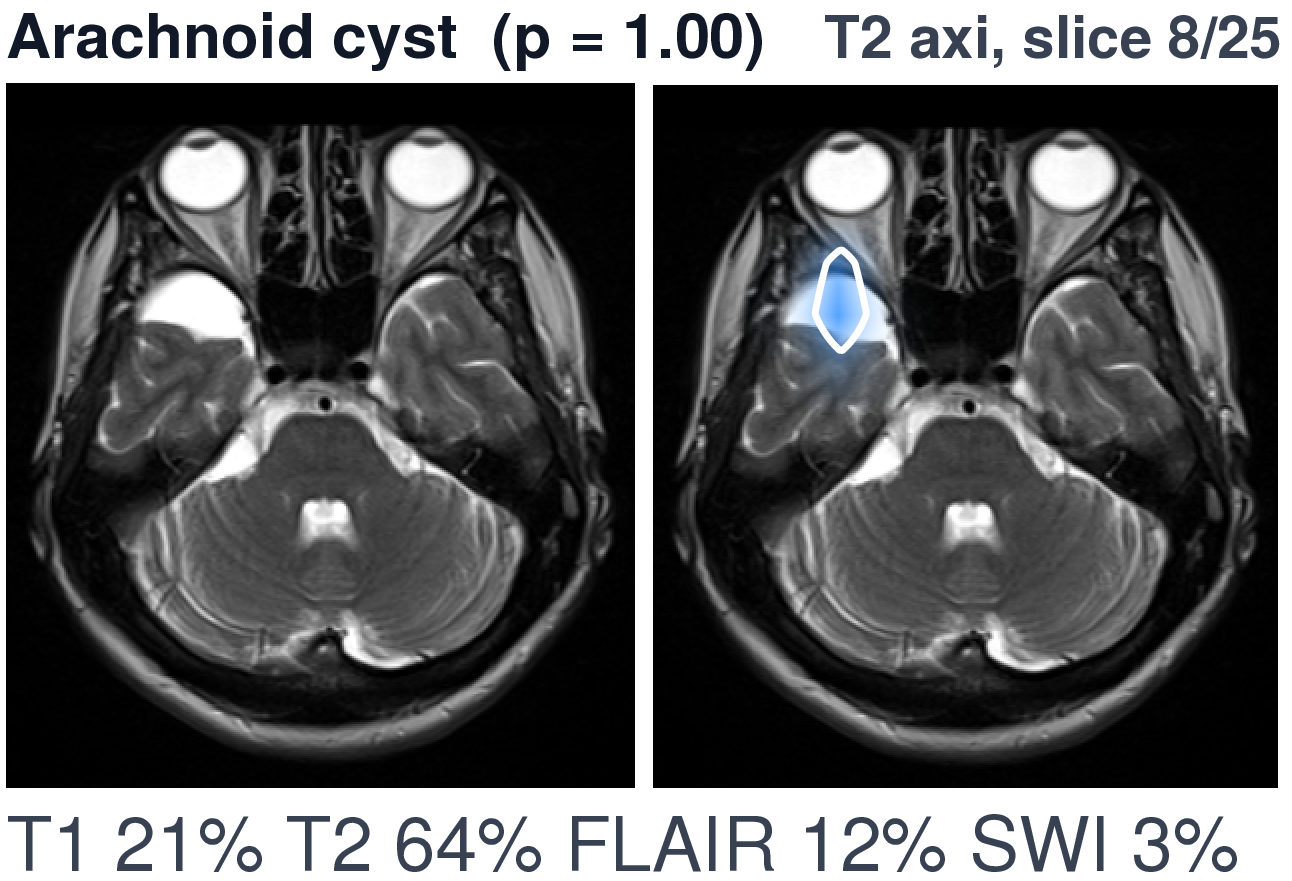}\end{minipage}\hfill
  \begin{minipage}[t]{0.5185\linewidth}\vspace{0pt}\includegraphics[width=\linewidth]{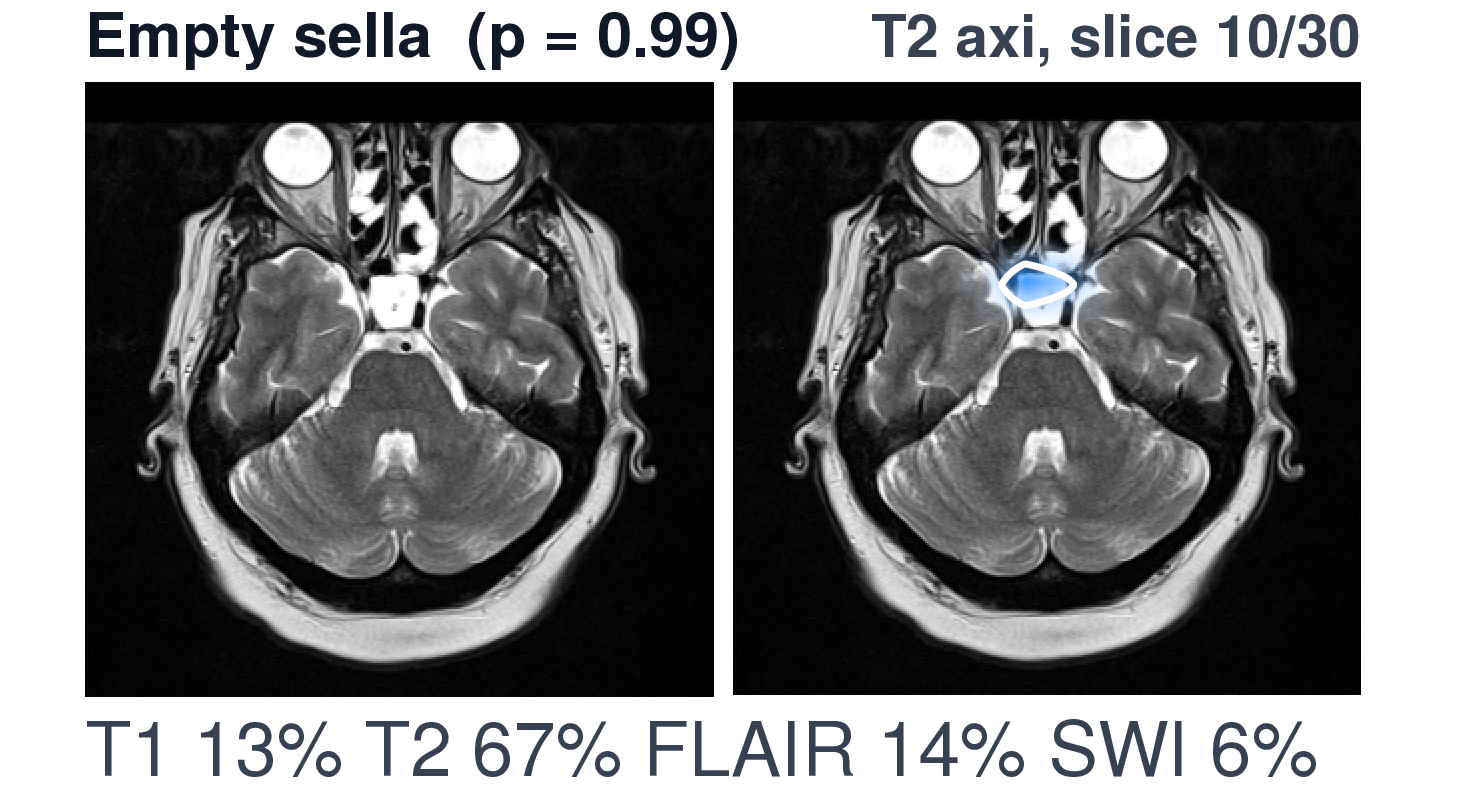}\end{minipage}\\[2pt]
  \includegraphics[width=0.53632\linewidth]{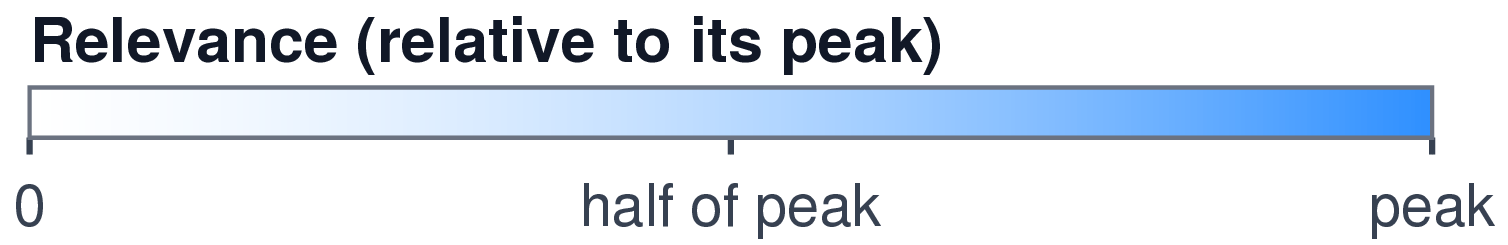}
  \caption{\textbf{Where \squ looks,} on four \mrrate test studies, each among the most confident
    positives of its finding ($p$: predicted probability). For each study, the slice where the finding's relevance
    (Sec.~\ref{sec:relevance}) peaks, without and with its map, relative to its peak; below, the share of the
    relevance on each \seq. \squF on \hlip, seed 0. Slices from \mrrate~\cite{forithmus2026mrrate}.}
  \label{fig:maps}
\end{figure}

\begin{figure*}[t]
  \centering
  \includegraphics[width=\textwidth]{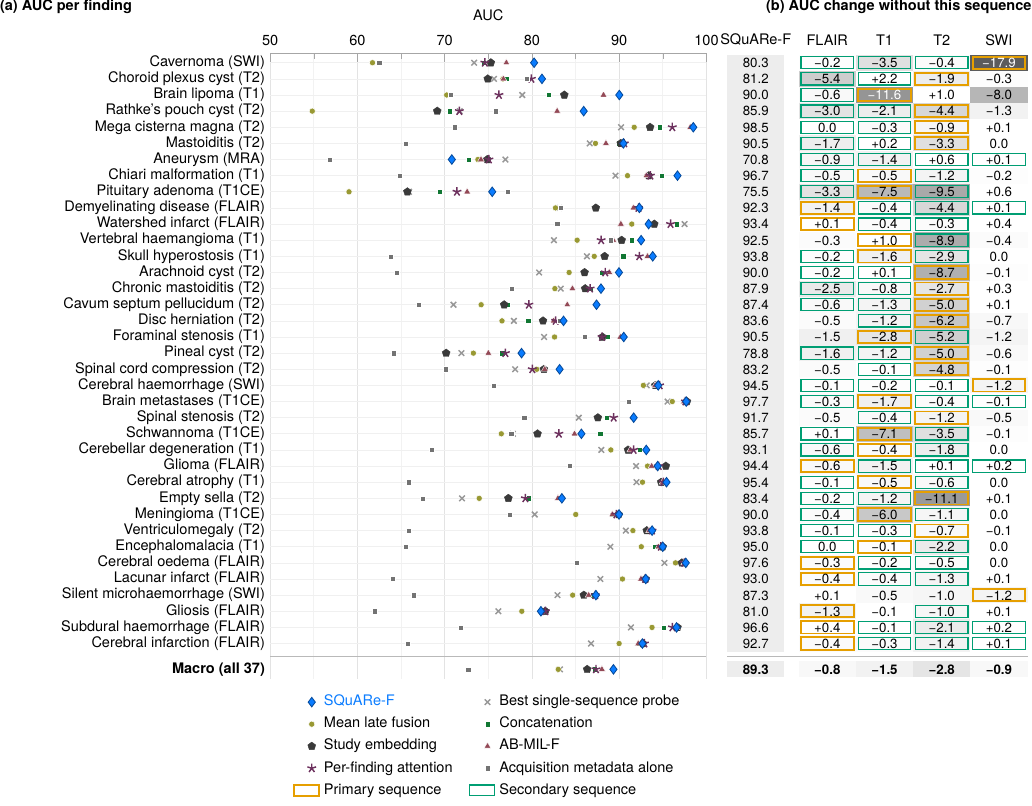}
  \caption{\textbf{Per finding on \mrrate.} (a) AUC of \squF (its value printed on the right), the best
    single-sequence probe (picked on the test set, one seed), the \meanpred, the \concat, \hlip's study embedding,
    \abmilF and \cta, each averaged over three seeds, and of a classifier without image, on acquisition metadata.
    In brackets, the \seq on which a
    radiologist diagnoses the finding (T1CE: contrast-enhanced T1). (b) Change in \squF's AUC when the \seq
    above each column is removed at test time. Frames: the radiologist's primary \seq, used to diagnose the finding
    (T1 for T1CE), and the secondary ones.}
  \label{fig:findings}
\end{figure*}

\paragraph{Computing the relevance maps.}
The maps of Figs.~\ref{fig:maps} and~\ref{fig:maps_seeds} to~\ref{fig:maps_fail} come from one seed of \squF on \hlip unless stated, with
the relevance of Eq.~\eqref{eq:relevance}. It sums over heads where~\cite{chefer2021generic} averages
them, which only rescales the map. The CLS token of each volume is left out. Relevance is a first-order product
of attention and gradient that keeps positive terms only, so it misses negative evidence and the competition of
the softmax, and a token with little attention but decisive content can be underrated. Each slice is the one where the finding's map peaks, and percentages are
shares of the relevance.
\hlip's tokens are a CLS token and a grid of $8\times14\times14$ patches, eight slabs along the slice axis.

\subsection{Qualitative examples}

\paragraph{Four detected studies.}
In the confidently detected studies of Fig.~\ref{fig:maps}, the map peaks on or next to the lesion. In each of
them, one \seq also holds 64 to 74\% of the relevance, against 11 to 49\% of the tokens in these findings' positives
on average. It is
SWI for the cavernoma, T2 for the arachnoid cyst and the empty sella, and T1 for the meningioma: each time, the
\seq on which a radiologist diagnoses the finding, contrast-enhanced for the meningioma.

\begin{figure*}[t]
  \centering
  \includegraphics[width=0.82\textwidth]{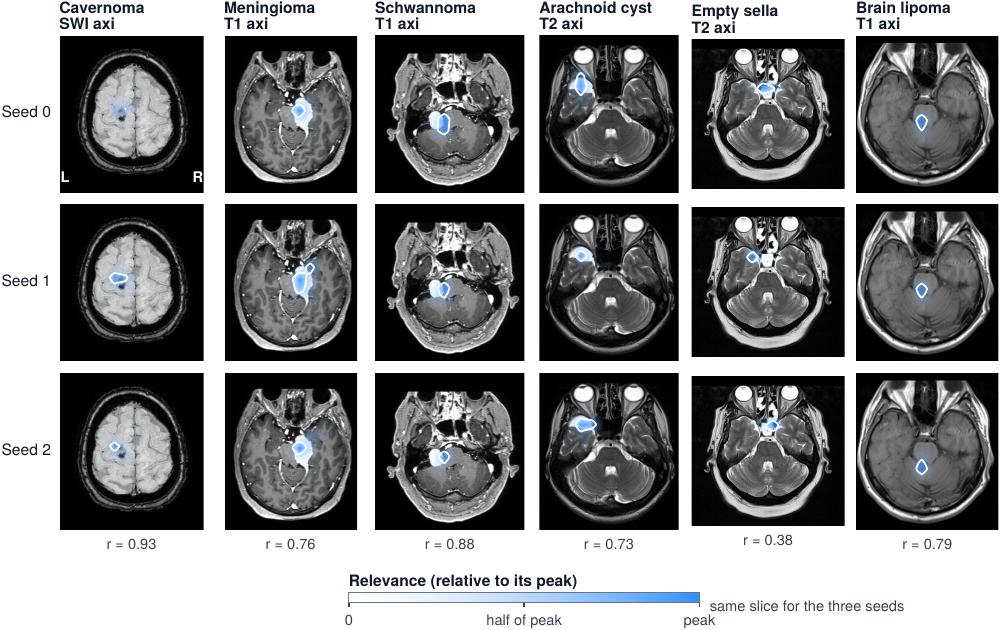}
  \caption{\textbf{Three seeds} on six confidently detected studies, four of them in Fig.~\ref{fig:maps}, same slice. $r$: Pearson
    correlation between the seeds' relevance over the whole study, averaged over the three pairs.}
  \label{fig:maps_seeds}
\end{figure*}

\begin{figure*}[t]
  \centering
  \includegraphics[width=0.82\textwidth]{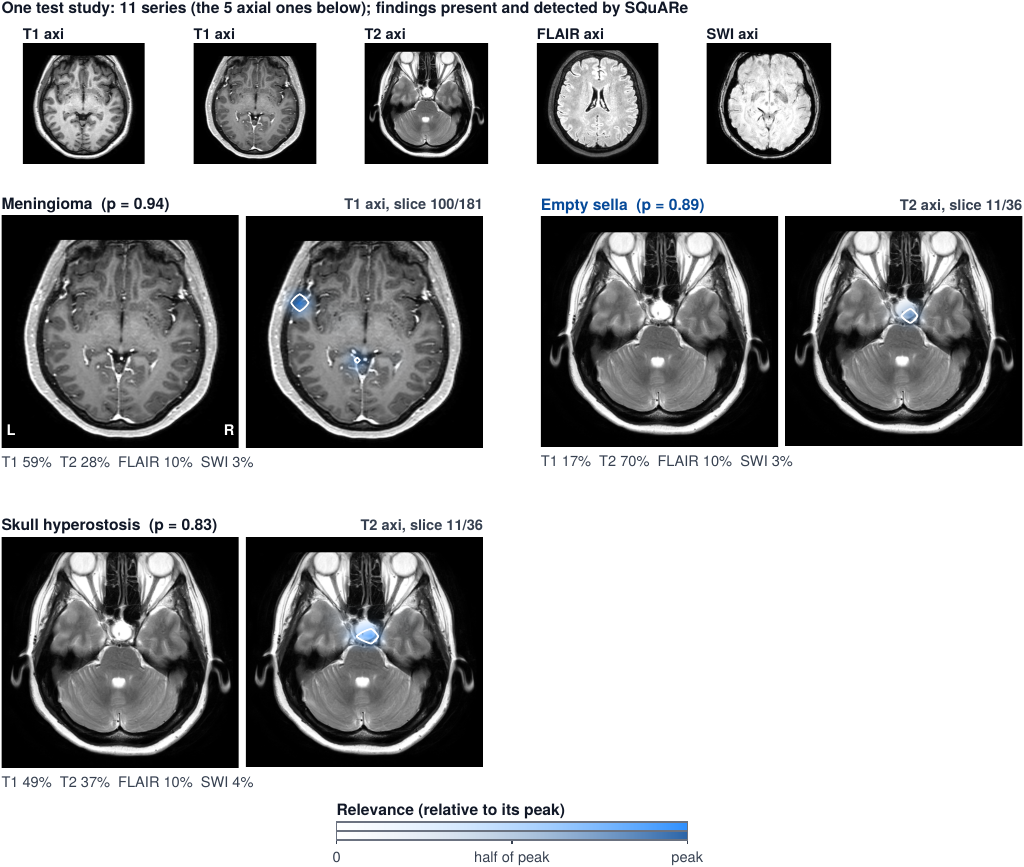}
  \caption{\textbf{Several findings in one study.} Top: the five axial series of a test study. Below:
    the map of each finding that is present and detected, as in Fig.~\ref{fig:maps}.}
  \label{fig:maps_study_a}
\end{figure*}

\paragraph{Several findings and seeds.}
In one study, each finding present gets its own map (Fig.~\ref{fig:maps_study_a}, the study of Fig.~\ref{fig:front}),
and across three seeds the maps of 40 confidently detected studies correlate at 0.73 on average
(Fig.~\ref{fig:maps_seeds}).

\begin{figure*}[t]
  \centering
  \includegraphics[width=0.82\textwidth]{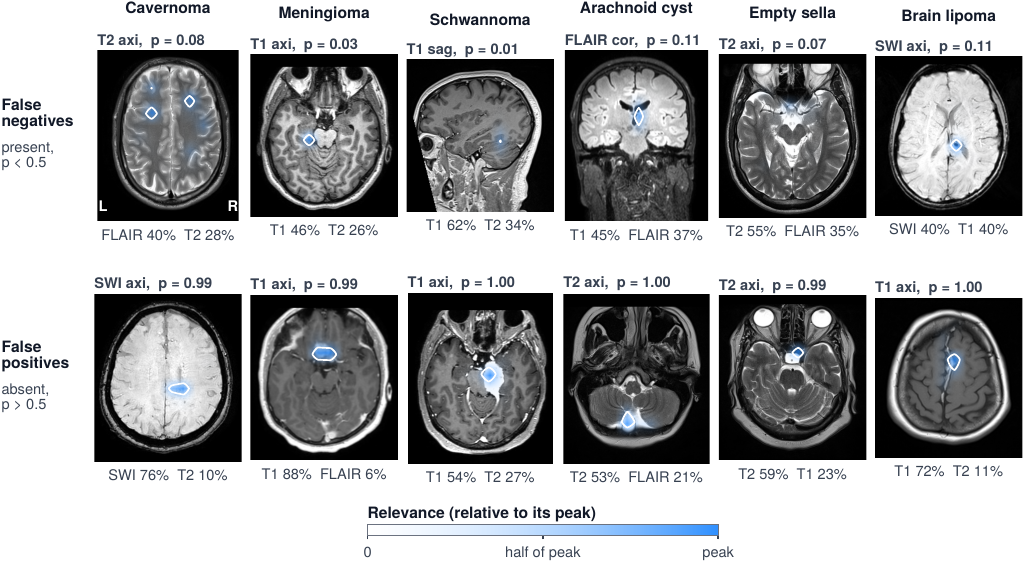}
  \caption{\textbf{Failures.} Top: positive studies that \squF misses ($p<0.5$). Bottom: studies
    without the finding that it calls positive ($p>0.5$). Maps as in Fig.~\ref{fig:maps}; below each
    slice, the two \seqs with the largest share.}
  \label{fig:maps_fail}
\end{figure*}

\paragraph{Failure cases.}
Several false positives fall on a lesion that the study's report describes
(Fig.~\ref{fig:maps_fail}): an enhancing extra-axial mass on the planum sphenoidale taken for a meningioma, a
meningioma of the cerebellopontine angle taken for a schwannoma, which also arises there, and a
capillary telangiectasia taken for a cavernoma. Some missed findings are uncertain in their report, such as a
punctate haemosiderin-containing lesion noted as a possible cavernoma.

\subsection{\Seqs and the radiologist's reading}

\paragraph{Protocol.}
Before seeing any result, a radiologist went through the 37 findings of
\mrrate. For each, they ticked its possible presentations (focal, multifocal or diffuse) and the most frequent
one, the \seqs that show it, and the \seq on which they would make the diagnosis. Twenty-three findings
are mostly focal, ten multifocal and three diffuse. Encephalomalacia, ticked focal and multifocal with no most
frequent presentation, is left out.

\paragraph{Results per finding.}
Figure~\ref{fig:findings}a sets \squF against the best single \seq for each of
\mrrate's 37 findings. Each single-sequence probe is scored on the test studies that hold its \seq, from 3{,}654
for SWI to 5{,}550 for T1, and the best one is picked on the test set, which favours it. \squF is
still above it on 35 findings, all but the aneurysm (70.8 against 77.0 on T1) and the watershed infarct
(93.4 against 97.5 on SWI). Its macro AUC is 89.3,
against 83.2 for the best probe of each finding and 77.4 to 80.0 for each probe alone (one seed each; 79.5 for T1 over
three seeds, Table~\ref{tab:main}). The \meanpred falls below the best probe on 11 findings, 9 of them in the upper half of the figure,
where one \seq shows the finding best. The classifier on acquisition metadata alone reaches 72.7 in macro AUC and
stays below \squF on every finding but the pituitary adenoma (77.2 against 75.5). Against the strongest other
readouts of Tables~\ref{tab:main} and~\ref{tab:mainfine}, \squF's paired interval lies above zero on 10 findings for \abmilF, 11 for the
\concat and 9 for \cta, and below zero only against \cta, on gliosis and the watershed infarct.
Figure~\ref{fig:findings}b removes \seqs at test time. Without FLAIR, T1 or
SWI, most findings barely move, but 26 of the 37 lose more than a point without T2.
Beyond the cavernoma of Sec.~\ref{sec:volumes}, the brain lipoma loses 11.6 points without T1 and the empty sella
11.1 without T2.
Figure~\ref{fig:findings_main} shows the eight brain findings that lose most without T1, T2, FLAIR or SWI, a choice
that does not use the radiologist's reading.
\paragraph{Agreement with the radiologist.}
For 17 of the 32 findings diagnosed on T1, T2, FLAIR or SWI, removing that \seq from every test study costs
\squF the most AUC. By chance, 11 would match ($p=0.004$, permutation of the radiologist's
\seqs over the findings). They match for 12 of the 13 findings diagnosed on T2 and for all three diagnosed on
SWI. The radiologist's \seq is among the two costliest removals for 28 of the 32 findings, against 19 by chance
($p<0.001$), and for 12 of the 16 diagnosed on T1 or FLAIR, against 8 ($p=0.03$). For most findings diagnosed on T1 or FLAIR, \squF leans on T2 first, and removing T2 costs it the most for
24 of the 32 findings. For all 37 findings, the costliest removal is a \seq that the radiologist ticked as
showing the finding (framed in Fig.~\ref{fig:findings}), against 33 expected if their ticks were shuffled across
findings ($p<0.001$).
The radiologist diagnoses four findings on T1CE, which \mrrate does not label apart, so removing
T1 removes it too. Removing T1 costs the most for the meningioma, the metastases and the schwannoma. For the
pituitary adenoma, removing T2 costs slightly more. The aneurysm, diagnosed on MRA, cannot be
tested, since only 12 test studies hold one. The radiologist also names a \seq that \mrrate lacks, DWI,
for infarcts, gliomas and metastases.

\subsection{Expert lesion masks}

\paragraph{Protocol.}
The \radgenome studies of Sec.~\ref{sec:volumes} come with the challenges' lesion segmentations
(App.~\ref{app:corpora}).
Each challenge mask goes through the same resampling as its series in \hlip, so that it lies on the grid
of that series' tokens. The other readouts' maps are their own gradient-weighted attention, and that of the
\meanfeat, which has no attention, is input times gradient. A map's peak is its most relevant token among those at least half in the brain,
that is in the non-zero voxels of the skull-stripped BraTS studies, or in a SynthStrip
mask~\cite{hoopes2022synthstrip} for ISLES and WMH. The peak lies in the lesion when the centre of its block of
voxels does, and within 10\,mm when that centre is at most 10\,mm from the lesion, in the millimetres of the
original series. Since no readout is trained on \radgenome, all of its 1,007 studies are used. Each carries one
class of the dataset's own taxonomy, and four classes match an \mrrate finding: glioma, meningioma and
metastases in BraTS, and infarct in ISLES 2022. The 60 WMH studies match none and serve only as negatives.
The positives are the 612 studies of these four classes that \squF, the four readouts of its size, and \abmilF and
\cta at their default size all detect on their matched finding,
at a probability of at least 0.5 averaged over seeds. A lesion is resolvable when at least one token lies at
least half inside it, and Table~\ref{tab:relevance} keeps these 511 studies. Each measure is computed per seed and
averaged over seeds, then over studies, and intervals draw the studies 1,000 times.
Cerebral oedema, which BraTS segments apart, forms a separate set: the 526 BraTS studies with at least 1\,mL
of oedema, scored on the \mrrate finding of cerebral oedema and measured against the oedema mask alone. Every readout
detects 487 of them, and 397 are resolvable.

\begin{table}[t]
  \centering
  \caption{\textbf{Lesion hit rate of every map:} the maps of Tables~\ref{tab:pooling}
    and~\ref{tab:peak}, with \squF's attention and gradient alone, the \meanfeat and \abmilF at its default size, on
    the same 511 studies. \abmilF and \meanfeat reach \squ's size with an MLP head, \dsmil and \cta by widening. The probe,
    trained on the masks, is not ranked.}
  \label{tab:relevance}
  \footnotesize
  \setlength{\tabcolsep}{4pt}
  \begin{tabular}{lcc}
    \toprule
    & \multicolumn{2}{c}{Hit rate (\% of studies)} \\
    \cmidrule(lr){2-3}
    Map & In the lesion & Within 10\,mm \\
    \midrule
    \multicolumn{3}{l}{\textcolor{cSqText}{\textbf{\squF}}} \\
    \sqrow Relevance & \textbf{76} & \textbf{96} \\
    \sqrow No diversity loss & \underline{69} & \underline{94} \\
    \sqrow Attention only & 63 & 85 \\
    \sqrow Gradient only & 30 & 59 \\
    \grouprule
    \multicolumn{3}{l}{\emph{Other readouts, at \squ's size}} \\
    \abmilF & 38 & 72 \\
    \dsmil & 39 & 57 \\
    \Cta & 45 & 79 \\
    \Meanfeat & 50 & 63 \\
    \grouprule
    \multicolumn{3}{l}{\emph{At other sizes}} \\
    \abmilF{} (0.23\,M) & 55 & 91 \\
    \abmilF, $M=4$ (0.90\,M) & 64 & 88 \\  %
    \grouprule
    \multicolumn{3}{l}{\emph{Dedicated to localisation}} \\
    Probe trained on the masks & 82 & 99 \\
    \grouprule
    \multicolumn{3}{l}{\emph{Without a readout}} \\
    Highest-intensity tokens & 61 & 67 \\
    Random tissue token & 5 & 15 \\
    \bottomrule
  \end{tabular}
\end{table}

\paragraph{Upper reference: a linear probe on the masks.}
To see what \hlip's tokens allow, a logistic regression per class classifies the tokens themselves,
lesion against brain, trained with the masks. Tokens at least half in the lesion are positives, tokens
outside it negatives, and the others are left out of training. It is trained and tested in five folds
split by study, on all of \radgenome's studies of each class (230 to 250, 526 for the oedema set), and its probability is its map. It
tells the lesion from the rest of the brain well (AUC 95 over the voxels, each taking its token's
probability). Trained on about 200 studies per class (420 for oedema), it is an upper reference for the readouts, and only a lower bound on what
the tokens allow.

\begin{figure*}[!htb]
  \centering
  \includegraphics[width=\textwidth]{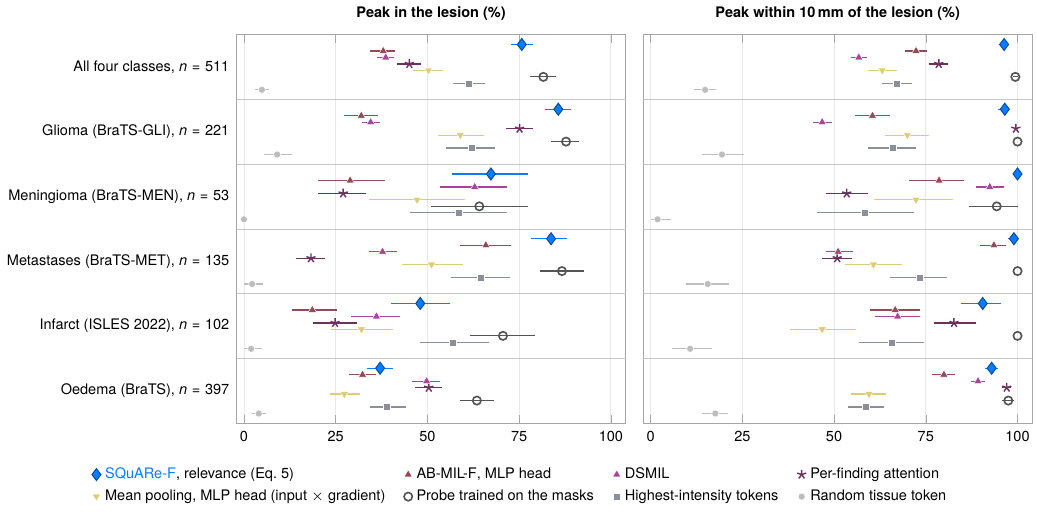}
  \caption{\textbf{Maps against expert lesion masks, per class,} as in Table~\ref{tab:relevance}, for the
    readouts of \squ's size and the references. Top: the 511 studies of the table; below, each class with its source dataset,
    then the separate set of oedemas ($n$ studies). Left: studies whose most relevant token has its centre in
    the lesion. Right: within 10\,mm of it. 95\% intervals over studies.}
  \label{fig:rg_lesion}
\end{figure*}

\paragraph{Peak in the lesion.}
On all 612 studies, \squF's peak lies in the lesion in 67\% of them and within 10\,mm in 93\%, and the
readouts of its size keep their order on the peak in the lesion. On the 511 resolvable studies,
\squF's peak lies in the lesion more often than that of each readout of its size, by 25.4 to 37.8 points (paired over
studies). Its lead is 21.1 points over \abmilF at its default size, 12.0 over \abmilF ($M=4$, $[+9.1, +14.9]$) and
14.5 over the highest-intensity tokens ($[+9.5, +19.4]$), all intervals above zero. Only the probe trained on the
masks does better, by 5.9 points ($[-9.9, -2.0]$). \dsmil's relevance is null on the whole brain in 180 of its
1,533 maps on the resolvable studies (three seeds). Counted as misses, they lower its peak in the lesion from
39\% to 34\%.
Figure~\ref{fig:rg_lesion} breaks the readouts of \squ's
size down by class, with the oedema set last. Among the readouts of its size, \squF's peak is the best placed on all four classes. Only on
oedema, a diffuse lesion outside these classes and outside Table~\ref{tab:peak}, do \dsmil and \cta place theirs
better (50\% against 37\%). The highest-intensity tokens do better than \squF on oedema, and on infarcts, which are bright on
DWI. Figure~\ref{fig:rg_examples} shows one resolvable study per class, drawn at random.

\paragraph{Peak against the probe.}
The probe's most probable token lies in the lesion in 82\% of the resolvable studies, against 76\%
for \squF's peak (Table~\ref{tab:relevance}).
By class, \squF's
peak lies in the tumour in 86, 67 and 84\% of gliomas, meningiomas and metastases, against 88, 64 and 87\% for
the probe, and less often for infarcts (48\%, against 71\%). On the 417 resolvable studies where the probe's
peak lies in the lesion, \squF's lies there in 79\%.

\begin{figure*}[!htb]
  \centering
  \includegraphics[width=\textwidth]{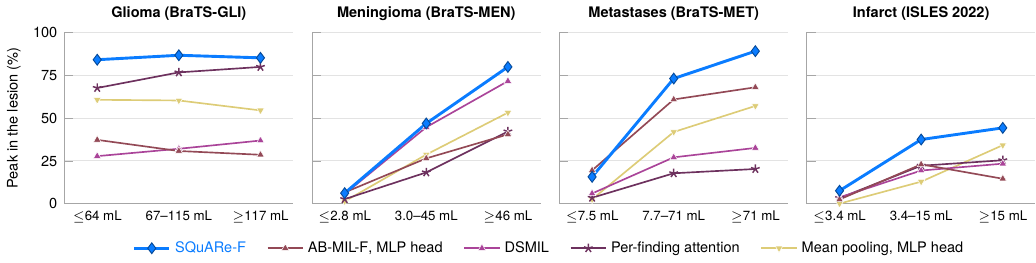}
  \caption{\textbf{Peak in the lesion by lesion size} on \radgenome, read by the readouts trained on \mrrate:
    each class split into thirds of lesion volume, with the volume range of each third below it; a token covers about
    4.4\,mL on BraTS. Share of all studies whose most relevant token has its centre in the lesion, null maps counted as
    misses, for \squF and the readouts of its size.}
  \label{fig:lesion_size}
\end{figure*}

\paragraph{Peak by lesion size.}
We also split all the studies of each class, detected or not, into thirds of lesion volume, counting null
maps as misses (Fig.~\ref{fig:lesion_size}). On the two larger thirds, \squF's peak lies in the lesion more often than that of each
readout of its size in 28 of the 32 comparisons (paired interval above zero), and less often in none. On the
smallest third of meningiomas, metastases and infarcts (at most 2.8 to 7.5\,mL, against about 4.4\,mL for a
token), no readout's peak
lies in the lesion in more than one study in five. On medium and large meningiomas and metastases, removing
the lesion lowers \squF's probability more than that of any readout of its size (a drop of 0.27 to 0.31), whereas on
gliomas the probabilities of \dsmil and \cta drop more.

\subsection{Deletion test}

\begin{figure}[t]
  \centering
  \includegraphics{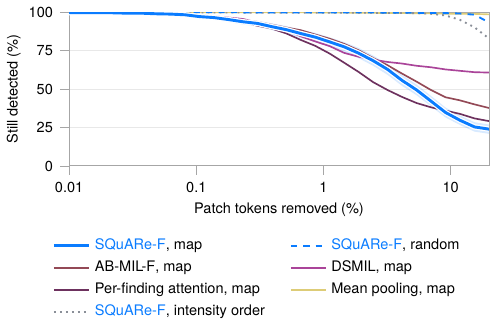}
  \caption{\textbf{Removing tokens until the finding is no longer detected, on \radgenome,} as in
    Fig.~\ref{fig:flip}: the 511 studies of Table~\ref{tab:relevance}. Dotted: the highest-intensity tokens first.}
  \label{fig:flip_rg}
\end{figure}

\begin{figure}[!htb]
  \centering
  \includegraphics{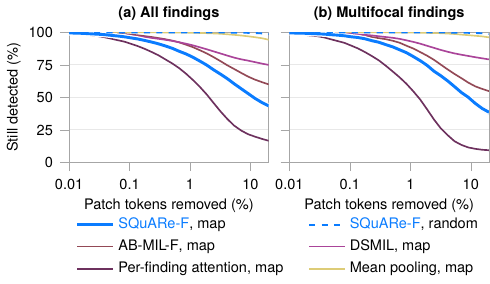}
  \caption{\textbf{Removing tokens until the finding is no longer detected,} as in Fig.~\ref{fig:flip}: (a) all
    4,377 positives of \mrrate detected by the six readouts (those of Fig.~\ref{fig:flip}, at \squ's size, and \abmilF at its default size), (b) 1,779 positives of 10 multifocal findings.}
  \label{fig:flip_more}
\end{figure}

Removing 4\% of the tokens at random flips at most 0.4\% of \mrrate's detected positives, whatever the readout
(\squF's random curve in Fig.~\ref{fig:flip_more}), so the order of each map, not the removal itself, makes the
predictions fall.
On \radgenome, with tokens removed in the order of each map (Fig.~\ref{fig:flip_rg}), \squF's prediction falls
after about 1.3 times as many tokens as the lesion touches.
Over all 4,365 detected
positives of \mrrate with several \seqs, removing the key \seq, the one that holds most of the relevance, is the
most harmful removal in 62\% of them (61 to 63\% across seeds; Sec.~\ref{sec:volumes}), against 34\% for the \seq
with the most tokens and 28\% at random.
We average the test of Fig.~\ref{fig:flip} over the 28 classed findings with at least eight positives detected by the
six readouts (those of Fig.~\ref{fig:flip}, at \squ's size, and \abmilF at its default size). Once 4\% of the tokens are removed, 49\% of a focal finding's positives remain detected on average,
against 57\% for multifocal and 75\% for diffuse findings (56, 63 and 75\% of all the positives of each group, as in
Sec.~\ref{sec:volumes}). Focal findings thus fall more often than the others, by 13 points. The gap's interval stays above zero
when the studies of each finding are drawn ($[+9, +18]$). Drawing the findings themselves widens it to $[-2, +28]$
($[+1, +28]$ at 0.9\% of the tokens), since only ten of these 28 findings are not focal. The gap
moves by less than 2 points if cerebral haemorrhage, often focal according to the radiologist, is classed as focal,
if encephalomalacia goes either way, or if the two findings marked as unsure are left out. The focal findings
that resist are both forms of mastoiditis, the Chiari malformation and subdural haemorrhage.
Figure~\ref{fig:flip_more} shows the curves on all of \mrrate's positives and on the multifocal findings.

\subsection{Maps per finding}

\begin{figure*}[t]
  \centering
  \includegraphics[width=0.82\textwidth]{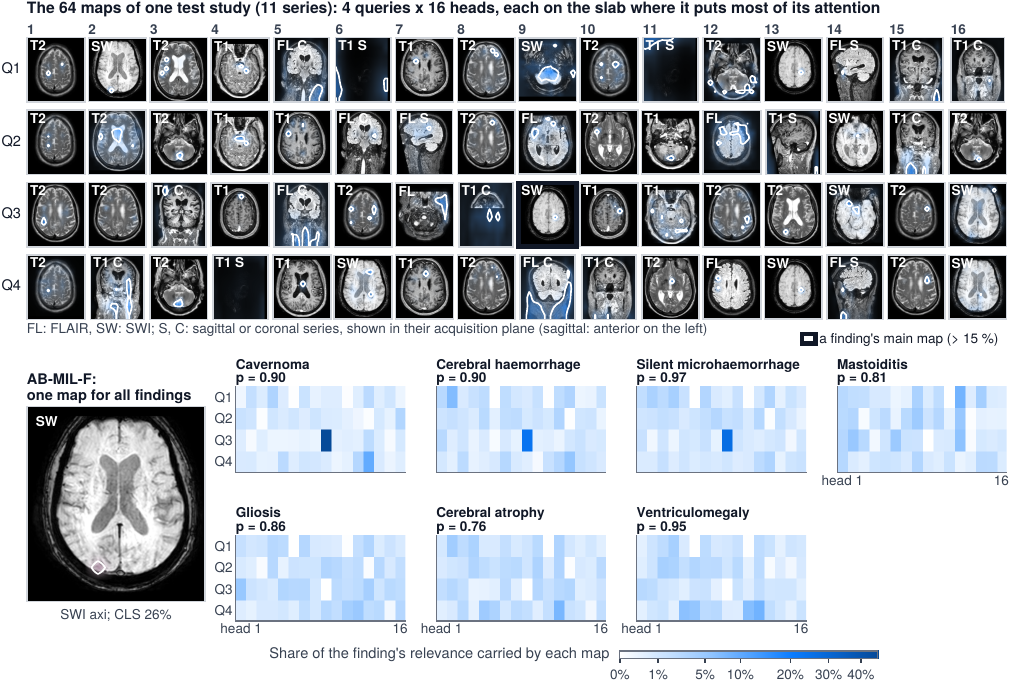}
  \caption{\textbf{The 64 maps of one study,} each on the slab where it puts most of its attention,
    labelled with the \seq of its series (dark frame: a finding's main map). Bottom: \abmilF's single map, and the share
    of each finding's relevance carried by each of \squ's maps.}
  \label{fig:maps_64}
\end{figure*}

\begin{figure*}[t]
  \centering
  \includegraphics[width=0.82\textwidth]{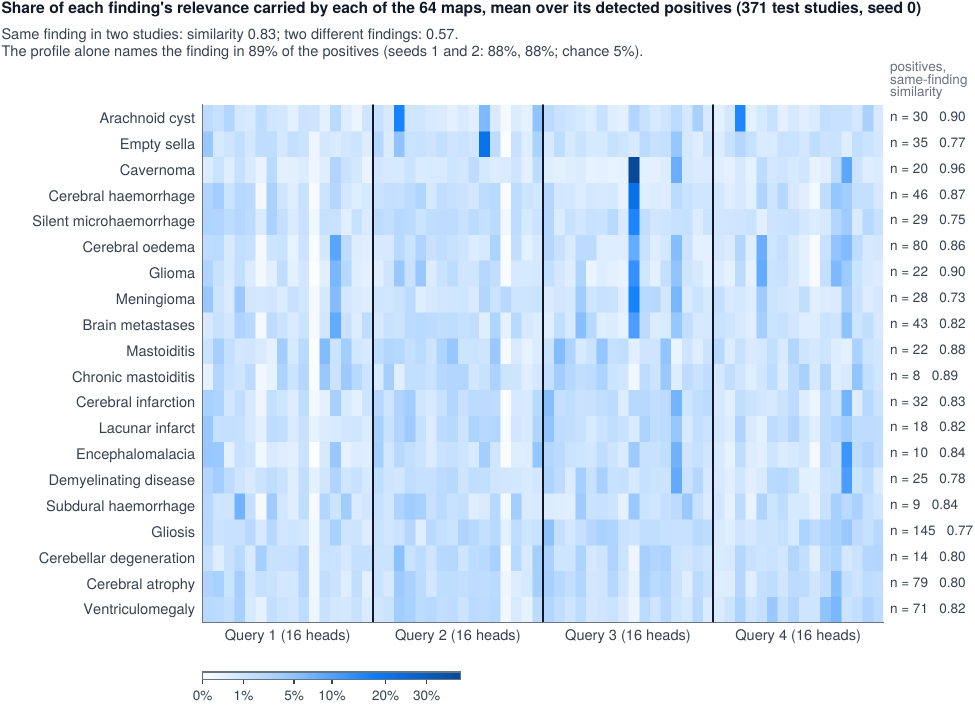}
  \caption{\textbf{Maps per finding.} Share of each finding's relevance carried by each of the 64 maps,
    averaged over its detected positives (371 test studies, seed 0). Right: number of positives, and
    similarity between the profiles of two positives of the finding.}
  \label{fig:maps_profiles}
\end{figure*}

The 64 maps of one study (4 queries, 16 heads) look at different regions, with a mean correlation of
0.06 between them over the test studies (0.15 without the diversity loss, App.~\ref{app:training}), whereas \abmilF has one map for all findings
(Fig.~\ref{fig:maps_64}). Averaged over the detected positives of 371 test studies, the share of a
finding's relevance carried by each map forms a profile of its own (Fig.~\ref{fig:maps_profiles}). Two
positives of the same finding have closer profiles than two different findings (similarity 0.83 against
0.57). In sample, the nearest mean profile names the finding in 89\% of the positives (88\% with the other two seeds),
against 5\% by chance over 20 findings.

\clearpage
\makeatletter\global\@colroom\@colht\makeatother%
\section{Ablations}
\label{app:params}
\label{app:results}

Unless stated otherwise, the analyses below use \hlip on \mrrate. Tables~\ref{tab:abl_input}
to~\ref{tab:abl_assume} give \squ's ablations, one question each, Table~\ref{tab:abl_div} those of the diversity loss
(App.~\ref{app:training}), and Table~\ref{tab:budget} gives every readout at each input, with its trained parameters.

\begin{table}[!htb]
  \centering
  \caption{\textbf{Ablations: input.} Change to \squF{} on \mrrate with \hlip ($M=4$, $h=16$, feed-forward width $2D$, $\lambda=0.1$): test macro AUC and
    $\Delta$, grey when the paired 95\% interval includes zero.}
  \label{tab:abl_input}
  \label{tab:ablations}%
  \footnotesize
  \setlength{\tabcolsep}{4pt}
  \begin{tabular}{lcc}
    \toprule
    Input & Macro AUC & $\Delta$ \\
    \midrule
    \sqrow \squF{} (reference) & 89.34 & \\
    \grouprule
    One vector per volume (\squC) & 88.23 & $-$1.1 \\
    CLS token and patch mean & 88.65 & $-$0.7 \\
    CLS and mean of all 12 layers & 88.65 & $-$0.7 \\
    \Alltok{} + CLS and mean of 12 layers & 89.26 & \textcolor{black!40}{$-$0.1} \\
    \bottomrule
  \end{tabular}
\end{table}

\paragraph{Input and projection head.}
\label{sec:read}
\label{sec:hold}

\label{sec:cost}%
With \hlip, finer input helps \squ, provided a feed-forward block follows the attention. With that block, all 1{,}569
tokens of a volume add 0.7 points over its CLS token and patch mean, and without it they add nothing.
With \neurovfm they add 2.8 points (87.8 against 85.1), and with \prima they stay on par (82.7 against 83.3).
On CT, all of \merlin's patch tokens, taken before its head, add 1.5 and 1.2 points over its vector after the head on
\ctone and \cttwo (81.3 and 79.0 against 79.8 and 77.7). Those of \jolia, whose three scales give about 33{,}000 tokens per volume, cost 1.0 and
4.1 points (80.2 and 78.3 against 81.2 and 82.4).
Reading every layer, which helps attentive probes~\cite{ciernik2026alf}, brings no gain on \hlip. Features taken
before \hlip's projection head help every readout, as they help linear probes~\cite{chen2020simclr}, which suggests
that this head, trained to match text, drops information the findings need.

\begin{table}[t]
  \centering
  \caption{\textbf{Ablations: block,} as in Table~\ref{tab:abl_input}. Untrained: the block at its random
    initialisation, frozen, with only the linear head trained.}
  \label{tab:abl_block}
  \footnotesize
  \setlength{\tabcolsep}{4pt}
  \begin{tabular}{lcc}
    \toprule
    Block & Macro AUC & $\Delta$ \\
    \midrule
    \sqrow \squF{} (reference) & 89.34 & \\
    \grouprule
    No feed-forward block & 88.74 & $-$0.6 \\
    Feed-forward width $D$ & 88.97 & $-$0.4 \\
    Feed-forward width $4D$ & 89.40 & \textcolor{black!40}{+0.1} \\
    No query and key projections & 89.08 & \textcolor{black!40}{$-$0.3} \\
    Self-attention among the queries & 88.71 & $-$0.6 \\
    Untrained block, head only & 84.33 & $-$5.0 \\
    \bottomrule
  \end{tabular}
\end{table}

\begin{table}[t]
  \centering
  \caption{\textbf{Ablations: queries and heads,} as in Table~\ref{tab:abl_input}. Last column: \squC, the same
    configuration on one vector per volume (no interval).}
  \label{tab:abl_queries}
  \footnotesize
  \setlength{\tabcolsep}{4pt}
  \begin{tabular}{lccc}
    \toprule
    & \multicolumn{2}{c}{\squF} & \squC \\
    \cmidrule(lr){2-3}\cmidrule(lr){4-4}
    Queries, heads & Macro AUC & $\Delta$ & Macro AUC \\
    \midrule
    $M=1$ & 88.72 & $-$0.6 & 88.03 \\
    $M=2$ & 89.29 & \textcolor{black!40}{0.0} & 88.09 \\  %
    $M=3$ & 89.22 & \textcolor{black!40}{$-$0.1} & -- \\
    \sqrow $M=4$ (reference) & 89.34 & & 88.23 \\
    $M=8$ & 89.28 & \textcolor{black!40}{$-$0.1} & 88.16 \\
    $M=16$ & 89.19 & \textcolor{black!40}{$-$0.2} & 88.17 \\  %
    \grouprule
    $h=1$ & -- & & 87.60 \\  %
    $h=4$ & 89.13 & \textcolor{black!40}{$-$0.2} & -- \\
    \sqrow $h=16$ (reference) & 89.34 & & 88.23 \\
    $h=32$ & 89.29 & \textcolor{black!40}{$-$0.1} & -- \\
    \bottomrule
  \end{tabular}
\end{table}

\begin{table}[t]
  \centering
  \caption{\textbf{Ablations: what the other approaches assume,} as in Table~\ref{tab:abl_input}.}
  \label{tab:abl_assume}
  \footnotesize
  \setlength{\tabcolsep}{4pt}
  \begin{tabular}{lcc}
    \toprule
    Added to \squF & Macro AUC & $\Delta$ \\
    \midrule
    \sqrow \squF{} (reference) & 89.34 & \\
    \grouprule
    \Seq and plane of each volume & 89.24 & \textcolor{black!40}{$-$0.1} \\
    One query per finding ($M=37$) & 88.71 & $-$0.6 \\
    \bottomrule
  \end{tabular}
\end{table}

\paragraph{Design of \squ.}
\label{sec:design}

\squ trains 5.4\,M parameters, small next to \hlip's frozen 88.6\,M, and training them matters. Left at its
random initialisation, with only the head trained, the block loses 1.8 points with one vector per volume and
5.0 with \alltok, and its maps peak in the lesion in 5\% of the RadGenome studies of Table~\ref{tab:peak} (\squ: 76\%). \squ's size is not what sets it apart. At \squ's size, every other readout stays at least
1.6 points below it on \alltok, \cta and \dsmil included (Table~\ref{tab:budget}). \squs, every part of \squ at
width 112, still leads \abmil, which is larger, at every input. Its lead is 2.0 points with one vector per volume
(87.9 against 85.8), 0.8 on the CLS token and patch mean (88.4 against 87.7) and 0.9 on \alltok (88.9 against 88.0
for \abmilF). It stays within half a point of \squ.
\squ's block is closest to the Pooling by Multihead Attention of the Set Transformer, cited in Sec.~\ref{sec:related}, whose
learned seeds act as queries, but without the self-attention that the Set Transformer adds among the elements and
among the outputs. Attention among the volumes, through a transformer over their vectors, adds nothing (87.8 against
88.2 for \squC, Tables~\ref{tab:main} and~\ref{tab:pooling}), and self-attention among the queries, as in
Perceiver's latent transformer, costs 0.6 points (Table~\ref{tab:abl_block}). The feed-forward block adds 0.6 points
and a width of $2D$ suffices. \squ is stable from 2 to 16 queries
and from 4 to 32 heads, and only a single query loses 0.6 points (Table~\ref{tab:abl_queries}). With one vector per volume, a single head
costs more than a single query (87.6 and 88.0 against 88.2), since a single query still has one attention map per
head. Several queries matter more for the maps: with one
or two queries, the maps peak in the lesion in 67\% and 68\% of the RadGenome studies of Table~\ref{tab:peak}, against 76\% with four. Adding what the other approaches
assume brings no gain either (Table~\ref{tab:abl_assume}). The \seq and plane of each volume leave \squ
within the spread of its seeds, and one query per finding lowers it by 0.6 points.

\paragraph{Readouts at the same input.}
\label{sec:analysis}

On \mrrate with one vector per volume, \squ leads \meanpred by 5.2 points. Training the head on each study's mean
feature, rather than on individual volumes that may not show its findings, brings 2.8 of them. \squ's block brings
the rest, whereas \abmil's single weighting adds nothing to the mean (Table~\ref{tab:budget}).
The \concat, with an MLP head of \squ's size and run on \mrrate only, comes within noise of \squ on the CLS token and
patch mean (Table~\ref{tab:budget}), but it needs the \seq of each volume and cannot take \alltok, on which \squ gains
another 0.7 points. With its default linear head, it trails \squ by 2.0 to 6.4 points on \ctone
(Table~\ref{tab:pairsci}). Study composition accounts for little of the lead: a
classifier on acquisition metadata alone stays below every readout trained on the same dataset, and on \mrrate's 5{,}440 head-only studies the readouts keep the same order.
On one H100, training \squ on cached vectors, one per volume, takes 4.5 to 6.6\,h, with the runs of a learning-rate
grid trained together.
\begin{table}[t]
  \centering
  \caption{\textbf{Readouts at each input} on \mrrate with \hlip, grouped by trained parameters.
    One vector:
    after \hlip's projection head; CLS, mean and \alltok: before it. No FFN: \squ without its feed-forward
    block and diversity loss, and without its input projection on one or two tokens. \squs: every part of
    \squ at width 112, about \abmil's size. MLP head: the readout's linear head replaced by an MLP of the
    size of its group; \dsmil and \cta widened to \squ's size. Every layer: the CLS token and patch mean of each of \hlip's
    12 layers; + every layer: \alltok and these. Markers as in the figures; the best of each group is shaded and in bold. \hlip's frozen vision tower has 88.6\,M parameters.}
  \label{tab:budget}\label{tab:grain}\label{tab:params}
  \footnotesize
  \setlength{\tabcolsep}{2.5pt}%
  \begin{tabular}{llrc}
    \toprule
    Readout & Input & Params & Macro AUC \\
    \midrule
    \multicolumn{4}{l}{\textbf{\emph{Under 2\,M parameters}}} \\
    \mk{cEmb}{pentagon*}{2.1pt}{0}Study embedding, linear & study vector & 0.03\,M & 86.33 \\
    \grouprule
    \mk{cProbe!85!black}{x}{2.2pt}{0}\Svprobe{} & one T1 & 0.03\,M & 79.51 \\  %
    \grouprule
    \mk{cPred}{*}{1.8pt}{0}\Meanpred{} & one vector & 0.03\,M & 83.02 \\
    \mk{cFeat}{triangle*}{2.1pt}{180}\Meanfeat{} & one vector & 0.03\,M & 85.78 \\  %
    \mk{cConcat}{square*}{1.7pt}{0}\Concat{} & one vector & 0.14\,M & 87.18 \\
    \mk{cAbmil}{triangle*}{2.1pt}{0}\abmil{} & one vector & 0.23\,M & 85.84 \\
    \mk{cAbmil}{triangle*}{2.1pt}{0}\abmil, $M=4$ & one vector & 0.90\,M & 87.21 \\  %
    \mk{cCta}{star}{2.4pt}{0}\Cta{} & one vector & 0.92\,M & 87.34 \\  %
    \mk{black!35}{diamond*}{2.4pt}{0}Untrained block, head only & one vector & 0.11\,M & 86.45 \\
    \mk{cSq}{diamond*}{2.4pt}{0}\textcolor{cSqText}{\squs} & one vector & 0.21\,M & 87.88 \\  %
    \grouprule
    \mk{cPred}{*}{1.8pt}{0}\Meanpred{} & CLS, mean & 0.06\,M & 84.43 \\  %
    \mk{cFeat}{triangle*}{2.1pt}{180}\Meanfeat{} & CLS, mean & 0.06\,M & 87.50 \\  %
    \mk{cConcat}{square*}{1.7pt}{0}\Concat{} & CLS, mean & 0.28\,M & 87.74 \\
    \mk{cAbmil}{triangle*}{2.1pt}{0}\abmil{} & CLS, mean & 0.45\,M & 87.68 \\
    \mk{cSqCm}{diamond*}{2.4pt}{0}\textcolor{cSqText}{\squs} & CLS, mean & 0.21\,M & 88.43 \\  %
    \grouprule
    \mk{cAbmilTok}{triangle*}{2.1pt}{0}\abmilF{} & \alltok{} & 0.23\,M & 88.02 \\
    \mk{cAbmilTok}{triangle*}{2.1pt}{0}\abmilF, $M=4$ & \alltok{} & 0.90\,M & 88.42 \\  %
    \mk{black!35}{diamond*}{2.4pt}{0}Untrained block, head only & \alltok{} & 0.11\,M & 84.33 \\
    \sqrow \mk{cSqTok}{diamond*}{2.4pt}{0}\textcolor{cSqText}{\squs} & \alltok{} & 0.21\,M & \textbf{88.89} \\  %
    \midrule
    \multicolumn{4}{l}{\textbf{\emph{2 to 5\,M parameters}}} \\
    \mk{cAbmil}{triangle*}{2.1pt}{0}\abmil, MLP head & one vector & 2.48\,M & 86.36 \\
    \mk{cSq}{diamond*}{2.4pt}{0}\textcolor{cSqText}{\squ}, no FFN & one vector & 2.48\,M & 88.00 \\
    \grouprule
    \sqrow \mk{cSqCm}{diamond*}{2.4pt}{0}\textcolor{cSqText}{\squ}, no FFN & CLS, mean & 2.48\,M & \textbf{88.64} \\
    \grouprule
    \mk{cSqTok}{diamond*}{2.4pt}{0}\textcolor{cSqText}{\squF}, no FFN & \alltok{} & 3.08\,M & 88.50 \\
    \midrule
    \multicolumn{4}{l}{\textbf{\emph{More than 5\,M parameters}}} \\
    \mk{cEmb}{pentagon*}{2.1pt}{0}Study embedding, MLP head & study vector & 5.44\,M & 87.10 \\
    \grouprule
    \hphantom{\mk{black}{*}{2.1pt}{0}}Transformer over volumes & one vector & 5.44\,M & 87.80 \\  %
    \mk{cSq}{diamond*}{2.4pt}{0}\sqname & one vector & 5.44\,M & 88.23 \\
    \grouprule
    \mk{cPred}{*}{1.8pt}{0}\Meanpred, MLP head & CLS, mean & 5.44\,M & 84.72 \\
    \mk{cFeat}{triangle*}{2.1pt}{180}\Meanfeat, MLP head & CLS, mean & 5.44\,M & 87.95 \\
    \mk{cConcat}{square*}{1.7pt}{0}\Concat, MLP head & CLS, mean & 5.44\,M & 88.50 \\
    \mk{cAbmil}{triangle*}{2.1pt}{0}\abmil, MLP head & CLS, mean & 5.44\,M & 88.14 \\
    \mk{cSqCm}{diamond*}{2.4pt}{0}\textcolor{cSqText}{\squ}, every layer & CLS, mean & 11.95\,M & 88.65 \\  %
    \mk{cSqCm}{diamond*}{2.4pt}{0}\sqname & CLS, mean & 5.44\,M & 88.65 \\
    \grouprule
    \mk{cFeat}{triangle*}{2.1pt}{180}\Meanfeat, MLP head & \alltok{} & 5.44\,M & 86.10 \\
    \mk{cAbmilTok}{triangle*}{2.1pt}{0}\abmilF, MLP head & \alltok{} & 5.44\,M & 87.74 \\
    \mk{cDsmil}{triangle*}{2.1pt}{0}\dsmil{} & \alltok{} & 5.44\,M & 87.44 \\  %
    \mk{cCta}{star}{2.4pt}{0}\Cta{} & \alltok{} & 5.44\,M & 87.33 \\  %
    \mk{cSqTok}{diamond*}{2.4pt}{0}\textcolor{cSqText}{\squF}, + every layer & \alltok{} & 5.44\,M & 89.26 \\  %
    \sqrow \mk{cSqTok}{diamond*}{2.4pt}{0}\textcolor{cSqText}{\textbf{\squF}} & \alltok{} & 5.44\,M & \textbf{89.34} \\
    \bottomrule
  \end{tabular}

\end{table}


\begin{thebibliography}{58}
\providecommand{\natexlab}[1]{#1}
\providecommand{\url}[1]{\texttt{#1}}
\expandafter\ifx\csname urlstyle\endcsname\relax
  \providecommand{\doi}[1]{doi: #1}\else
  \providecommand{\doi}{doi: \begingroup \urlstyle{rm}\Url}\fi

\bibitem[{Forithmus}(2026)]{forithmus2026mrrate}
{Forithmus}.
\newblock {MR-RATE}: A vision-language foundation model and dataset for
  magnetic resonance imaging.
\newblock Hugging Face dataset, 2026.

\bibitem[Blankemeier et~al.(2026)Blankemeier, Kumar, Cohen, Liu, Liu, Van~Veen,
  Gardezi, Yu, Paschali, Chen, et~al.]{blankemeier2026merlin}
Louis Blankemeier, Ashwin Kumar, Joseph~Paul Cohen, Jiaming Liu, Longchao Liu,
  Dave Van~Veen, Syed Jamal~Safdar Gardezi, Hongkun Yu, Magdalini Paschali,
  Zhihong Chen, et~al.
\newblock {Merlin}: A computed tomography vision--language foundation model and
  dataset.
\newblock \emph{Nature}, 652\penalty0 (8112):\penalty0 1318--1328, 2026.
\newblock \doi{10.1038/s41586-026-10181-8}.

\bibitem[Hamamci et~al.(2026)Hamamci, Er, Wang, Almas, Simsek, Esirgun, Dogan,
  Durugol, Hou, Shit, et~al.]{hamamci2026generalist}
Ibrahim~Ethem Hamamci, Sezgin Er, Chenyu Wang, Furkan Almas, Ayse~Gulnihan
  Simsek, Sevval~Nil Esirgun, Irem Dogan, Omer~Faruk Durugol, Benjamin Hou,
  Suprosanna Shit, et~al.
\newblock Generalist foundation models from a multimodal dataset for {3D}
  computed tomography.
\newblock \emph{Nature Biomedical Engineering}, 10\penalty0 (8):\penalty0
  1610--1628, 2026.
\newblock \doi{10.1038/s41551-025-01599-y}.

\bibitem[Pai et~al.(2025)Pai, Hadzic, Bontempi, Bressem, Kann, Fedorov, Mak,
  and Aerts]{pai2025ctfm}
Suraj Pai, Ibrahim Hadzic, Dennis Bontempi, Keno Bressem, Benjamin~H. Kann,
  Andriy Fedorov, Raymond~H. Mak, and Hugo J. W.~L. Aerts.
\newblock Vision foundation models for computed tomography.
\newblock \emph{arXiv preprint arXiv:2501.09001}, 2025.

\bibitem[Dancette et~al.(2025)Dancette, Khlaut, Saporta, Philippe, Ferreres,
  Callard, Danielou, Alberge, Machado, Tordjman, Dupuis, Le~Floch, Du~Terrail,
  Moshiri, Dercle, Boeken, Gregory, Ronot, Legou, Roux, Sapoval, Manceron, and
  H{\'e}rent]{dancette2025curia}
Corentin Dancette, Julien Khlaut, Antoine Saporta, Helene Philippe, Elodie
  Ferreres, Baptiste Callard, Th{\'e}o Danielou, L{\'e}o Alberge, L{\'e}o
  Machado, Daniel Tordjman, Julie Dupuis, Korentin Le~Floch, Jean Du~Terrail,
  Mariam Moshiri, Laurent Dercle, Tom Boeken, Jules Gregory, Maxime Ronot,
  Fran{\c{c}}ois Legou, Pascal Roux, Marc Sapoval, Pierre Manceron, and Paul
  H{\'e}rent.
\newblock {Curia}: A multi-modal foundation model for radiology.
\newblock \emph{arXiv preprint arXiv:2509.06830}, 2025.

\bibitem[Saporta et~al.(2026)Saporta, Callard, Dancette, Khlaut, Corbi{\`e}re,
  Butsanets, Prat, and Manceron]{saporta2026curia2miccai}
Antoine Saporta, Baptiste Callard, Corentin Dancette, Julien Khlaut, Charles
  Corbi{\`e}re, Leo Butsanets, Amaury Prat, and Pierre Manceron.
\newblock {Curia-2}: Scaling self-supervised learning for radiology foundation
  models.
\newblock In \emph{Medical Image Computing and Computer Assisted Intervention
  (MICCAI)}, volume 16879 of \emph{Lecture Notes in Computer Science}, pages
  144--154, 2026.
\newblock \doi{10.1007/978-3-032-38062-3_14}.

\bibitem[Claessens et~al.(2026)Claessens, Viviers, D'Amicantonio, Bondarev, and
  van~der Sommen]{claessens2026spectre}
Cris Claessens, Christiaan Viviers, Giacomo D'Amicantonio, Egor Bondarev, and
  Fons van~der Sommen.
\newblock Scaling self-supervised and cross-modal pretraining for volumetric
  {CT} transformers.
\newblock In \emph{IEEE/CVF Conference on Computer Vision and Pattern
  Recognition (CVPR)}, pages 13636--13647, 2026.

\bibitem[Kondepudi et~al.(2026)Kondepudi, Rao, Zhao, Lyu, Harake, Banerjee,
  Ogle, Joshi, Meissner, Hou, Jiang, Chowdury, Srinivasan, Athey, Gulani,
  Pandey, Lee, and Hollon]{kondepudi2026neurovfm}
Akhil Kondepudi, Akshay Rao, Chenhui Zhao, Yiwei Lyu, Samir Harake, Soumyanil
  Banerjee, Jacob Ogle, Rushikesh Joshi, Anna-Katharina Meissner, Xinhai Hou,
  Cheng Jiang, Asadur Chowdury, Ashok Srinivasan, Brian Athey, Vikas Gulani,
  Aditya Pandey, Honglak Lee, and Todd Hollon.
\newblock Health system learning enables generalist neuroimaging models.
\newblock \emph{Nature Medicine}, 32\penalty0 (8):\penalty0 2831--2837, 2026.
\newblock \doi{10.1038/s41591-026-04497-1}.

\bibitem[Salome et~al.(2023)Salome, Sforazzini, Brugnara, Kudak, Dostal,
  Herold-Mende, Heiland, Debus, Abdollahi, and Knoll]{salome2023mrclass}
Patrick Salome, Francesco Sforazzini, Gianluca Brugnara, Andreas Kudak,
  Matthias Dostal, Christel Herold-Mende, Sabine Heiland, J{\"u}rgen Debus,
  Amir Abdollahi, and Maximilian Knoll.
\newblock {MR-Class}: A {Python} tool for brain {MR} image classification
  utilizing one-vs-all {DCNNs} to deal with the open-set recognition problem.
\newblock \emph{Cancers}, 15\penalty0 (6):\penalty0 1820, 2023.
\newblock \doi{10.3390/cancers15061820}.

\bibitem[Kasmanoff et~al.(2023)Kasmanoff, Lee, Razavian, and
  Lui]{kasmanoff2023series}
Noah Kasmanoff, Matthew~D. Lee, Narges Razavian, and Yvonne~W. Lui.
\newblock Deep multi-task learning and random forest for series classification
  by pulse sequence type and orientation.
\newblock \emph{Neuroradiology}, 65\penalty0 (1):\penalty0 77--87, 2023.
\newblock \doi{10.1007/s00234-022-03023-7}.

\bibitem[Zhao et~al.(2026)Zhao, Lyu, Chowdury, Harake, Kondepudi, Rao, Hou,
  Lee, and Hollon]{zhao2026hlip}
Chenhui Zhao, Yiwei Lyu, Asadur Chowdury, Edward Harake, Akhil Kondepudi,
  Akshay Rao, Xinhai Hou, Honglak Lee, and Todd Hollon.
\newblock Towards scalable language-image pre-training for {3D} medical
  imaging.
\newblock \emph{Transactions on Machine Learning Research}, 2026.

\bibitem[Lyu et~al.(2026)Lyu, Harake, Chowdury, Banerjee, Gologorsky, Liu,
  Meissner, Rao, Zhao, Kondepudi, Jiang, Hou, Joshi, Neuschmelting, Srinivasan,
  Kleindorfer, Athey, Gulani, Pandey, Lee, and Hollon]{lyu2026prima}
Yiwei Lyu, Samir Harake, Asadur Chowdury, Soumyanil Banerjee, Rachel
  Gologorsky, Shixuan Liu, Anna-Katharina Meissner, Akshay Rao, Chenhui Zhao,
  Akhil Kondepudi, Cheng Jiang, Xinhai Hou, Rushikesh~S. Joshi, Volker
  Neuschmelting, Ashok Srinivasan, Dawn Kleindorfer, Brian Athey, Vikas Gulani,
  Aditya Pandey, Honglak Lee, and Todd Hollon.
\newblock Learning neuroimaging models from health system-scale data.
\newblock \emph{Nature Biomedical Engineering}, 10\penalty0 (8):\penalty0
  1646--1658, 2026.
\newblock \doi{10.1038/s41551-025-01608-0}.

\bibitem[Agrawal et~al.(2025)Agrawal, Liu, Lian, Nercessian, Harguindeguy, Wu,
  Mikhael, Lin, Sequist, Fintelmann, Darrell, Bai, Chung, and
  Yala]{agrawal2025pillar0}
Kumar~Krishna Agrawal, Longchao Liu, Long Lian, Michael Nercessian, Natalia
  Harguindeguy, Yufu Wu, Peter Mikhael, Gigin Lin, Lecia~V. Sequist, Florian
  Fintelmann, Trevor Darrell, Yutong Bai, Maggie Chung, and Adam Yala.
\newblock {Pillar-0}: A new frontier for radiology foundation models.
\newblock \emph{arXiv preprint arXiv:2511.17803}, 2025.

\bibitem[Yamamoto and Kikuchi(2026)]{yamamoto2026totalfm}
Kohei Yamamoto and Tomohiro Kikuchi.
\newblock {TotalFM}: An organ-separated {3D-CT} foundation model leveraging
  large-scale routine clinical radiology data.
\newblock In \emph{Medical Image Computing and Computer Assisted Intervention
  (MICCAI)}, volume 16879 of \emph{Lecture Notes in Computer Science}, pages
  602--612, 2026.
\newblock \doi{10.1007/978-3-032-38062-3_56}.

\bibitem[Menze et~al.(2015)Menze, Jakab, Bauer, Kalpathy-Cramer, Farahani,
  Kirby, Burren, Porz, Slotboom, Wiest, et~al.]{menze2015brats}
Bjoern~H. Menze, Andras Jakab, Stefan Bauer, Jayashree Kalpathy-Cramer, Keyvan
  Farahani, Justin Kirby, Yuliya Burren, Nicole Porz, Johannes Slotboom, Roland
  Wiest, et~al.
\newblock The multimodal brain tumor image segmentation benchmark ({BRATS}).
\newblock \emph{IEEE Transactions on Medical Imaging}, 34\penalty0
  (10):\penalty0 1993--2024, 2015.
\newblock \doi{10.1109/TMI.2014.2377694}.

\bibitem[Isensee et~al.(2021)Isensee, Jaeger, Kohl, Petersen, and
  Maier-Hein]{isensee2021nnunet}
Fabian Isensee, Paul~F. Jaeger, Simon A.~A. Kohl, Jens Petersen, and Klaus~H.
  Maier-Hein.
\newblock {nnU-Net}: A self-configuring method for deep learning-based
  biomedical image segmentation.
\newblock \emph{Nature Methods}, 18\penalty0 (2):\penalty0 203--211, 2021.
\newblock \doi{10.1038/s41592-020-01008-z}.

\bibitem[Liu et~al.(2023)Liu, Wei, Lu, Sun, Wang, and Zheng]{liu2023m3ae}
Hong Liu, Dong Wei, Donghuan Lu, Jinghan Sun, Liansheng Wang, and Yefeng Zheng.
\newblock {M3AE}: Multimodal representation learning for brain tumor
  segmentation with missing modalities.
\newblock In \emph{AAAI Conference on Artificial Intelligence}, volume~37,
  pages 1657--1665, 2023.
\newblock \doi{10.1609/aaai.v37i2.25253}.

\bibitem[Jaegle et~al.(2021)Jaegle, Gimeno, Brock, Zisserman, Vinyals, and
  Carreira]{jaegle2021perceiver}
Andrew Jaegle, Felix Gimeno, Andrew Brock, Andrew Zisserman, Oriol Vinyals, and
  Jo{\~a}o Carreira.
\newblock Perceiver: General perception with iterative attention.
\newblock In \emph{International Conference on Machine Learning (ICML)}, volume
  139, pages 4651--4664, 2021.

\bibitem[Khlaut et~al.(2026)Khlaut, Corbi{\`e}re, Callard, Prat, Butsanets,
  Saporta, Danielou, Machado, Le~Floch, Boeken, Manceron, and
  Dancette]{khlaut2026jolia}
Julien Khlaut, Charles Corbi{\`e}re, Baptiste Callard, Amaury Prat, Leo
  Butsanets, Antoine Saporta, Th{\'e}o Danielou, Leo Machado, Korentin
  Le~Floch, Tom Boeken, Pierre Manceron, and Corentin Dancette.
\newblock {Jolia}: Concept-level vision-language alignment for {3D} {CT}
  contrastive learning.
\newblock \emph{arXiv preprint arXiv:2606.24570}, 2026.

\bibitem[Shui et~al.(2025)Shui, Zhang, Cao, Wang, Guo, Lu, Yang, Ye, Liang,
  Zhang, and Zhang]{shui2025fvlm}
Zhongyi Shui, Jianpeng Zhang, Weiwei Cao, Sinuo Wang, Ruizhe Guo, Le~Lu, Lin
  Yang, Xianghua Ye, Tingbo Liang, Qi~Zhang, and Ling Zhang.
\newblock Large-scale and fine-grained vision-language pre-training for
  enhanced {CT} image understanding.
\newblock In \emph{International Conference on Learning Representations
  (ICLR)}, pages 24094--24107, 2025.

\bibitem[Ma et~al.(2022)Ma, Ren, Zhao, Testuggine, and Peng]{ma2022multimodal}
Mengmeng Ma, Jian Ren, Long Zhao, Davide Testuggine, and Xi~Peng.
\newblock Are multimodal transformers robust to missing modality?
\newblock In \emph{IEEE/CVF Conference on Computer Vision and Pattern
  Recognition (CVPR)}, pages 18177--18186, 2022.

\bibitem[Havaei et~al.(2016)Havaei, Guizard, Chapados, and
  Bengio]{havaei2016hemis}
Mohammad Havaei, Nicolas Guizard, Nicolas Chapados, and Yoshua Bengio.
\newblock {HeMIS}: Hetero-modal image segmentation.
\newblock In \emph{Medical Image Computing and Computer Assisted Intervention
  (MICCAI)}, volume 9901, pages 469--477, 2016.
\newblock \doi{10.1007/978-3-319-46723-8_54}.

\bibitem[Zhang et~al.(2022)Zhang, He, Yang, Li, Wei, Huang, Zhang, He, and
  Zheng]{zhang2022mmformer}
Yao Zhang, Nanjun He, Jiawei Yang, Yuexiang Li, Dong Wei, Yawen Huang, Yang
  Zhang, Zhiqiang He, and Yefeng Zheng.
\newblock {mmFormer}: Multimodal medical transformer for incomplete multimodal
  learning of brain tumor segmentation.
\newblock In \emph{Medical Image Computing and Computer Assisted Intervention
  (MICCAI)}, volume 13435, pages 107--117, 2022.
\newblock \doi{10.1007/978-3-031-16443-9_11}.

\bibitem[Wang et~al.(2023)Wang, Chen, Ma, Avery, Hull, and
  Carneiro]{wang2023shaspec}
Hu~Wang, Yuanhong Chen, Congbo Ma, Jodie Avery, Louise Hull, and Gustavo
  Carneiro.
\newblock Multi-modal learning with missing modality via shared-specific
  feature modelling.
\newblock In \emph{IEEE/CVF Conference on Computer Vision and Pattern
  Recognition (CVPR)}, pages 15878--15887, 2023.
\newblock \doi{10.1109/CVPR52729.2023.01524}.

\bibitem[Erdur et~al.(2026)Erdur, Beischl, Scholz, Pan, Wiestler, Rueckert, and
  Peeken]{erdur2026multimae}
Ayhan~Can Erdur, Christian Beischl, Daniel Scholz, Jiazhen Pan, Benedikt
  Wiestler, Daniel Rueckert, and Jan~C. Peeken.
\newblock {MultiMAE} for brain {MRIs}: Robustness to missing inputs using
  multi-modal masked autoencoder.
\newblock In \emph{International Workshop on Machine Learning in Medical
  Imaging (MLMI)}, volume 16241 of \emph{Lecture Notes in Computer Science},
  pages 572--582, 2026.
\newblock \doi{10.1007/978-3-032-09513-8_55}.

\bibitem[Huang et~al.(2026)Huang, Chen, Chen, Hyun, Loftus, Melmed, Orringer,
  Frontera, Dehkharghani, Masurkar, and Razavian]{huang2026neurojepa}
Haoxu Huang, Long Chen, Jingyun Chen, Jinu Hyun, James~Ryan Loftus, Kara
  Melmed, Daniel Orringer, Jennifer Frontera, Seena Dehkharghani, Arjun
  Masurkar, and Narges Razavian.
\newblock Learning sparse latent predictive foundation model for multimodal
  neuroimaging.
\newblock \emph{arXiv preprint arXiv:2606.14957}, 2026.

\bibitem[Bien et~al.(2018)Bien, Rajpurkar, Ball, Irvin, Park, Jones, Bereket,
  Patel, Yeom, Shpanskaya, Halabi, Zucker, Fanton, Amanatullah, Beaulieu,
  Riley, Stewart, Blankenberg, Larson, Jones, Langlotz, Ng, and
  Lungren]{bien2018mrnet}
Nicholas Bien, Pranav Rajpurkar, Robyn~L. Ball, Jeremy Irvin, Allison Park,
  Erik Jones, Michael Bereket, Bhavik~N. Patel, Kristen~W. Yeom, Katie
  Shpanskaya, Safwan Halabi, Evan Zucker, Gary Fanton, Derek~F. Amanatullah,
  Christopher~F. Beaulieu, Geoffrey~M. Riley, Russell~J. Stewart, Francis~G.
  Blankenberg, David~B. Larson, Ricky~H. Jones, Curtis~P. Langlotz, Andrew~Y.
  Ng, and Matthew~P. Lungren.
\newblock Deep-learning-assisted diagnosis for knee magnetic resonance imaging:
  Development and retrospective validation of {MRNet}.
\newblock \emph{PLOS Medicine}, 15\penalty0 (11):\penalty0 e1002699, 2018.
\newblock \doi{10.1371/journal.pmed.1002699}.

\bibitem[Qiu et~al.(2026)Qiu, Wang, Xie, Zhou, Wang, Yang, Jiang, Bae, Son, Ye,
  Chen, Zhang, Li, Mahboobani, Vardhanabhuti, Duan, Zhao, and
  Chen]{qiu2026mars}
Zelin Qiu, Xi~Wang, Zhuoyao Xie, Juan Zhou, Yu~Wang, Lingjie Yang, Xinrui
  Jiang, Juyoung Bae, Moo~Hyun Son, Qiang Ye, Dexuan Chen, Rui Zhang, Tao Li,
  Neeraj~Ramesh Mahboobani, Varut Vardhanabhuti, Xiaohui Duan, Yinghua Zhao,
  and Hao Chen.
\newblock Large-scale multi-sequence pretraining for generalizable {MRI}
  analysis in versatile clinical applications.
\newblock \emph{Nature Biomedical Engineering}, 2026.
\newblock \doi{10.1038/s41551-026-01740-5}.

\bibitem[Zaheer et~al.(2017)Zaheer, Kottur, Ravanbakhsh, P{\'o}czos,
  Salakhutdinov, and Smola]{zaheer_deepsets_2017}
Manzil Zaheer, Satwik Kottur, Siamak Ravanbakhsh, Barnab{\'a}s P{\'o}czos,
  Ruslan Salakhutdinov, and Alexander Smola.
\newblock Deep {Sets}.
\newblock In \emph{Advances in Neural Information Processing Systems
  (NeurIPS)}, volume~30, 2017.

\bibitem[Lee et~al.(2019)Lee, Lee, Kim, Kosiorek, Choi, and
  Teh]{lee_set_transformer_2019}
Juho Lee, Yoonho Lee, Jungtaek Kim, Adam~R. Kosiorek, Seungjin Choi, and
  Yee~Whye Teh.
\newblock Set {Transformer}: A framework for attention-based
  permutation-invariant neural networks.
\newblock In \emph{International Conference on Machine Learning (ICML)},
  volume~97, pages 3744--3753, 2019.

\bibitem[Alayrac et~al.(2022)Alayrac, Donahue, Luc, Miech, Barr, Hasson, Lenc,
  Mensch, Millican, Reynolds, et~al.]{alayrac2022flamingo}
Jean-Baptiste Alayrac, Jeff Donahue, Pauline Luc, Antoine Miech, Iain Barr,
  Yana Hasson, Karel Lenc, Arthur Mensch, Katie Millican, Malcolm Reynolds,
  et~al.
\newblock Flamingo: A visual language model for few-shot learning.
\newblock In \emph{Advances in Neural Information Processing Systems
  (NeurIPS)}, volume~35, pages 23716--23736, 2022.

\bibitem[Bardes et~al.(2024)Bardes, Garrido, Ponce, Chen, Rabbat, LeCun,
  Assran, and Ballas]{bardes2024vjepatmlr}
Adrien Bardes, Quentin Garrido, Jean Ponce, Xinlei Chen, Michael Rabbat, Yann
  LeCun, Mahmoud Assran, and Nicolas Ballas.
\newblock Revisiting feature prediction for learning visual representations
  from video.
\newblock \emph{Transactions on Machine Learning Research}, 2024.

\bibitem[Liu et~al.(2026)Liu, Georgescu, Zhang, Yoo, Baumgartner, Gao, Wang,
  Zhao, Gibson, Comaniciu, and Grbic]{liu2026anymc3d}
Han Liu, Bogdan Georgescu, Yanbo Zhang, Youngjin Yoo, Michael Baumgartner,
  Riqiang Gao, Jianing Wang, Gengyan Zhao, Eli Gibson, Dorin Comaniciu, and
  Sasa Grbic.
\newblock Revisiting {2D} foundation models for scalable {3D} medical image
  classification.
\newblock In \emph{IEEE/CVF Conference on Computer Vision and Pattern
  Recognition (CVPR)}, pages 30021--30031, 2026.

\bibitem[El-Nouby et~al.(2024)El-Nouby, Klein, Zhai, Bautista, Shankar, Toshev,
  Susskind, and Joulin]{elnouby2024aim}
Alaaeldin El-Nouby, Michal Klein, Shuangfei Zhai, Miguel~{\'A}ngel Bautista,
  Vaishaal Shankar, Alexander~T. Toshev, Joshua~M. Susskind, and Armand Joulin.
\newblock Scalable pre-training of large autoregressive image models.
\newblock In \emph{International Conference on Machine Learning (ICML)}, volume
  235, pages 12371--12384, 2024.

\bibitem[Psomas et~al.(2026)Psomas, Christopoulos, Baltzi, Kakogeorgiou,
  Aravanis, Komodakis, Karantzalos, Avrithis, and Tolias]{psomas2026attentive}
Bill Psomas, Dionysios Christopoulos, Eirini Baltzi, Ioannis Kakogeorgiou,
  Tilemachos Aravanis, Nikos Komodakis, Konstantinos Karantzalos, Yannis
  Avrithis, and Giorgos Tolias.
\newblock Attention, please! {Revisiting} attentive probing through the lens of
  efficiency.
\newblock In \emph{International Conference on Learning Representations
  (ICLR)}, pages 77155--77186, 2026.

\bibitem[Liu et~al.(2021)Liu, Zhang, Yang, Su, and Zhu]{liu2021query2label}
Shilong Liu, Lei Zhang, Xiao Yang, Hang Su, and Jun Zhu.
\newblock {Query2Label}: A simple transformer way to multi-label
  classification.
\newblock \emph{arXiv preprint arXiv:2107.10834}, 2021.

\bibitem[Ridnik et~al.(2023)Ridnik, Sharir, Ben-Cohen, Ben-Baruch, and
  Noy]{ridnik2023mldecoder}
Tal Ridnik, Gilad Sharir, Avi Ben-Cohen, Emanuel Ben-Baruch, and Asaf Noy.
\newblock {ML-Decoder}: Scalable and versatile classification head.
\newblock In \emph{IEEE/CVF Winter Conference on Applications of Computer
  Vision (WACV)}, pages 32--41, 2023.
\newblock \doi{10.1109/WACV56688.2023.00012}.

\bibitem[Lin et~al.(2017)Lin, Feng, dos Santos, Yu, Xiang, Zhou, and
  Bengio]{lin2017structured}
Zhouhan Lin, Minwei Feng, Cicero~Nogueira dos Santos, Mo~Yu, Bing Xiang, Bowen
  Zhou, and Yoshua Bengio.
\newblock A structured self-attentive sentence embedding.
\newblock In \emph{International Conference on Learning Representations
  (ICLR)}, 2017.

\bibitem[Shaikovski et~al.(2024)Shaikovski, Casson, Severson, Zimmermann, Wang,
  Kunz, Retamero, Oakley, Klimstra, Kanan, Hanna, Zelechowski, Viret,
  Tenenholtz, Hall, Fusi, Yousfi, Hamilton, Moye, Vorontsov, Liu, and
  Fuchs]{shaikovski2024prism}
George Shaikovski, Adam Casson, Kristen Severson, Eric Zimmermann, Yi~Kan Wang,
  Jeremy~D. Kunz, Juan~A. Retamero, Gerard Oakley, David Klimstra, Christopher
  Kanan, Matthew Hanna, Michal Zelechowski, Julian Viret, Neil Tenenholtz,
  James Hall, Nicolo Fusi, Razik Yousfi, Peter Hamilton, William~A. Moye,
  Eugene Vorontsov, Siqi Liu, and Thomas~J. Fuchs.
\newblock {PRISM}: A multi-modal generative foundation model for slide-level
  histopathology.
\newblock \emph{arXiv preprint arXiv:2405.10254}, 2024.

\bibitem[Ilse et~al.(2018)Ilse, Tomczak, and Welling]{ilse_attention_mil_2018}
Maximilian Ilse, Jakub~M. Tomczak, and Max Welling.
\newblock Attention-based deep multiple instance learning.
\newblock In \emph{International Conference on Machine Learning (ICML)},
  volume~80, pages 2127--2136, 2018.

\bibitem[Li et~al.(2021)Li, Li, and Eliceiri]{li2021dsmil}
Bin Li, Yin Li, and Kevin~W. Eliceiri.
\newblock Dual-stream multiple instance learning network for whole slide image
  classification with self-supervised contrastive learning.
\newblock In \emph{IEEE/CVF Conference on Computer Vision and Pattern
  Recognition (CVPR)}, pages 14318--14328, 2021.
\newblock \doi{10.1109/CVPR46437.2021.01409}.

\bibitem[Lu et~al.(2021)Lu, Williamson, Chen, Chen, Barbieri, and
  Mahmood]{lu2021clam}
Ming~Y. Lu, Drew F.~K. Williamson, Tiffany~Y. Chen, Richard~J. Chen, Matteo
  Barbieri, and Faisal Mahmood.
\newblock Data-efficient and weakly supervised computational pathology on
  whole-slide images.
\newblock \emph{Nature Biomedical Engineering}, 5\penalty0 (6):\penalty0
  555--570, 2021.
\newblock \doi{10.1038/s41551-020-00682-w}.

\bibitem[Shao et~al.(2021)Shao, Bian, Chen, Wang, Zhang, Ji, and
  Zhang]{shao2021transmil}
Zhuchen Shao, Hao Bian, Yang Chen, Yifeng Wang, Jian Zhang, Xiangyang Ji, and
  Yongbing Zhang.
\newblock {TransMIL}: Transformer based correlated multiple instance learning
  for whole slide image classification.
\newblock In \emph{Advances in Neural Information Processing Systems
  (NeurIPS)}, volume~34, pages 2136--2147, 2021.

\bibitem[Li et~al.(2018)Li, Tu, Yang, Lyu, and Zhang]{li2018disagreement}
Jian Li, Zhaopeng Tu, Baosong Yang, Michael~R. Lyu, and Tong Zhang.
\newblock Multi-head attention with disagreement regularization.
\newblock In \emph{Conference on Empirical Methods in Natural Language
  Processing (EMNLP)}, pages 2897--2903, 2018.
\newblock \doi{10.18653/v1/D18-1317}.

\bibitem[Zhang et~al.(2024)Zhang, Li, Sun, Zheng, Zhu, and
  Yang]{zhang2024acmil}
Yunlong Zhang, Honglin Li, Yunxuan Sun, Sunyi Zheng, Chenglu Zhu, and Lin Yang.
\newblock Attention-challenging multiple instance learning for whole slide
  image classification.
\newblock In \emph{European Conference on Computer Vision (ECCV)}, pages
  125--143, 2024.
\newblock \doi{10.1007/978-3-031-73668-1_8}.

\bibitem[Chefer et~al.(2021)Chefer, Gur, and Wolf]{chefer2021generic}
Hila Chefer, Shir Gur, and Lior Wolf.
\newblock Generic attention-model explainability for interpreting bi-modal and
  encoder-decoder transformers.
\newblock In \emph{IEEE/CVF International Conference on Computer Vision
  (ICCV)}, pages 397--406, 2021.

\bibitem[Lei et~al.(2026)Lei, Zhang, Wu, Dai, Zhang, Zhang, Wang, Xie, and
  Li]{lei2024autorgbrain}
Jiayu Lei, Xiaoman Zhang, Chaoyi Wu, Lisong Dai, Ya~Zhang, Yanyong Zhang,
  Yanfeng Wang, Weidi Xie, and Yuehua Li.
\newblock Interpretable brain {MRI} report generation anchored by lesion
  topography.
\newblock \emph{IEEE Journal of Biomedical and Health Informatics}, 30\penalty0
  (7):\penalty0 5935--5950, 2026.
\newblock \doi{10.1109/JBHI.2025.3646647}.

\bibitem[Kingma and Ba(2015)]{kingma2015adam}
Diederik~P. Kingma and Jimmy Ba.
\newblock Adam: A method for stochastic optimization.
\newblock In \emph{International Conference on Learning Representations
  (ICLR)}, 2015.

\bibitem[Bakas et~al.(2017)Bakas, Akbari, Sotiras, Bilello, Rozycki, Kirby,
  Freymann, Farahani, and Davatzikos]{bakas2017tcga}
Spyridon Bakas, Hamed Akbari, Aristeidis Sotiras, Michel Bilello, Martin
  Rozycki, Justin~S. Kirby, John~B. Freymann, Keyvan Farahani, and Christos
  Davatzikos.
\newblock Advancing {The Cancer Genome Atlas} glioma {MRI} collections with
  expert segmentation labels and radiomic features.
\newblock \emph{Scientific Data}, 4\penalty0 (1):\penalty0 170117, 2017.
\newblock \doi{10.1038/sdata.2017.117}.

\bibitem[Baid et~al.(2021)Baid, Ghodasara, Mohan, Bilello, Calabrese, Colak,
  Farahani, Kalpathy-Cramer, Kitamura, Pati, et~al.]{baid2021brats}
Ujjwal Baid, Satyam Ghodasara, Suyash Mohan, Michel Bilello, Evan Calabrese,
  Errol Colak, Keyvan Farahani, Jayashree Kalpathy-Cramer, Felipe~C. Kitamura,
  Sarthak Pati, et~al.
\newblock The {RSNA-ASNR-MICCAI} {BraTS} 2021 benchmark on brain tumor
  segmentation and radiogenomic classification.
\newblock \emph{arXiv preprint arXiv:2107.02314}, 2021.

\bibitem[LaBella et~al.(2023)LaBella, Adewole, Alonso-Basanta, Altes, Anwar,
  Baid, Bergquist, Bhalerao, Chen, Chung, et~al.]{labella2023bratsmen}
Dominic LaBella, Maruf Adewole, Michelle Alonso-Basanta, Talissa Altes,
  Syed~Muhammad Anwar, Ujjwal Baid, Timothy Bergquist, Radhika Bhalerao, Sully
  Chen, Verena Chung, et~al.
\newblock The {ASNR-MICCAI} brain tumor segmentation ({BraTS}) challenge 2023:
  Intracranial meningioma.
\newblock \emph{arXiv preprint arXiv:2305.07642}, 2023.

\bibitem[Moawad et~al.(2025)Moawad, Janas, Baid, Ramakrishnan, Saluja, Ashraf,
  Maleki, Jekel, Yordanov, Fehringer, et~al.]{moawad2023bratsmet}
Ahmed~W. Moawad, Anastasia Janas, Ujjwal Baid, Divya Ramakrishnan, Rachit
  Saluja, Nader Ashraf, Nazanin Maleki, Leon Jekel, Nikolay Yordanov, Pascal
  Fehringer, et~al.
\newblock The brain tumor segmentation ({BraTS-METS}) challenge 2023: Brain
  metastasis segmentation on pre-treatment {MRI}.
\newblock \emph{Machine Learning for Biomedical Imaging}, pages 204--247, 2025.
\newblock \doi{10.59275/j.melba.2025-9bd3}.

\bibitem[Karargyris et~al.(2023)Karargyris, Umeton, Sheller, Aristizabal,
  George, Wuest, Pati, Kassem, Zenk, Baid, et~al.]{karargyris2023medperf}
Alexandros Karargyris, Renato Umeton, Micah~J. Sheller, Alejandro Aristizabal,
  Johnu George, Anna Wuest, Sarthak Pati, Hasan Kassem, Maximilian Zenk, Ujjwal
  Baid, et~al.
\newblock Federated benchmarking of medical artificial intelligence with
  {MedPerf}.
\newblock \emph{Nature Machine Intelligence}, 5\penalty0 (7):\penalty0
  799--810, 2023.
\newblock \doi{10.1038/s42256-023-00652-2}.

\bibitem[Hernandez~Petzsche et~al.(2022)Hernandez~Petzsche, de~la Rosa,
  Hanning, Wiest, Valenzuela, Reyes, Meyer, Liew, Kofler, Ezhov, Robben,
  Hutton, Friedrich, Zarth, B{\"u}rkle, Baran, Menze, Broocks, Meyer, Zimmer,
  Boeckh-Behrens, Berndt, Ikenberg, Wiestler, and Kirschke]{hernandez2022isles}
Moritz~R. Hernandez~Petzsche, Ezequiel de~la Rosa, Uta Hanning, Roland Wiest,
  Waldo Valenzuela, Mauricio Reyes, Maria Meyer, Sook-Lei Liew, Florian Kofler,
  Ivan Ezhov, David Robben, Alexandre Hutton, Tassilo Friedrich, Teresa Zarth,
  Johannes B{\"u}rkle, The~Anh Baran, Bj{\"o}rn Menze, Gabriel Broocks, Lukas
  Meyer, Claus Zimmer, Tobias Boeckh-Behrens, Maria Berndt, Benno Ikenberg,
  Benedikt Wiestler, and Jan~S. Kirschke.
\newblock {ISLES} 2022: A multi-center magnetic resonance imaging stroke lesion
  segmentation dataset.
\newblock \emph{Scientific Data}, 9\penalty0 (1):\penalty0 762, 2022.
\newblock \doi{10.1038/s41597-022-01875-5}.

\bibitem[Kuijf et~al.(2019)Kuijf, Biesbroek, De~Bresser, Heinen, Andermatt,
  Bento, Berseth, Belyaev, Cardoso, Casamitjana, et~al.]{kuijf2019wmh}
Hugo~J. Kuijf, J.~Matthijs Biesbroek, Jeroen De~Bresser, Rutger Heinen, Simon
  Andermatt, Mariana Bento, Matt Berseth, Mikhail Belyaev, M.~Jorge Cardoso,
  Adria Casamitjana, et~al.
\newblock Standardized assessment of automatic segmentation of white matter
  hyperintensities and results of the {WMH} segmentation challenge.
\newblock \emph{IEEE Transactions on Medical Imaging}, 38\penalty0
  (11):\penalty0 2556--2568, 2019.
\newblock \doi{10.1109/TMI.2019.2905770}.

\bibitem[Hoopes et~al.(2022)Hoopes, Mora, Dalca, Fischl, and
  Hoffmann]{hoopes2022synthstrip}
Andrew Hoopes, Jocelyn~S. Mora, Adrian~V. Dalca, Bruce Fischl, and Malte
  Hoffmann.
\newblock {SynthStrip}: Skull-stripping for any brain image.
\newblock \emph{NeuroImage}, 260:\penalty0 119474, 2022.
\newblock \doi{10.1016/j.neuroimage.2022.119474}.

\bibitem[Ciernik et~al.(2026)Ciernik, Morik, Thede, Eyring, Nakajima, Akata,
  and Muttenthaler]{ciernik2026alf}
Laure Ciernik, Marco Morik, Lukas Thede, Luca Eyring, Shinichi Nakajima, Zeynep
  Akata, and Lukas Muttenthaler.
\newblock Attentive multi-layer fusion for vision transformers.
\newblock In \emph{International Conference on Machine Learning (ICML)}, volume
  306 of \emph{Proceedings of Machine Learning Research}, pages 20941--20967,
  2026.

\bibitem[Chen et~al.(2020)Chen, Kornblith, Norouzi, and Hinton]{chen2020simclr}
Ting Chen, Simon Kornblith, Mohammad Norouzi, and Geoffrey Hinton.
\newblock A simple framework for contrastive learning of visual
  representations.
\newblock In \emph{International Conference on Machine Learning (ICML)}, volume
  119, pages 1597--1607, 2020.

\end{thebibliography}
\end{document}